\PassOptionsToPackage{dvipsnames,table}{xcolor}
\documentclass[]{FudanCVL}

\usepackage{silence}
\usepackage[misc]{ifsym}
\DeclareRobustCommand{\corresponding}{\text{\normalfont\Letter}} %

\title{\vspace{-1pt}{\fontsize{19pt}{22.5pt}\selectfont Tracking over a Thousand Objects with Frozen SAM}}

\author[1]{Kaining Ying}
\author[1,\corresponding]{Henghui Ding}

\affiliation[1]{Fudan University, China}
\contribution[\corresponding]{Corresponding author}

\usepackage[utf8]{inputenc}
\usepackage[T1]{fontenc}
\usepackage{color}
\usepackage{epsfig}
\usepackage{graphicx}
\usepackage{booktabs}
\usepackage{tabularx}
\usepackage{multirow}
\usepackage{amsmath,amsfonts,amssymb}
\usepackage{bm}
\usepackage{nicefrac}
\usepackage{microtype}
\usepackage{xspace}
\usepackage{url}
\usepackage[table]{xcolor}
\usepackage{caption}
\usepackage{subcaption}
\usepackage{makecell}
\usepackage{cleveref}
\usepackage{stfloats}
\usepackage{xcolor}
\usepackage{wrapfig}
\definecolor{citecolor}{HTML}{0071BC}
\usepackage{hyperref}
\hypersetup{colorlinks=true, citecolor=citecolor, linkcolor=citecolor, pdftitle={Tracking over a Thousand Objects with Frozen SAM}, pdfauthor={Kaining Ying, Henghui Ding}}
\usepackage{bbm}

\crefname{figure}{Fig.}{Figs.}
\crefname{table}{Tab.}{Tabs.}

\definecolor{defaultColor}{RGB}{230, 230, 250}

\definecolor{rred}{RGB}{245, 152, 153}
\definecolor{oorange}{RGB}{253, 205, 154}
\definecolor{yyellow}{RGB}{255, 240, 180}
\definecolor{ggreen}{RGB}{200, 230, 200}

\usepackage{cuted}
\usepackage{currfile}
\usepackage{colortbl}
\usepackage{pifont}
\usepackage{makecell}
\usepackage{hhline}
\newcommand{\dblrule}{\Xhline{0.4pt}\noalign{\vskip1.5pt}\Xhline{0.4pt}}
\newcommand{\hdrow}{\rowcolor{black!12}[\dimexpr\tabcolsep-.15pt][\dimexpr\tabcolsep+.15pt]\global\rownum=0\relax}
\makeatletter
\newcommand{\stripes}{\rowcolors{1}{}{black!4}%
  \def\@evenrowcolor{\gdef\CT@row@color{\CT@color{black!4}\@tempdimb\dimexpr\col@sep-.15pt\relax\@tempdimc\dimexpr\col@sep+.15pt\relax}}}
\makeatother
\AtBeginEnvironment{table}{\stripes}

\renewcommand{\toprule}{\Xhline{0.8pt}}
\renewcommand{\midrule}{\Xhline{0.5pt}}
\renewcommand{\bottomrule}{\Xhline{0.8pt}}
\RenewExpandableDocumentCommand{\cmidrule}{d() m}{\Xcline{#2}{0.4pt}}
\usepackage{environ}
\makeatletter
\newdimen\ft@ta \newdimen\ft@tb \newdimen\ft@wa \newdimen\ft@wb \newdimen\ft@t
\NewEnviron{fittab}[2]{%
  \def\ft@measure##1{\setbox0=\hbox{\setlength{\tabcolsep}{##1}\begin{tabular}{#2}\BODY\end{tabular}}}%
  \ft@ta=0pt \ft@measure{\ft@ta}\ft@wa=\wd0
  \ft@tb=4pt \ft@measure{\ft@tb}\ft@wb=\wd0
  \@tempcnta=0
  \loop
    \ifdim\ft@wb=\ft@wa \ft@t=\ft@tb \else
      \ft@t=\dimexpr\ft@tb+(#1-\ft@wb)*\numexpr\dimexpr\ft@tb-\ft@ta\relax\relax/\numexpr\dimexpr\ft@wb-\ft@wa\relax\relax\relax
    \fi
    \ifdim\ft@t<.5pt \ft@t=.5pt \fi
    \ft@ta=\ft@tb \ft@wa=\ft@wb \ft@tb=\ft@t \ft@measure{\ft@tb}\ft@wb=\wd0
    \advance\@tempcnta 1
  \ifnum\@tempcnta<6 \repeat
  \setlength{\tabcolsep}{\ft@tb}%
  \setbox0=\hbox{\begin{tabular}{#2}\BODY\end{tabular}}%
  \ifdim\wd0>#1\resizebox{#1}{!}{\box0}\else\box0\fi}
\makeatother

\newlength{\colw}\AtBeginDocument{\setlength{\colw}{0.62\textwidth}}

\newcommand{\ours}{SAM1K\xspace}

\newcommand{\ourstwo}{SAM1K-2.1\xspace}
\newcommand{\oursthree}{SAM1K-3\xspace}
\newcommand{\jf}{\mathcal{J}\&\mathcal{F}}

\newcommand{\samtwo}{SAM\,2.1\xspace}
\newcommand{\samthree}{SAM\,3\xspace}
\newcommand{\samthreeone}{SAM\,3.1\xspace}
\newcommand{\sammt}{SAM-MT\xspace}
\newcommand{\mosek}{MOSE1K\xspace}
\newcommand{\toiam}{TOIAM\xspace}
\newcommand{\stressclip}{MOSE1K drone stress clip\xspace}

\newcommand{\cmark}{\ding{51}}
\newcommand{\xmark}{\ding{55}}

\newcounter{insight}

\renewcommand{\paragraph}[1]{\vspace{2pt}\noindent\textbf{#1}\hspace{0.5em}}

\usepackage{tikz}
\usetikzlibrary{arrows.meta,positioning,calc,fit,backgrounds}

\AtBeginDocument{%
  \crefname{appendix}{Appendix}{Appendices}\Crefname{appendix}{Appendix}{Appendices}%
  \crefformat{section}{Section~#2#1#3}\Crefformat{section}{Section~#2#1#3}%
  \crefrangeformat{section}{Sections~#3#1#4--#5#2#6}%
  \crefmultiformat{section}{Sections~#2#1#3}{ and~#2#1#3}{, #2#1#3}{ and~#2#1#3}%
  \crefformat{subsection}{Section~#2#1#3}\Crefformat{subsection}{Section~#2#1#3}}

\providecommand{\Missing}[1]{\textcolor{red}{[#1]}}
\newcommand{\NumAbtwoNaiveCropDense}{\ensuremath{-}1.9}
\newcommand{\NumAbtwoNoAbsolutePosMax}{+0.3}
\newcommand{\NumAbtwoNoAbsolutePosMin}{+0.2}
\newcommand{\NumAbtwoNoAnchorMax}{0.0}
\newcommand{\NumAbtwoNoAnchorMin}{\ensuremath{-}0.1}
\newcommand{\NumAbtwoNoBgMemoryDense}{\ensuremath{-}1.7}
\newcommand{\NumAccEdgeJDense}{81.8}
\newcommand{\NumAccEdgeMsDense}{122}
\newcommand{\NumAccEffSpdDense}{0.58}
\newcommand{\NumAccLeanOffMsDense}{1276}
\newcommand{\NumAccLeanSpdDense}{1.53}
\newcommand{\NumAccOursJDense}{85.1}
\newcommand{\NumAccOursMsDense}{183}
\newcommand{\NumAccPerObjEdgetam}{2.90}
\newcommand{\NumAccPerObjOurs}{0.48}
\newcommand{\NumAccPerObjSamTwo}{6.36}
\newcommand{\NumAgreeFull}{99.1}
\newcommand{\NumAmortFrames}{4}
\newcommand{\NumBgMoseVideos}{10}
\newcommand{\NumBgRelFar}{0.04}
\newcommand{\NumBgRelMoseFar}{0.10}
\newcommand{\NumBgRelMoseSix}{7.0}
\newcommand{\NumBgRelMoseZero}{103.3}
\newcommand{\NumBgRelSix}{11.4}
\newcommand{\NumBgRelZero}{73.8}
\newcommand{\NumCfgChunk}{4}
\newcommand{\NumCfgClasses}{8,12,16,24,32,48,64}
\newcommand{\NumCfgDoubtAbs}{4}
\newcommand{\NumCfgDoubtRatio}{0.5}
\newcommand{\NumCfgFixed}{37}
\newcommand{\NumCfgLat}{120}
\newcommand{\NumCfgLost}{32}
\newcommand{\NumCfgLostThree}{36}
\newcommand{\NumCfgRetry}{16}
\newcommand{\NumCfgSat}{64}
\newcommand{\NumCfgShrink}{10}
\newcommand{\NumCfgThreeClasses}{18,27,36,54,72}
\newcommand{\NumCfgThreeLat}{200}
\newcommand{\NumCfgThreeLost}{36}
\newcommand{\NumCfgThreeMin}{18}
\newcommand{\NumColdMax}{109}
\newcommand{\NumColdMin}{5}
\newcommand{\NumCountNOvisSparse}{7}
\newcommand{\NumCountNOvisXl}{88}
\newcommand{\NumCountOursSpread}{0.4}
\newcommand{\NumCountSamMTOvisSparse}{65.9}
\newcommand{\NumCountSamMTOvisXl}{37.9}
\newcommand{\NumCountSamThreeOneOvisSparse}{82.6}
\newcommand{\NumCountSamThreeOneOvisXl}{74.9}
\newcommand{\NumCountSamTwoSpread}{0.2}
\newcommand{\NumDiagCross}{\ensuremath{-}3.3}
\newcommand{\NumDiagOut}{\ensuremath{-}0.4}
\newcommand{\NumDiagSelf}{\ensuremath{-}1.8}
\newcommand{\NumDiagVideos}{24}
\newcommand{\NumDsBuiltDenseOvis}{60}
\newcommand{\NumDsGenMedDenseOvisval}{37}
\newcommand{\NumDsGenMedDenseXlOvisval}{101}
\newcommand{\NumDsMaxDenseXlOvisval}{512}
\newcommand{\NumFidNoiseMax}{100}
\newcommand{\NumFidNoiseMin}{90}
\newcommand{\NumFidThreeLossTen}{1.6}
\newcommand{\NumFidThreeMeanD}{+0.10}
\newcommand{\NumFidThreeObjs}{608}
\newcommand{\NumFidThreeWithinOne}{85}
\newcommand{\NumFidWinMin}{56}
\newcommand{\NumFpAbsDMaxThree}{0.0}
\newcommand{\NumFpAbsDMaxTwo}{0.1}
\newcommand{\NumFpBaseMsThree}{513}
\newcommand{\NumFpBaseMsTwo}{300}
\newcommand{\NumFpMsThree}{688}
\newcommand{\NumFpMsTwo}{451}
\newcommand{\NumFullCtlSpdMaxCells}{12.7}
\newcommand{\NumFullCtlSpdMaxDense}{2.5}
\newcommand{\NumFullCtlSpdMinDense}{1.5}
\newcommand{\NumFullCtlThreeSpdMax}{2.8}
\newcommand{\NumFullCtlThreeSpdMin}{1.0}
\newcommand{\NumHaloFourDJDense}{\ensuremath{-}0.2}
\newcommand{\NumHaloSevenDJDense}{\ensuremath{-}0.2}
\newcommand{\NumHaloTwoDJDense}{\ensuremath{-}0.1}
\newcommand{\NumHoDJHiMosevTwovalall}{+0.8}
\newcommand{\NumHoDJHscLate}{\ensuremath{-}1.6}
\newcommand{\NumHoDJHscLateFull}{\ensuremath{-}1.0}
\newcommand{\NumHoDJHscLateLOneK}{\ensuremath{-}1.0}
\newcommand{\NumHoDJHscLateThree}{\ensuremath{-}1.5}
\newcommand{\NumHoDJIndep}{\ensuremath{-}0.1}
\newcommand{\NumHoDJIndepThree}{0.0}
\newcommand{\NumHoDJLoMosevTwovalall}{\ensuremath{-}0.1}
\newcommand{\NumHoDJMosevTwovalall}{+0.3}
\newcommand{\NumHoDJMosevTwovalallThree}{+0.2}
\newcommand{\NumHoHscFrames}{60}
\newcommand{\NumHoObjIndep}{10}
\newcommand{\NumHoSpdHscLate}{5.5}
\newcommand{\NumHoVidIndep}{6}
\newcommand{\NumHoVidMosevTwovalall}{433}
\newcommand{\NumHoWithinOneMosevTwovalall}{387}
\newcommand{\NumLatCalErrMed}{11}
\newcommand{\NumLatCalErrNinety}{27}
\newcommand{\NumLatCalVideos}{223}
\newcommand{\NumLatOverMaxDense}{97}
\newcommand{\NumLatOverMinDense}{83}
\newcommand{\NumLatRawErrMed}{20}
\newcommand{\NumLatRawUnder}{77}
\newcommand{\NumLseSynCases}{81}
\newcommand{\NumLseSynInsideRatio}{1.06}
\newcommand{\NumLseSynMergeMax}{27.0}
\newcommand{\NumLseSynWithinTen}{78}
\newcommand{\NumLseSynWorstRatio}{4.1}
\newcommand{\NumLseThrThreeBfDecErrMax}{2.21}
\newcommand{\NumLseThrThreeBfErrMed}{0.18}
\newcommand{\NumLseThrThreeBfFloorMax}{0.33}
\newcommand{\NumLseThrThreeBfHighins}{5.6}
\newcommand{\NumLseThrThreeBfN}{28,800}
\newcommand{\NumLseThrThreeBfSelfErrMax}{7.17}
\newcommand{\NumLseThrThreeFpErrMax}{0.16}
\newcommand{\NumLseThrThreeFpFloorMax}{0.32}
\newcommand{\NumLseThrTwoBfDecErrMax}{0.70}
\newcommand{\NumLseThrTwoBfErrMed}{0.18}
\newcommand{\NumLseThrTwoBfFloorMed}{0.16}
\newcommand{\NumLseThrTwoBfHighins}{4.2}
\newcommand{\NumLseThrTwoBfN}{28,096}
\newcommand{\NumLseThrTwoBfSelfErrMax}{2.04}
\newcommand{\NumLseThrTwoFpErrMax}{0.00}
\newcommand{\NumMatchBankRatioThree}{12}
\newcommand{\NumMatchBankRatioTwo}{22}
\newcommand{\NumMatchFullStreamTwoGib}{8.0}
\newcommand{\NumMatchFullThreeBank}{4.43}
\newcommand{\NumMatchFullTwoBank}{3.50}
\newcommand{\NumMatchOursStreamTwoGib}{7.1}
\newcommand{\NumMatchOursThreeBank}{0.36}
\newcommand{\NumMatchOursTwoBank}{0.16}
\newcommand{\NumMatchSpdStreamTwo}{18.2}
\newcommand{\NumMemStFullPeak}{26.3}
\newcommand{\NumMemStFullStage}{the scoring of the harness}
\newcommand{\NumMemStOursBase}{22.3}
\newcommand{\NumMemStOursFrames}{1.17}
\newcommand{\NumMemStOursGraphs}{3.47}
\newcommand{\NumMemStOursMemory}{0.08}
\newcommand{\NumMemStOursPeak}{24.1}
\newcommand{\NumMemStOursStage}{the scoring of the harness}
\newcommand{\NumMemStOursTrans}{1.7}
\newcommand{\NumMemStOursWeights}{0.30}
\newcommand{\NumMinBoot}{10}
\newcommand{\NumMoseAbsentPct}{16}
\newcommand{\NumMoseAllVideos}{10}
\newcommand{\NumMoseBaseVideos}{5}
\newcommand{\NumMoseCategories}{12}
\newcommand{\NumMoseClipClearedPct}{0.23}
\newcommand{\NumMoseClipFalseMask}{12.8}
\newcommand{\NumMoseClipIdf}{58.7}
\newcommand{\NumMoseClipJVis}{42.6}
\newcommand{\NumMoseClipThreeAClearedPct}{2.3}
\newcommand{\NumMoseClipThreeAFalseMask}{45.6}
\newcommand{\NumMoseClipThreeFalseMask}{46.4}
\newcommand{\NumMoseClipThreeIdf}{64.2}
\newcommand{\NumMoseClipThreeJVis}{50.7}
\newcommand{\NumMoseClipTwoAFalseMask}{12.8}
\newcommand{\NumMoseDJRef}{+2.7}
\newcommand{\NumMoseDJRefHi}{+3.9}
\newcommand{\NumMoseDJRefLo}{+1.5}
\newcommand{\NumMoseDJRefThree}{+3.8}
\newcommand{\NumMoseDJRefThreeHi}{+6.9}
\newcommand{\NumMoseDJRefThreeLo}{+1.5}
\newcommand{\NumMoseFalseMaskRefThree}{46.5}
\newcommand{\NumMoseFalseMaskThree}{31.7}
\newcommand{\NumMoseFalseMaskTwo}{15.7}
\newcommand{\NumMoseGibThree}{8.0}
\newcommand{\NumMoseGibTwo}{36.3}
\newcommand{\NumMoseIdfRefThree}{64.2}
\newcommand{\NumMoseIdfThree}{66.6}
\newcommand{\NumMoseIdfTwo}{60.6}
\newcommand{\NumMoseJTinyThree}{3.3}
\newcommand{\NumMoseJTinyTwo}{1.3}
\newcommand{\NumMoseJVisRef}{42.6}
\newcommand{\NumMoseJVisRefThree}{50.7}
\newcommand{\NumMoseJVisThree}{51.7}
\newcommand{\NumMoseJVisTwo}{45.0}
\newcommand{\NumMoseLongVideos}{5}
\newcommand{\NumMoseMasksM}{1.8}
\newcommand{\NumMoseMaxTargets}{1636}
\newcommand{\NumMoseMedArea}{243}
\newcommand{\NumMoseMedTargets}{1131}
\newcommand{\NumMoseMinTargets}{1028}
\newcommand{\NumMoseNVisLarge}{3419}
\newcommand{\NumMoseNVisMedium}{764,594}
\newcommand{\NumMoseNVisSmall}{746,372}
\newcommand{\NumMoseNVisTiny}{63,330}
\newcommand{\NumMosePfOOMMinTargets}{1636}
\newcommand{\NumMosePfOOMNoun}{video}
\newcommand{\NumMoseSanJFEmpty}{15.6}
\newcommand{\NumMoseSpdPf}{8.1}
\newcommand{\NumMoseSwapRef}{5.3}
\newcommand{\NumMoseSwapRefThree}{4.6}
\newcommand{\NumMoseSwapThree}{4.4}
\newcommand{\NumMoseSwapTwo}{5.6}
\newcommand{\NumMoseTinyPct}{50}
\newcommand{\NumMoseTracks}{6162}
\newcommand{\NumMoseVideos}{5}
\newcommand{\NumMotIdfCovOurs}{55.0}
\newcommand{\NumMotIdfCovRef}{50.9}
\newcommand{\NumMotIdswCovOurs}{1232}
\newcommand{\NumMotIdswCovRef}{1583}
\newcommand{\NumMotsegIdfRef}{56.3}
\newcommand{\NumMotsegIdfTwo}{58.2}
\newcommand{\NumMotsegIds}{4132}
\newcommand{\NumMotsegIdsMax}{1143}
\newcommand{\NumMotsegPerSegMax}{302}
\newcommand{\NumMotsegSeqs}{8}
\newcommand{\NumMotsegSwRefThree}{2849}
\newcommand{\NumMotsegSwThree}{1847}
\newcommand{\NumMsClips}{7}
\newcommand{\NumMsDJMaxOneZeroTwoFour}{+3.5}
\newcommand{\NumMsDJMinOneZeroTwoFour}{+0.5}
\newcommand{\NumMsMemMax}{25.8}
\newcommand{\NumMsSpdMaxOneZeroTwoFour}{21.5}
\newcommand{\NumMsSpdMinOneZeroTwoFour}{9.5}
\newcommand{\NumMsThreeLatMax}{1120}
\newcommand{\NumNIMargin}{1.5}
\newcommand{\NumNIPassDense}{4}
\newcommand{\NumNIPassSparse}{6}
\newcommand{\NumNITests}{10}
\newcommand{\NumNITestsDense}{4}
\newcommand{\NumNITestsSparse}{6}
\newcommand{\NumNoiseOursFrac}{6}
\newcommand{\NumNoiseOursFracDense}{27}
\newcommand{\NumNoiseVosoptFrac}{4}
\newcommand{\NumNoiseVosoptFracDense}{4}
\newcommand{\NumNoiseVosoptMax}{11}
\newcommand{\NumNonovDJDenseOvis}{\ensuremath{-}0.6}
\newcommand{\NumNonovDJMaxAbs}{0.7}
\newcommand{\NumNonovDJMosevtwo}{\ensuremath{-}0.6}
\newcommand{\NumNonovDJOvis}{\ensuremath{-}0.7}
\newcommand{\NumNonovDJVipseg}{0.0}
\newcommand{\NumObjFootprint}{1.0}
\newcommand{\NumOneStepFlipOvis}{0.02}
\newcommand{\NumOneStepIoUMedOvis}{99.2}
\newcommand{\NumOneStepIoUPreSatDenseOvis}{91.5}
\newcommand{\NumOneStepIoUPreSatDenseXlOvis}{81.0}
\newcommand{\NumOneStepIoUPreSatHelaLate}{96.4}
\newcommand{\NumOneStepIoUPreSatOvis}{91.9}
\newcommand{\NumOneStepIoUPreSatPscLate}{85.5}
\newcommand{\NumRealAbsDMaxSparse}{0.3}
\newcommand{\NumRealAbsDMaxSparseThree}{0.2}
\newcommand{\NumRealDJMaxDense}{+0.2}
\newcommand{\NumRealDJMinCells}{\ensuremath{-}0.2}
\newcommand{\NumRealDJMinDense}{0.0}
\newcommand{\NumRealDJToiam}{+0.9}
\newcommand{\NumRealDJToiamThree}{0.0}
\newcommand{\NumRealHoDJMax}{+0.9}
\newcommand{\NumRealHoDJMaxThree}{+0.4}
\newcommand{\NumRealHoDJMin}{\ensuremath{-}0.2}
\newcommand{\NumRealSpdHiDense}{2.5}
\newcommand{\NumRealSpdHiDenseThree}{3.1}
\newcommand{\NumRealSpdHiSparse}{1.3}
\newcommand{\NumRealSpdLoDense}{1.4}
\newcommand{\NumRealSpdLoDenseThree}{1.7}
\newcommand{\NumRealSpdLoSparse}{0.8}
\newcommand{\NumRealSpdMaxCells}{12.3}
\newcommand{\NumRealSpdMinCells}{1.9}
\newcommand{\NumReproDavisRelThree}{92.2}
\newcommand{\NumReproDavisRelThreeOne}{92.7}
\newcommand{\NumReproDavisThree}{91.3}
\newcommand{\NumReproDavisThreeOne}{89.2}
\newcommand{\NumReproDavisVarMax}{90.0}
\newcommand{\NumReproDavisVarMin}{89.0}
\newcommand{\NumReproDavisVarN}{9}
\newcommand{\NumReproLvosRelThree}{88.5}
\newcommand{\NumReproLvosRelThreeOne}{89.2}
\newcommand{\NumReproLvosThreeOne}{79.0}
\newcommand{\NumReproLvosThreeOneMs}{81.5}
\newcommand{\NumReproMoseOffAllFix}{43.8}
\newcommand{\NumReproMoseOffMemSel}{48.1}
\newcommand{\NumReproMoseOffNoObjPtr}{45.3}
\newcommand{\NumReproMoseOffThree}{58.4}
\newcommand{\NumReproMoseOffThreeOne}{44.5}
\newcommand{\NumReproMoseReappThree}{42.9}
\newcommand{\NumReproMoseReappThreeOne}{18.2}
\newcommand{\NumReproSamThreeMosev}{61.6}
\newcommand{\NumReproSamThreeMosevFull}{59.9}
\newcommand{\NumReproSamThreeMosevOfficial}{60.3}
\newcommand{\NumReproSamThreeOneMosev}{46.6}
\newcommand{\NumReproSamThreeOneMosevFull}{44.0}
\newcommand{\NumReproSamThreeOneMosevIssue}{44}
\newcommand{\NumReproSamThreeOneMosevOfficial}{62.3}
\newcommand{\NumReproSamThreeOneRopeDefault}{39.5}
\newcommand{\NumReproSamThreeOneRopeReal}{39.5}
\newcommand{\NumReproSamThreeOneRopeRealVids}{60}
\newcommand{\NumResDJDenseOvis}{\ensuremath{-}8.7}
\newcommand{\NumResDJOvis}{\ensuremath{-}10.0}
\newcommand{\NumResOursDJDenseOvis}{\ensuremath{-}0.1}
\newcommand{\NumResSpdDenseOvis}{4.3}
\newcommand{\NumSamThreeDJDenseXlOvis}{+0.3}
\newcommand{\NumSamThreeDJHiMosevtwo}{0.0}
\newcommand{\NumSamThreeDJLoMosevtwo}{0.0}
\newcommand{\NumSamThreeDJMosevtwo}{0.0}
\newcommand{\NumSamThreeOOMDenseXlOvis}{8}
\newcommand{\NumSamThreeSpdDenseXlOvis}{2.5}
\newcommand{\NumSamePtOursDenseXlOvisval}{78.5}
\newcommand{\NumSamePtOursThreePscLate}{71.5}
\newcommand{\NumSamePtSamMTDenseXlOvisval}{45.8}
\newcommand{\NumSamePtSamTwoPscLate}{33.1}
\newcommand{\NumSatOnTgtMoseK}{0.02}
\newcommand{\NumSatTokTgtMoseK}{24}
\newcommand{\NumSatTopShareMoseK}{85}
\newcommand{\NumSetupOff}{95}
\newcommand{\NumSetupOurs}{7}
\newcommand{\NumSizeAbsDMax}{1.0}
\newcommand{\NumSizeObjects}{3098}
\newcommand{\NumSizeSmallD}{+1.0}
\newcommand{\NumSizeSmallEdge}{0.03}
\newcommand{\NumSizeSmallHi}{+2.0}
\newcommand{\NumSizeSmallLo}{+0.3}
\newcommand{\NumStdDJFSavTest}{+0.10}
\newcommand{\NumStdDJFSavVal}{\ensuremath{-}0.16}
\newcommand{\NumStdUsesK}{0}
\newcommand{\NumStressClipDMaxOneZeroTwoFour}{+3.5}
\newcommand{\NumStressClipDMinOneZeroTwoFour}{+0.5}
\newcommand{\NumStressClipDMinThirtyTwo}{\ensuremath{-}4.7}
\newcommand{\NumStressClipNegThirtyTwo}{3}
\newcommand{\NumStressClips}{7}
\newcommand{\NumStressCutieOOM}{128}
\newcommand{\NumStressCutieSixJSixteen}{33.9}
\newcommand{\NumStressCutieSixLatSixteen}{43}
\newcommand{\NumStressCutieSixOOM}{512}
\newcommand{\NumStressDJCluHiOneZeroTwoFour}{+2.6}
\newcommand{\NumStressDJCluHiThirtyTwo}{+1.2}
\newcommand{\NumStressDJCluLoOneZeroTwoFour}{+0.9}
\newcommand{\NumStressDJCluLoThirtyTwo}{\ensuremath{-}2.4}
\newcommand{\NumStressDJHiOneZeroTwoFour}{+1.9}
\newcommand{\NumStressDJLoOneZeroTwoFour}{+1.4}
\newcommand{\NumStressDJOneZeroTwoFour}{+1.6}
\newcommand{\NumStressFullMemOneZeroTwoFour}{26.4}
\newcommand{\NumStressFullSpdOneZeroTwoFour}{14.6}
\newcommand{\NumStressMaxN}{1024}
\newcommand{\NumStressOffBatchOOM}{256}
\newcommand{\NumStressOffLatOneZeroTwoFour}{6553}
\newcommand{\NumStressOffMemOneZeroTwoFour}{37.0}
\newcommand{\NumStressOffPerObj}{6.4}
\newcommand{\NumStressOffSpdOneZeroTwoFour}{14.9}
\newcommand{\NumStressOursStreamMemOneZeroTwoFour}{7.1}
\newcommand{\NumStressSamThreeOOM}{256}
\newcommand{\NumStressSamThreeOneOOM}{512}
\newcommand{\NumStressThreeFullSpdOneZeroTwoFour}{13.4}
\newcommand{\NumStrideFourDThree}{+2.6}
\newcommand{\NumStrideFourDTwo}{+0.7}
\newcommand{\NumStrideFourRefThree}{64.1}
\newcommand{\NumStrideOneDThree}{+3.8}
\newcommand{\NumStrideOneDTwo}{+2.7}
\newcommand{\NumStrideOneRefThree}{61.5}
\newcommand{\NumStrideSameFourRefThree}{61.5}
\newcommand{\NumStrideVideos}{5}
\newcommand{\NumSweepDJOvisLThreeZero}{+0.2}
\newcommand{\NumSweepDJOvisLTwoFourZero}{\ensuremath{-}0.2}
\newcommand{\NumSweepMsDenseLOneTwoZero}{222}
\newcommand{\NumSweepMsDenseLThreeZero}{219}
\newcommand{\NumSweepMsDenseLTwoFourZero}{291}
\newcommand{\NumSweepSecondLOneTwoZero}{0}
\newcommand{\NumSweepSecondLSixZero}{4}
\newcommand{\NumSweepSecondLThreeZero}{98}
\newcommand{\NumTimPeakMaxSamThree}{42}
\newcommand{\NumToiamAnchorMax}{694}
\newcommand{\NumToiamAnchorMin}{649}
\newcommand{\NumToiamFramesMax}{279}
\newcommand{\NumToiamFramesMin}{82}
\newcommand{\NumToiamJFFwdThree}{87.5}
\newcommand{\NumToiamJFRevThree}{89.7}
\newcommand{\NumToiamMinCells}{1000}
\newcommand{\NumToiamSeqs}{5}
\newcommand{\NumToiamSrcFrames}{800}
\newcommand{\NumTrackMedHela}{42}
\newcommand{\NumTrackMedPsc}{42}
\newcommand{\NumTrackShareHela}{86}
\newcommand{\NumTrackSharePsc}{67}
\newcommand{\NumValMoseVideos}{433}
\newcommand{\NumValOvisVideos}{139}
\newcommand{\NumStrideFourVelOursTwo}{57.9}
\newcommand{\NumStrideFourVelDTwo}{+1.8}
\newcommand{\NumFidFullctlToiam}{64.2}
\newcommand{\NumReproEnvMosevThreeOne}{44.7}
\newcommand{\NumAccRsThreeJfDense}{67.8}
\newcommand{\NumAccRsThreeMsDense}{286}
\newcommand{\NumMsThreeSpdMin}{10.6}
\newcommand{\NumMsThreeSpdMax}{15.6}
\newcommand{\NumMsThreeDJMin}{\ensuremath{-}0.1}
\newcommand{\NumMsThreeDJMax}{+3.2}
\newcommand{\NumToiamFullRefMaxAbs}{0.2}

\abstract{
Segment Anything Models such as \samtwo and \samthree perform full-frame tracking independently for each prompted object.
This makes tracking hundreds or thousands of objects, such as cells and people in crowds, computationally expensive. To reduce this cost, we present \textbf{\ours}, a training-free method that preserves the original model weights, restricts object-specific computation to adaptive windows around each object, and shares object-independent context across all objects.
Specifically, each object maintains a small memory patch, while a shared background memory is computed once per frame. A small number of satellite tokens allow each window to access object-specific memory outside its boundaries.
When tracking \NumStressMaxN{} targets on a single 48\,GiB GPU, \ours runs \NumStressThreeFullSpdOneZeroTwoFour$\times$ to \NumStressFullSpdOneZeroTwoFour$\times$ faster than full-frame tracking with the same \samtwo and \samthree models.
To facilitate research on tracking thousands of objects, we further introduce \textbf{\mosek}, a rendered benchmark containing over a thousand prompted targets per video, on which the released \samtwo, \samthreeone, and \sammt predictors all run out of memory.
\ours tracks all targets in a single streaming pass.
On real-world videos, both \ourstwo and \oursthree maintain tracking accuracy within a 1.5-point margin of their original trackers across all sparse and dense datasets.
}

\metadata[Homepage]{\url{https://FudanCVL.github.io/robotics/sam1k/}}
\metadata[GitHub]{\url{https://github.com/FudanCVL/SAM1K}}
\metadata[Hugging Face]{\url{https://huggingface.co/datasets/FudanCVL/MOSE1K}}
\metadata[Email]{\url{henghui.ding@gmail.com}}

\begin{document}
\addtocontents{toc}{\protect\setcounter{tocdepth}{-1}}
\maketitle

{\centering
\includegraphics[width=0.93\textwidth]{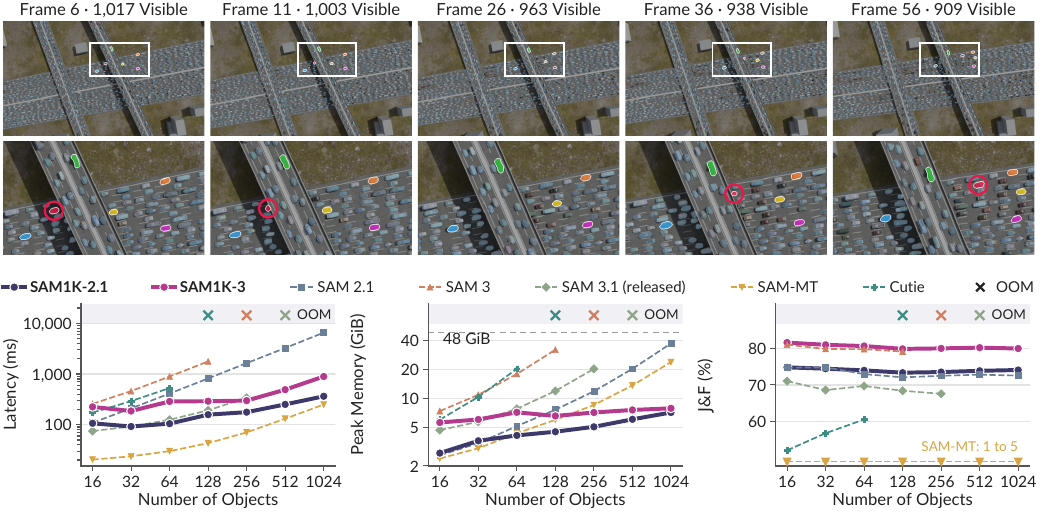}
\captionof{figure}{\textbf{We Propose \ours to Track over a Thousand Objects.} \textbf{Top}, \oursthree tracks every prompted target in a \mosek video, and the enlarged box follows one ringed car under the overpass. \textbf{Bottom}, latency, peak memory and $\jf$ over the \mosek stress clips on one 48\,GiB GPU. Crosses mark methods that run out of memory, and both \ours versions keep $\jf$ stable up to \NumStressMaxN{} objects.}
\label{fig:teaser}
\par}
\vspace{2mm}

\section{Introduction}
\label{sec:intro}

Many video analysis applications require tracking hundreds or thousands of objects per scene, such as monitoring individual nuclei in microscopy videos~\cite{ulman2017ctc,maska2023ctc} or tracking pedestrians and heads in dense crowd surveillance~\cite{dendorfer2020mot20,sundararaman2021crohd}. Promptable video segmentation models like SAM,2~\cite{ravi2025sam2} and \samthree~\cite{carion2025sam3} are well suited for these tasks, enabling class-agnostic segmentation and tracking without category-specific training. Here, we focus on first-frame prompted tracking, where all targets are initialized in the initial frame and propagated throughout the sequence, leaving newly appearing objects and cell divisions beyond our scope.

\samtwo tracks each object independently. For every object and frame, it computes memory attention across all $64\times64$ image tokens, predicts a full-frame mask, and encodes full-frame memory, causing per-frame computation and memory usage to increase with spatial resolution and scale linearly with the number of objects $N$. As shown in the bottom panel of \Cref{fig:teaser}, the fastest official \samtwo configuration requires \NumStressOffLatOneZeroTwoFour\,ms per frame for \NumStressMaxN{} objects. While \samthreeone~\cite{sam31} multiplexes up to sixteen objects per pass, it runs out of memory at \NumStressSamThreeOneOOM{} objects. Meanwhile, \sammt~\cite{shen2026sammt} accepts only point prompts, failing to reliably disambiguate small adjacent targets. Lightweight trackers~\cite{xiong2024efficienttam,zhou2025edgetam} and sparsified variants~\cite{zhang2026efficientsam2,ouyang2026leansam2,mandal2026rs3prune} reduce per-object overhead by a constant factor but still necessitate full-frame processing per target, as compared in \Cref{tab:related}\footnote{Tables and figures with an S prefix are in the appendix.}.

An individual object typically covers only a small region of the frame. The median object in OVIS~\cite{qi2022ovis}, VIPSeg~\cite{miao2022vipseg}, and MOSEv2~\cite{ding2025mosev2} occupies about \NumObjFootprint\% of the token grid. Processing the entire frame independently for each object therefore involves substantial redundant computation across many tracked objects. Object-specific information in memory is also spatially localized. Memories encoded with an object mask and an all-background mask differ mainly within the object region, with the difference decreasing rapidly outside it. However, tracking each object using only an isolated crop is insufficient, as tokens near the object still depend on context from the rest of the frame.

To address this challenge, we introduce \textbf{SAM1K}, which combines local object-specific computation with shared global context without modifying the original model weights. Each object is tracked within an $S\times S$ token window centered around its previous mask. Frame memory is divided into shared background memory and a small object-specific patch. Since background memory is shared across objects, a single full-frame memory-attention pass computes the context outside the windows for all objects. However, this shared context does not contain object-specific pointers. To preserve this information, each window additionally attends to its object's memory and pointers through a small number of \emph{satellite tokens} at positions outside the window, which often overlap across objects. Window sizes are adjusted based on measured computational costs and a soft frame-time target. When tracking only a few objects, \ours uses full-frame windows and recovers the original \samtwo computation. The same windowing, memory factorization, and satellite token mechanisms also apply to \samthree. We evaluate both \ourstwo and \oursthree against their respective original trackers.

Extensive experiments show that \ours runs \NumStressThreeFullSpdOneZeroTwoFour$\times$ to \NumStressFullSpdOneZeroTwoFour$\times$ faster than full-frame tracking with the same models on \NumStressClips{} stress clips with \NumStressMaxN{} objects. On all sparse and dense datasets, both versions maintain tracking accuracy within a 1.5-point margin of their respective base trackers. Our main contributions are summarized as follows:
\begin{itemize}
\item We propose \ours, a training-free windowed tracking method that performs object-specific updates in adaptive local windows, computes shared context once per frame, and factorizes memory into a shared background map and per-object patches. A few satellite tokens preserve object-specific pointers outside the window.

\item We introduce \mosek, a rendered benchmark containing \NumMoseAllVideos{} videos with over a thousand prompted targets each. It enables evaluation of tracking over a thousand objects by comparing each predicted mask with its corresponding ground-truth mask in every frame.

\item We evaluate tracking efficiency and accuracy with up to \NumStressMaxN{} objects, comparing our method \ours against the original trackers, their full-window execution, \samthreeone, \sammt, Cutie, and accelerated SAM,2 variants under a consistent evaluation protocol to ensure fair comparisons.

\end{itemize}

\section{Related Work}
\label{sec:related}

\noindent\textbf{Video Object Tracking and Segmentation.}~Space-time memory networks~\cite{oh2019stm}, XMem~\cite{cheng2022xmem} and Cutie~\cite{cheng2024cutie} match the current frame against stored object memories.
SAM\,2~\cite{ravi2025sam2} extends promptable segmentation~\cite{kirillov2023sam} to video with streaming frame memories and object pointers, and \samthree~\cite{carion2025sam3} adds concept prompts to a SAM\,2 style tracker.
Follow-up work changes which memories are read, through motion-aware selection~\cite{yang2024samurai}, distractor-aware memory~\cite{videnovic2025dam4sam} or memory trees for long videos~\cite{ding2025sam2long}.
Regional memories~\cite{xie2021rmnet,seong2020kmn} restrict matching to the area around the object, whereas \ours changes where each object is computed.
DEVA~\cite{cheng2023deva} and MASA~\cite{li2024masa} associate segments with a separate tracker.
All of these process each object over the full frame, so cost grows with the object count.
AOT~\cite{yang2021aot} and DeAOT~\cite{yang2022deaot} propagate many objects jointly through an identity bank whose capacity bounds the objects per pass.
Two recent methods raise this number by modifying the architecture and weights.
\samthreeone~\cite{sam31} multiplexes up to sixteen objects per pass in a retrained tracker, so cost scales with the group count.
\sammt~\cite{shen2026sammt} trains target queries on a shared scene representation and keeps near single-object cost as targets increase.
\ours instead keeps the released weights and needs no training.
Crowd and cell benchmarks~\cite{dendorfer2020mot20,sundararaman2021crohd,ulman2017ctc,maska2023ctc} contain hundreds of targets per frame, where detection-based trackers~\cite{zhang2022bytetrack} handle fixed categories, while \ours tracks any prompted object.

\begin{figure}[t]
\centering
\includegraphics[width=\colw]{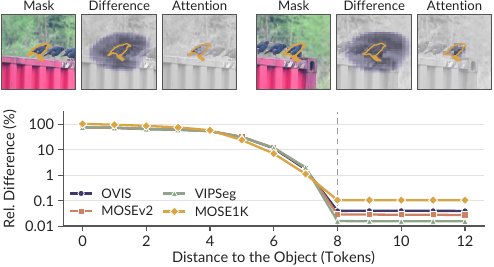}
\vspace{1mm}
\caption{Object Memory against Background Memory. The top row shows two prompted crows with their mask, the difference between object and background memory, and the object query cross-attention eight frames later. Maps are scaled to their maximum, with darker indicating larger values. The bottom plot shows the mean relative difference by distance to the object.}
\label{fig:bgmem}
\end{figure}

\noindent\textbf{Efficient Tracking.}
EfficientTAM~\cite{xiong2024efficienttam}, EdgeTAM~\cite{zhou2025edgetam} and TinySAM\,2~\cite{ding2026tinysam2} retrain lighter encoders and compressed memory attention.
Token pruning keeps the released weights and drops memory tokens~\cite{puspitasari2026stprune,mandal2026rs3prune}.
Efficient-SAM2~\cite{zhang2026efficientsam2} and Lean-SAM2~\cite{ouyang2026leansam2} route background windows through a trained shortcut and keep the most attended memory tokens.
These methods speed up single-object tracking by a constant factor, while each object still attends from every frame token to its own memory bank.
Local attention with global tokens~\cite{beltagy2020longformer,zaheer2020bigbird}, neighborhood and windowed attention~\cite{hassani2023nat,liu2021swin}, token merging~\cite{bolya2023tome} and IO-aware kernels~\cite{dao2022flashattention} lower the cost over many tokens. Attention over disjoint key sets also merges exactly via softmax normalizers~\cite{milakov2018online,juravsky2024hydragen}.
Single-object trackers crop a search region around the last position~\cite{bertinetto2016siamfc,ye2022ostrack}, re-encoding the crop and discarding the rest of the frame.
\ours leaves the image encoder unchanged and restricts every per-object stage to a moving window on shared frame features.
Rotary~\cite{su2024roformer} and sine encodings at absolute positions preserve full-frame geometry for pretrained attention.
\ours uses the softmax normalizer merge to share one background pass across objects. With factorized memory, objects share all work outside their windows at a cost linear in $N$.

\section{Local Memory and Global Context}
\begin{figure}[t]
\centering
\resizebox{\textwidth}{!}{\input{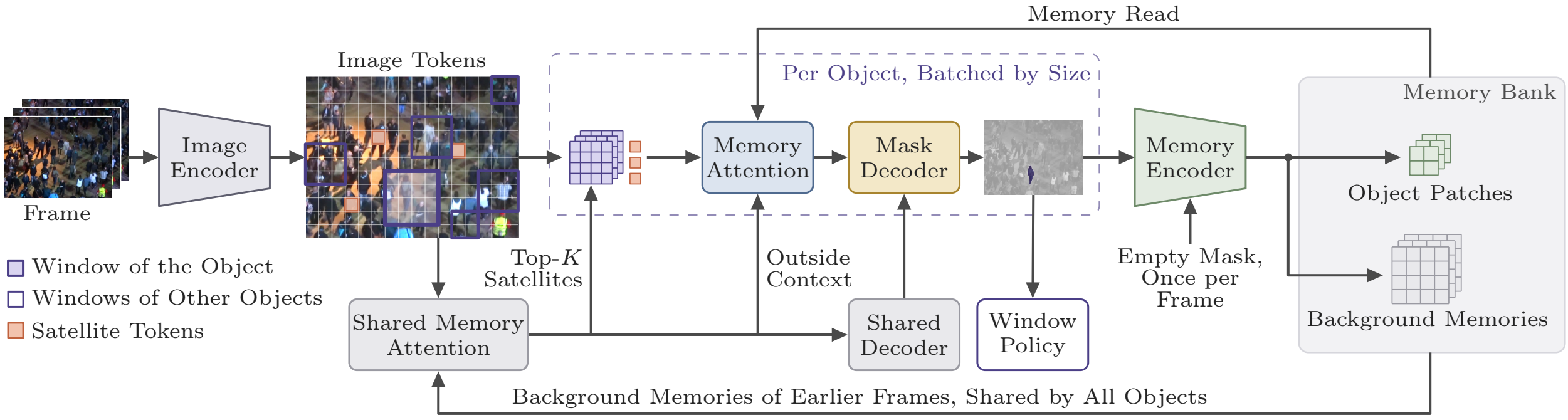}}  %
\vspace{-3mm}
\caption{Overview of \ours on One Frame. Once per frame, one shared pass computes the context outside the windows and one background memory for all objects. Per object, memory attention and the mask decoder run on its window and a few satellite tokens, the mask is predicted inside the window, a small memory patch is stored, and the policy sets the next window.}
\label{fig:method}
\end{figure}

\label{sec:analysis}

\noindent\textbf{Tracking a Single Object.}
We describe the pipeline using \samtwo~\cite{ravi2025sam2}, and the \samthree tracker has the same per-object stages.
A Hiera~\cite{ryali2023hiera} image encoder encodes each frame once into a $G\times G$ token grid, with $G=64$ for $1024\times1024$ inputs.
Every object $o$ at frame $t$ runs three stages.
Memory attention updates all $G^2$ image tokens via self-attention and cross-attention to a memory bank.
The bank stores the prompt frame and up to six recent frames, each with $G^2$ tokens, plus up to sixteen object pointers.
The mask decoder maps the updated and prompt tokens to a mask.
The memory encoder fuses image features with the predicted mask into the frame-$t$ memory of object $o$.

\noindent\textbf{Computational Cost.}
With $m$ memory frames, per-object per-frame self-attention over image tokens costs $O(G^4)$, cross-attention to the bank costs $O(G^2\cdot mG^2)$, and the decoder and memory encoder cost $O(G^2)$.
For $N$ objects, the per-frame cost is $O(N (m+1) G^4)$, and the memory state holds $N m G^2$ tokens.

\noindent\textbf{Object Specificity of the Memory.}
Away from an object, its mask is background, so the memory there depends on the object only within the memory encoder's receptive field.
Four stride-2 $3\times3$ convolutions downsample the mask to the token grid, and two $7\times7$ depthwise convolutions fuse it with image features, reaching seven tokens to each side.
For every annotated object in the first frames of 20 development videos from OVIS~\cite{qi2022ovis}, MOSEv2~\cite{ding2025mosev2}, and VIPSeg~\cite{miao2022vipseg}, we encode the memory with the object mask and with an all-background mask.
Let $\mathbf{m}_o(p)$ and $\mathbf{m}_\varnothing(p)$ be the resulting memory vectors at token $p$, and let $d(p)$ be the Chebyshev token distance from $p$ to the object tokens.
\Cref{fig:bgmem} plots the relative difference at distance $d$, defined as
\begin{equation}
r(d) = \frac{\sum_{o}\sum_{p:\,d(p)=d} \lVert \mathbf{m}_o(p) - \mathbf{m}_\varnothing(p) \rVert_2}{\sum_{o}\sum_{p:\,d(p)=d} \lVert \mathbf{m}_o(p) \rVert_2},
\label{eq:rd}
\end{equation}
which exceeds 100\% where the two vectors point in opposite directions.
It drops from \NumBgRelZero\% on the object to \NumBgRelSix\% at six tokens away.
Past the receptive field, it stays below \NumBgRelFar\% from eight tokens onward on all three datasets.
On the first frames of all \NumBgMoseVideos{} \mosek videos, it drops from \NumBgRelMoseZero\% to \NumBgRelMoseSix\% at six tokens away and stays below \NumBgRelMoseFar\% from eight tokens onward, matching the three real datasets.

This spatial locality motivates restricting object-specific computation to a window around the object while sharing distant memory tokens across objects.

\noindent\textbf{Stages That Require the Full Frame.}
On \NumDiagVideos{} MOSEv2 training videos with 8 to 30 objects, we run the full-frame model and restrict one stage at a time to our policy window of at least 16 tokens.
Restricting the output mask to the window changes $\jf$ by \NumDiagOut{} points.
Restricting image self-attention changes it by \NumDiagSelf{} points, and restricting memory cross-attention changes it by \NumDiagCross{} points.
Self-attention needs the whole-frame image context, and cross-attention needs memory outside the window.
\Cref{sec:method} gives the first one context pass per frame and the second a shared background memory with per-object satellite tokens.

\section{Method}
\label{sec:method}

\ours keeps every module and weight of \samtwo and changes only where the object-specific stages run, as \Cref{fig:method} shows.
Once per frame, it encodes a background memory and runs one memory-attention and decoder pass over the full grid without object pointers.
Each object then updates its window and satellite tokens from its own memory patches and pointers, and reads the shared pass outside the window. The predicted mask then sets the next window.

\noindent\textbf{Windows at Absolute Positions.}
For object $o$ in frame $t$ we choose a square window $W_t^o$ of $S\times S$ tokens with top-left corner $(y_0,x_0)$ in the $G\times G$ grid.
Memory attention takes the image tokens inside $W_t^o$ as queries.
Their sine positional encodings and rotary attention phases~\cite{su2024roformer} are gathered from the full-frame tables at the absolute positions of the window.
Memory tokens are read at the same absolute positions from each memory frame.
Rotary attention depends only on the offset between query and key positions, so a query in the window sees each memory token with the same relative geometry as in the full-frame model.
All windows share the coordinates of the frame, so the shared pass and the outside tokens serve every window.
The mask decoder runs on the updated window tokens using the dense positional encoding, the two high-resolution feature maps, and the prompt embedding cropped to the window.
The decoded low-resolution mask is pasted into a full-frame canvas whose outside value is the constant logit that \samtwo outputs for an object absent from the frame.

\noindent\textbf{Factorized Memory.}
\samtwo stores a $C$-channel memory map $M_t^o\in\mathbb{R}^{G\times G\times C}$ for every object, computed from the image features and the predicted mask.
\Cref{sec:analysis} shows that away from the object, $M_t^o$ is close to the background memory $B_t$ obtained with an all-background mask.
We therefore encode $B_t$ once per frame. For each object, we encode only a patch $P_t^o$ on a region $R_t^o$ that contains its window.
The patch is encoded from the image features and mask cropped to $R_t^o$. The convolutions of the memory encoder see zero padding at the crop border, so tokens near this border differ from a full-frame encoding.
The memory of object $o$ at token $p$ is
\begin{equation}
\hat M_t^o(p) = \begin{cases} P_t^o(p) & p \in R_t^o,\\ B_t(p) & \text{otherwise},\end{cases}
\end{equation}
with the learned no-object embedding added when the object is absent in frame $t$, following SAM\,2.1.
Because $\hat M_t^o$ is defined on the whole grid, windows can move and resize across frames without re-encoding past memories.
Object pointers are unchanged. In the reported configurations, $R_t^o$ equals the window with no margin around it.
The prompt frame is decoded with the full grid, and its memory is factorized in the same way, so no object keeps a full-grid memory.
A \emph{prompt anchor} reads the prompt-frame memory in a second window of the same size around the prompt-frame position of the object, so an object that moves far still matches its prompt.

\noindent\textbf{Context Outside the Window.}
In \samtwo, the self-attention of memory attention also reads image tokens far from the object, and \Cref{sec:analysis} shows that restricting it to the window costs accuracy.
We therefore run memory attention once per frame on the full grid using the background memories of all memory frames and no object pointers.
This shared pass produces states that do not depend on any object.
In every layer, each window reads the self-attention inputs of this pass outside the window as extra keys and values at their absolute positions.
One attention call over the shared keys serves the queries of all windows.
We then subtract the contribution of the keys inside each window from the numerator and normalizer of this call using log-sum-exps.
For a query, let $(\mathbf{y}_Q,\ell_Q)$ be the attention output and log-sum-exp of the scores over the own tokens of its object at $Q=W\cup\mathcal{K}$, its window and satellite positions below, $(\mathbf{y}_G,\ell_G)$ the same over all $G^2$ shared states, and $(\mathbf{y}_{G\cap Q},\ell_{G\cap Q})$ over the shared states at $Q$.
The combined output is
\begin{equation}
\label{eq:lse}
\mathbf{y} = \frac{e^{\ell_Q}\mathbf{y}_Q + e^{\ell_G}\mathbf{y}_G - e^{\ell_{G\cap Q}}\mathbf{y}_{G\cap Q}}{e^{\ell_Q} + e^{\ell_G} - e^{\ell_{G\cap Q}}} ,
\end{equation}
which equals a single softmax attention over the own tokens and the shared states at all other positions, since partial softmax results merge through their normalizers~\cite{milakov2018online}.
The merge is exact, and the approximation comes from using the shared states in place of each object's states outside its window.
\Cref{sec:supp_lse} gives the numerically stable form and its bf16 error.
The mask decoder receives outside context in the same way.
We decode the shared pass once, and the attention from each window's output tokens to the image reads the keys and values of this pass outside the window.
Full windows contain every key and skip both reads, and a frame with only full windows skips the shared pass.

\noindent\textbf{Satellite Tokens.}
Without object pointers, the shared pass gives the same states for every object.
Recomputing the outside states with the pointers of each object would need a full-grid pass per object.
We add $K$ \emph{satellite tokens} per window as a light-weight supplement.
In the first cross-attention layer of the shared pass, an outside token with query $\mathbf{q}$ is scored by $\operatorname{lse}_{j\in\mathcal{P}_o}(\mathbf{q}^\top\mathbf{k}_j/\sqrt{D})-\operatorname{lse}_{j\in\mathcal{B}}(\mathbf{q}^\top\mathbf{k}_j/\sqrt{D})$, where $\mathcal{P}_o$ holds the pointer keys of object $o$, $\mathcal{B}$ the keys of the background memory and $D$ their width.
The $K$ tokens with the highest score join the window as ordinary queries.
They read the memory and the pointers of the object at their own positions, exchange attention with the window tokens, and enter the mask decoder as additional image tokens.
The selected positions often coincide across the objects of a frame and mostly lie off the targets, as \Cref{sec:supp_satland} shows, but each object reads its own memory and pointers there.
\Cref{eq:lse} subtracts the shared states at their positions $\mathcal{K}$ like those inside the window.
A window holds $S^2+K$ queries, and we use $K=64$ for every size, which doubles the queries of the smallest $8\times8$ window.

\noindent\textbf{Adaptive Window Policy.}
Window sizes come from a small set of classes $\mathcal{S}=\{8,12,16,24,32,48,64\}$, which allows batching.
After each frame the window of an object is centered on its predicted mask, and its size is the smallest class that covers the mask extent enlarged by a relative margin of $50\%$ and two tokens on each side.
An allocation target $L$ on the predicted frame time then sets a common lower bound on the window size.
From a fixed cost and a table of the measured cost per object of each class, we pick the largest bound $f$ for which the predicted frame time stays below $L$, and every window is enlarged to at least $f$.
The prediction omits second passes and padding, so $L$ acts as an allocation parameter and the measured frame time can exceed it.
With few objects $f=G$, and the windows shrink only as objects are added.
When even the smallest bound exceeds $L$, typically with many large objects, accuracy takes precedence and the frame time exceeds $L$.

\begin{table}[t]
\centering
\caption{Real Videos under the VOS Protocol. Obj.\ is the median number of objects, ms is the median frame time on the timing subsets with a superscript where a method completes fewer timed videos, and $\Delta\jf$ is the paired difference to the base tracker. $^\dagger$ includes videos scored with the object-chunked reference, and $^*$ averages only over the videos that a method finishes. Of the cell sets below the rule, HeLa-Late and PSC-Late served development. Dense rows add generated targets that load the tracker during inference but are not scored.}
\renewcommand{\arraystretch}{1.1}
\footnotesize
\begin{fittab}{\textwidth}{l|cc|cc|ccc|cc|ccc|cc|cc}
\toprule
\hdrow & \multicolumn{2}{c|}{Statistic} & \multicolumn{2}{c|}{\samtwo} & \multicolumn{3}{c|}{\ourstwo} & \multicolumn{2}{c|}{\samthree} & \multicolumn{3}{c|}{\oursthree} & \multicolumn{2}{c|}{\samthreeone} & \multicolumn{2}{c}{\sammt} \\
\hdrow \multirow{-2}{*}{Dataset} & Vid. & Obj. & $\jf$ & ms & $\jf$ & ms & $\Delta$ & $\jf$ & ms & $\jf$ & ms & $\Delta$ & $\jf$ & ms & $\jf$ & ms \\
\dblrule
OVIS & 139 & 4 & 84.4 & 34 & 84.5 & 34 & +0.1 & 88.2 & 104 & 88.2 & 106 & 0.0 & 86.4 & 74 & 75.9 & 17 \\
MOSEv2 & 433 & 1 & 45.8 & 16 & 46.1 & 20 & +0.3 & 61.6 & 68 & 61.8 & 76 & +0.2 & 46.6 & 74 & 44.5 & 18 \\
OVIS-Dense & 139 & 39 & 85.2 & 265 & 85.1 & 183 & 0.0 & 88.6$^\dagger$ & 532$^{(19)}$ & 88.8 & 313 & +0.2 & 81.8 & 106 & 57.1 & 24 \\
OVIS-DenseXL & 139 & 104 & 85.2$^\dagger$ & 755 & 85.4 & 300 & +0.2 & 88.6$^\dagger$ & 1484$^{(16)}$ & 88.9 & 513 & +0.3 & 79.8 & 185 & 44.9 & 38 \\
\midrule
HeLa-Late & 2 & 214 & 94.4$^\dagger$ & 1360 & 94.4 & 165 & 0.0 & 94.4$^\dagger$ & 1475$^{(1)}$ & 94.8 & 295 & +0.4 & 93.1 & 283 & 3.6 & 55 \\
PSC-Late & 2 & 345 & 79.3$^\dagger$ & 2189 & 79.1 & 178 & \ensuremath{-}0.2 & 81.1$^\dagger$ & OOM & 81.3 & 306 & +0.2 & 79.6 & 426 & 1.6 & 79 \\
\toiam & 10 & 1004 & 64.3$^\dagger$ & OOM & 65.2 & 698 & +0.9 & 88.6$^\dagger$ & OOM & 88.6 & 988 & 0.0 & OOM & OOM & 0.0$^*$ & OOM \\
\bottomrule
\end{fittab}
\label{tab:real}
\vspace{-3mm}
\end{table}

\noindent\textbf{Robust Window Updates.}
Four rules keep an object inside its window and decide when it returns.
\emph{Edge retry} re-tracks an object in the same frame when its mask touches a window side that is not the image border. The second pass uses a window at least twice as large and replaces the first result.
\emph{Delayed shrinking} reduces a window only after the mask fits a smaller class for ten consecutive frames, so an object that leaves the frame or becomes occluded keeps its context.
\emph{Absent search} keeps the last position of an object predicted absent and searches it every frame. Full-grid searches go to the absent objects that have waited longest for one, up to the per-frame allocation target. The remaining absent objects are searched in a window of at least $32$ tokens at their last position.
\emph{Re-detection check} re-tracks an object on the full grid in the same frame when a smaller window finds it again, so the decision to resume is made on the whole frame as in SAM\,2.1.
A cap of \NumCfgRetry{} second passes per frame bounds their cost, and any re-detection beyond the cap is kept unchecked. \Cref{sec:supp_algo} gives the remaining rules.

\noindent\textbf{Efficient Execution.}
Objects are grouped by window size. Each group is split into batches padded to sizes that match the attention kernels by repeating the last object.
A batch holds at most \NumCfgChunk{} full-grid windows to bound activation memory.
We compile the memory attention and decoder once with dynamic shapes and replay them through one CUDA graph per batch shape, removing most kernel launch overhead across the many small batches.

\noindent\textbf{Computational Cost.}
For a window of size $S$ and $m$ memory frames, self-attention within the window costs $O(S^4)$, cross-attention costs $O(S^2\cdot mS^2)$, and the decoder and memory encoder cost $O(S^2)$.
The shared context adds $O(S^2 G^2)$ per window.
Once per frame, the background memory adds one memory encoder pass, and the shared context adds one memory attention pass over the full grid.
These shared passes do not depend on $N$. The frame cost is
\begin{equation}
\begin{gathered}
O\big((m{+}1)G^4\big) + \sum_o O\big(c(S_o)\big), \\
c(S) = (S^2{+}K)\big((m{+}1)S^2 + G^2\big) + G^2,
\end{gathered}
\label{eq:cost}
\end{equation}
where the last term scores the outside tokens against the object pointers, compared with $O(N(m+1)G^4)$ for \samtwo.
The shared-context term $(S_o^2+K)G^2$ dominates for small windows. Because windows have a minimum size, the cost stays linear in $N$ with a smaller slope.
Each object bank stores one patch per memory frame, including the prompt frame, at the window size of that frame. Memory shrinks from $mG^2$ to about $mS^2$ tokens per object, and from $NmG^2$ to about $m\sum_o S_o^2$ across all objects.

\noindent\textbf{Reduction to the Original Model.}
When every window and region cover the full grid in every frame, including the prompt frame, each query attends to the same keys with the same encodings as in \samtwo, and $\hat M_t^o=M_t^o$.
\ours then matches the original computation up to floating-point reordering.
This reduction requires full windows across the entire history, because a full-grid search in a later frame still reads memories from earlier windowed frames.
On a 184-object crowd clip, full-window masks agree with the official \samtwo predictor at \NumAgreeFull\% mean mask IoU, with the remaining difference due to floating-point reordering.

\section{Experiments}
\label{sec:exp}

\noindent\textbf{Experimental Setup.}
All methods run in bfloat16 on a single RTX\,4090 GPU modified to have 48\,GiB of memory, twice its standard capacity. We use the same evaluation protocol for all methods, without imposing per-process memory limits, as detailed in \Cref{sec:supp_protocols}.
\ourstwo, \samtwo, Efficient-SAM2~\cite{zhang2026efficientsam2}, and Lean-SAM2~\cite{ouyang2026leansam2} use the \samtwo Hiera-B+ checkpoint with non-overlapping mask constraints disabled to keep objects independent.
\oursthree uses the \samthree checkpoint.
\samthreeone~\cite{sam31}, \sammt~\cite{shen2026sammt}, and the joint multi-object tracker Cutie~\cite{cheng2024cutie} use their released checkpoints and code, with Cutie at native resolution.
Accuracy is $\jf$~\cite{ponttuset2017davis} in points, averaged over frames, objects, and then videos.
Differences to \samtwo are paired over videos, with 95\% bootstrap intervals over videos or over the targets of all stress clips.
Every method streams its masks out of memory.
The released predictors, whose APIs hold the outputs of every target, are marked OOM where they exhaust the card.
Where a baseline cannot run all targets jointly, its accuracy comes from disjoint object subsets, which keeps the objects of \samtwo independent and approximates the joint \samthree tracker, as \Cref{sec:supp_mose1k} discusses.
Latency is the median wall time per frame after the first, including the image encoder, on an idle GPU after one warm-up pass.
Peak memory is the maximum allocated by PyTorch, including current-frame video-resolution masks, which \oursthree keeps at low resolution and scores in 64-target chunks.
On \mosek, we measure $\mathcal{J}_\text{vis}$ and Corr., the share of masks on the prompted target, on visible target-frames, and FP, the share with a mask, on absent ones.
Speedups are computed on videos completed by both methods and use the fastest of three \samtwo settings per set.
The baseline is \emph{full-window execution}, our implementation with windows at the full grid, which runs the base tracker with the kernels and precision of \ours.

\noindent\textbf{Benchmarks.}
The datasets in \Cref{tab:real} and all other mask-annotated sets follow the semi-supervised VOS protocol, giving every method the same first-frame masks.
Because \sammt accepts only point prompts, its own sampler draws two positive points inside each mask. \samthreeone denotes the public SAM\,3.1 release, whose published code reproduces \NumReproMoseOffThreeOne{} $\jf$ on the MOSEv2 validation set versus the reported \NumReproSamThreeOneMosevOfficial{}. A public issue~\cite{sam31issue} reports a comparable value, and \Cref{sec:supp_sam31} shows that the same scores hold in the officially supported software environment.
\emph{Stress} videos track $N$ targets for $N$ from 16 to \NumStressMaxN{} across the first 100 frames of \NumStressClips{} clips rendered from the same scenes, covering one video per scene type plus a second target sample on the drone video, with each larger target set containing the smaller ones.
In \Cref{tab:real,tab:realseen}, \emph{Sparse} sets are the OVIS~\cite{qi2022ovis} validation videos, all \NumValMoseVideos{} MOSEv2~\cite{ding2025mosev2} validation videos, and the VIPSeg~\cite{miao2022vipseg} validation videos with at least 30 segments truncated to 120 frames.
\emph{Dense} versions of OVIS add SAM\,2 automatic mask generator targets, reaching a median of \NumDsGenMedDenseOvisval{} to \NumDsGenMedDenseXlOvisval{} and a maximum of \NumDsMaxDenseXlOvisval{} targets per video. These extra targets load the tracker during inference and are excluded from scoring.
Sets with suffix T are built identically from training videos that the base trackers may have seen, serving for development, ablations, and diagnostics.
\emph{Cell} sets use the HeLa, PSC, and SIM+ sequences from the Cell Tracking Challenge~\cite{maska2023ctc}. \toiam~\cite{seiffarth2024toiam} splits \NumToiamSeqs{} microbial colonies at the first frame with \NumToiamMinCells{} cells into forward and reversed clips, ignoring frames after a track ends.
\emph{MOTS20}~\cite{voigtlaender2019mots} has four sequences of 525 to 900 frames.
\emph{\mosek} contains \NumMoseVideos{} rendered 300-frame videos with \NumMoseMinTargets{} to \NumMoseMaxTargets{} targets, plus \NumMoseLongVideos{} \emph{Long} 1000-frame videos, and \NumMoseTinyPct\% of its targets are under $16^2$ pixels.
\mosek was rendered after freezing both configurations, and the stride test and velocity-centered windows of \Cref{tab:stride} cover faster motion.
\Cref{sec:supp_protocols,sec:supp_dense,sec:supp_mose1k} detail all datasets and how they were constructed.

\subsection{Scaling and Matched Execution}

The bottom panel of \Cref{fig:teaser} and \Cref{tab:stress} show the scaling over the clips. \samtwo latency grows by \NumStressOffPerObj\,ms per object, reaching \NumStressOffLatOneZeroTwoFour\,ms per frame at \NumStressMaxN{} objects.

\Cref{tab:matched} separates execution from windowing gains. With full windows, the \ours implementation matches the official \samtwo predictor in speed and reduces peak memory from \NumStressOffMemOneZeroTwoFour{} to \NumStressFullMemOneZeroTwoFour\,GiB.
With matched execution, windows speed up \ourstwo by \NumStressFullSpdOneZeroTwoFour$\times$ and \oursthree by \NumStressThreeFullSpdOneZeroTwoFour$\times$.

The factorized memory shrinks the state of all objects by \NumMatchBankRatioTwo$\times$ for \ourstwo, from \NumMatchFullTwoBank{} to \NumMatchOursTwoBank\,GiB, and by \NumMatchBankRatioThree$\times$ for \oursthree, from \NumMatchFullThreeBank{} to \NumMatchOursThreeBank\,GiB.
With streamed outputs, full windows peak at \NumMatchFullStreamTwoGib\,GiB and \ourstwo at \NumMatchOursStreamTwoGib\,GiB, which fits a retail 24\,GiB card at \NumMatchSpdStreamTwo$\times$ the speed.

\samthreeone keeps all object states on the GPU and runs out of memory at \NumStressSamThreeOneOOM{} objects. Cutie runs out of memory from \NumStressCutieOOM{} objects and the \samthree tracker from \NumStressSamThreeOOM{}.
The paired $\jf$ difference between \ourstwo and \samtwo is \NumStressDJOneZeroTwoFour{} points in favor of \ourstwo at \NumStressMaxN{} tracked objects.

\begin{table}[t]
\centering
\caption{Matched Execution at \NumStressMaxN{} Objects, Averaged over the Stress Clips. Full Windows denotes the full-window execution. Outputs specifies the retained outputs, Bank is the memory stored for all objects, and Peak is the peak memory of the whole run.}
\renewcommand{\arraystretch}{1.1}
\footnotesize
\begin{fittab}{\colw}{l|c|c|c|c}
\toprule
\hdrow Method & Outputs & ms & Peak GiB & Bank GiB \\
\dblrule
\samtwo, Official & Video, 16 Fr. & 6553 & 37.0 & -- \\
\samtwo, Full Windows & Video, 1 Fr. & 6446 & 26.4 & 3.50 \\
\quad Streamed & Streamed & 6621 & 8.0 & 3.50 \\
\ourstwo & Video, 1 Fr. & 441 & 24.8 & 0.16 \\
\quad Streamed & Streamed & 363 & 7.1 & 0.16 \\
\midrule
\samthree Tracker & Video, 16 Fr. & OOM & OOM & -- \\
\samthree, Full Windows & Low-Res. & 11,922 & 11.8 & 4.43 \\
\oursthree & Low-Res. & 892 & 7.9 & 0.36 \\
\bottomrule
\end{fittab}
\label{tab:matched}
\end{table}

\begin{table}[t]
\centering
\caption{Results on \mosek with Every Target Scored. $\mathcal{J}_\text{vis}$ and Corr.\ evaluate visible target-frames and FP evaluates absent ones, all in percent. Freed keeps the outputs of the last 16 frames and runs out of memory on one Short video, which is left out of the timing. This video, Long and $\mathcal{J}_\text{vis}$ to FP use 32-target chunks. Chunks tracks 64-target chunks one after another and is not timed. Methods that run out of memory on all Short videos skip Long. Empty Mask predicts nothing in any frame, and Static Mask repeats the prompt mask of each target in every frame.}
\renewcommand{\arraystretch}{1.1}
\footnotesize
\begin{fittab}{\colw}{l|cccccc|cccc}
\toprule
\hdrow & \multicolumn{6}{c|}{Short} & \multicolumn{4}{c}{Long} \\
\hdrow \multirow{-2}{*}{Method} & $\jf$ & $\mathcal{J}_\text{vis}$ & IDF1 & Corr. & FP & ms & $\jf$ & $\mathcal{J}_\text{vis}$ & IDF1 & FP \\
\dblrule
\samtwo & {\scriptsize OOM} & {\scriptsize OOM} & {\scriptsize OOM} & {\scriptsize OOM} & {\scriptsize OOM} & {\scriptsize OOM} & {\scriptsize OOM} & {\scriptsize OOM} & {\scriptsize OOM} & {\scriptsize OOM} \\
\samthreeone & {\scriptsize OOM} & {\scriptsize OOM} & {\scriptsize OOM} & {\scriptsize OOM} & {\scriptsize OOM} & {\scriptsize OOM} & {\scriptsize OOM} & {\scriptsize OOM} & {\scriptsize OOM} & {\scriptsize OOM} \\
\sammt & {\scriptsize OOM} & {\scriptsize OOM} & {\scriptsize OOM} & {\scriptsize OOM} & {\scriptsize OOM} & {\scriptsize OOM} & {\scriptsize OOM} & {\scriptsize OOM} & {\scriptsize OOM} & {\scriptsize OOM} \\
\samtwo{} Freed & 58.8 & 42.6 & 58.7 & 53.3 & 12.8 & 7185 & 50.7 & 22.6 & 34.9 & 15.4 \\
\samthree{} Chunks & 61.5 & 50.7 & 64.2 & 64.7 & 46.5 & -- & 54.0 & 36.9 & 47.3 & 35.9 \\
\midrule
\ourstwo & 61.5 & 45.0 & 60.6 & 56.1 & 15.7 & 897 & 53.1 & 25.5 & 37.8 & 15.2 \\
\oursthree & 65.3 & 51.7 & 66.6 & 64.9 & 31.7 & 1457 & 59.8 & 38.5 & 53.3 & 24.0 \\
\midrule
Empty Mask & 15.6 & 0.0 & -- & 0.0 & 0.0 & -- & 39.8 & 0.0 & -- & 0.0 \\
Static Mask & 6.0 & 2.3 & -- & 1.6 & 100.0 & -- & 2.0 & 0.8 & -- & 100.0 \\
\bottomrule
\end{fittab}
\label{tab:mose1k}
\end{table}

\subsection{Real Videos}

On sparse sets, the policy keeps large windows. \ourstwo stays within \NumRealAbsDMaxSparse{} points of \samtwo at \NumRealSpdLoSparse$\times$ to \NumRealSpdHiSparse$\times$ its speed in \Cref{tab:real,tab:realseen}.
Where the windows shrink, \ourstwo is \NumRealSpdLoDense$\times$ to \NumRealSpdHiDense$\times$ faster on the densified sets and \NumRealSpdMinCells$\times$ to \NumRealSpdMaxCells$\times$ faster on the cells in \Cref{tab:real,tab:realseen}. Its $\jf$ differs by \NumRealDJMinDense{} to \NumRealDJMaxDense{} points on the densified sets and by \NumRealDJMinCells{} to \NumRealDJToiam{} on the cells.
On the \toiam cells, where the released trackers run out of memory, \ourstwo scores \NumRealDJToiam{} points above the chunked \samtwo, which its full-window execution matches at \NumFidFullctlToiam. \oursthree ties the chunked \samthree at \NumRealDJToiamThree{} points on these cells.

At a non-inferiority margin of \NumNIMargin{} points, the lower 95\% bound in \Cref{tab:realci} passes in \NumNIPassDense{} of \NumNITestsDense{} densified comparisons and \NumNIPassSparse{} of \NumNITestsSparse{} sparse comparisons.
Against its full-window execution in \Cref{tab:fullctl}, \ourstwo is \NumFullCtlSpdMinDense$\times$ to \NumFullCtlSpdMaxDense$\times$ faster on densified sets and up to \NumFullCtlSpdMaxCells$\times$ faster on cells, while \oursthree is up to \NumFullCtlThreeSpdMax$\times$ faster.

\noindent\textbf{Instantiation with SAM\,3.}
\oursthree applies the same windows to the \samthree tracker. It stays within \NumRealAbsDMaxSparseThree{} points of \samthree on sparse sets and runs \NumRealSpdLoDenseThree$\times$ to \NumRealSpdHiDenseThree$\times$ faster on densified sets with the same window policy.

\noindent\textbf{Development and Held-Out Sets.}
Configuration values were set on development splits, holding out \mosek and all sets in \Cref{tab:real} except HeLa-Late and PSC-Late, as \Cref{sec:supp_config} details.
\Cref{sec:supp_heldout} adds four cell datasets, and on DAVIS, SA-V and LVOS \ourstwo keeps full windows and matches \samtwo in the official $\jf$, as \Cref{sec:supp_std} shows.

\noindent\textbf{Fully Scored Crowds.}
Because the densified sets score only annotated objects, \Cref{tab:motseg} scores every person in all \NumMotsegSeqs{} held-out MOT20 and HT21 training sequences, up to \NumMotsegPerSegMax{} at once. \ourstwo raises IDF1 from \NumMotsegIdfRef{} to \NumMotsegIdfTwo{}, and \oursthree matches the full-window execution of \samthree while cutting identity switches from \NumMotsegSwRefThree{} to \NumMotsegSwThree.

\begin{figure}[t]
\centering
\setlength{\tabcolsep}{0.6pt}
\renewcommand{\arraystretch}{0.8}
\begin{tabular}{ccc}
{\scriptsize 1028 targets} & {\scriptsize 1636 targets} & {\scriptsize 1265 targets} \\
\includegraphics[width=0.327\linewidth,trim=13.7 135.97 389.16 19.0,clip]{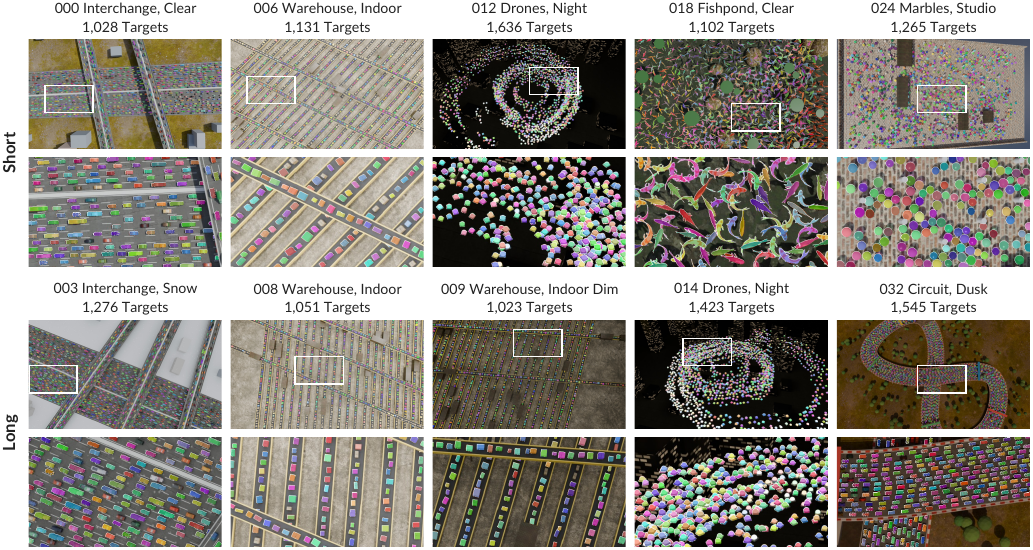} &
\includegraphics[width=0.327\linewidth,trim=207.7 135.97 195.16 19.0,clip]{fig/mose1k_examples.pdf} &
\includegraphics[width=0.327\linewidth,trim=401.7 135.97 1.26 19.0,clip]{fig/mose1k_examples.pdf} \\
\end{tabular}
\caption{Three Videos from \mosek. Colors show the ground-truth masks, and the bottom row zooms into the white boxes.}
\label{fig:mose1k_cases}
\end{figure}

\subsection{Tracking Accuracy on \mosek}

\begin{table}[t]
\centering
\caption{Ablations of \ourstwo. $\jf$ of the full method and change in points on two real sets. Window Only also drops anchor, satellites, decoder context and CUDA graphs.}
\renewcommand{\arraystretch}{1.0}
\footnotesize
\begin{fittab}{\colw}{lcc}
\toprule
\hdrow & \multicolumn{2}{c}{$\jf$ on real sets} \\
\hdrow \multirow{-2}{*}{Variant} & OVIS-D.-T & HeLa-L. \\
\dblrule
\ourstwo & 78.8 & 94.4 \\
\midrule
\multicolumn{3}{l}{\textit{Outside context}} \\
Window-Local Crop & \ensuremath{-}1.9 & \ensuremath{-}0.2 \\
w/o Shared Context & \ensuremath{-}0.2 & \ensuremath{-}0.2 \\
w/o Decoder Context & +0.2 & 0.0 \\
\midrule
\multicolumn{3}{l}{\textit{Factorized memory}} \\
Patch-Only Memory & \ensuremath{-}1.7 & \ensuremath{-}0.1 \\
Per-Object Memory & \ensuremath{-}0.2 & \ensuremath{-}0.1 \\
\midrule
\multicolumn{3}{l}{\textit{Positions}} \\
Local Pos., Window Only & +0.2 & +0.3 \\
Absolute Pos., Window Only & \ensuremath{-}0.1 & +0.2 \\
\midrule
\multicolumn{3}{l}{\textit{Satellite tokens}} \\
w/o Satellites & \ensuremath{-}0.1 & \ensuremath{-}0.2 \\
Random Outside Tokens & \ensuremath{-}0.4 & \ensuremath{-}0.2 \\
Shared per Frame & 0.0 & \ensuremath{-}0.1 \\
\bottomrule
\end{fittab}
\label{tab:abl}
\end{table}

\mosek places over a thousand movable targets in each rendered 3D scene, such as cars on a highway interchange, drones in formation and marbles on a pegged board, as \Cref{fig:mose1k_cases} shows. Lighting and weather vary from clear sky and snow to night and dim indoor light. The renderer gives an exact mask for every target and frame, empty when the target is occluded or out of view, so every visible pixel and every absence is labeled exactly by construction.

The released \samtwo and \samthreeone predictors and \sammt keep the outputs of all targets and run out of memory on all \NumMoseBaseVideos{} videos. No full-frame run of a released predictor fits a \mosek video, so the comparisons below are against chunked references.
\ourstwo and \oursthree track every target in a single streaming run at up to \NumMoseGibTwo{} and \NumMoseGibThree\,GiB.
With outputs older than 16 frames freed, the official \samtwo still runs out of memory on the drone \NumMosePfOOMNoun{} with \NumMosePfOOMMinTargets{} targets and takes \NumMoseSpdPf$\times$ the frame time of \ourstwo on the other videos that both methods finish.

Against the chunked \samtwo, \ourstwo gains \NumMoseDJRef{} points [\NumMoseDJRefLo, \NumMoseDJRefHi], and \oursthree gains \NumMoseDJRefThree{} [\NumMoseDJRefThreeLo, \NumMoseDJRefThreeHi] over the chunked \samthree tracker.
On the identity metrics of \Cref{tab:mose1k}, \oursthree raises IDF1 from \NumMoseIdfRefThree{} to \NumMoseIdfThree{} and $\mathcal{J}_\text{vis}$ from \NumMoseJVisRefThree{} to \NumMoseJVisThree{} on Short, and both on Long. Swaps between targets stay at \NumMoseSwapThree\% against \NumMoseSwapRefThree\%.
\ourstwo raises $\mathcal{J}_\text{vis}$ over the chunked \samtwo from \NumMoseJVisRef{} to \NumMoseJVisTwo{} at a slightly higher FP.
The $\jf$ margin of \oursthree comes mostly from absent frames, where false masks fall from \NumMoseFalseMaskRefThree\% to \NumMoseFalseMaskThree\%. Absent targets are \NumMoseAbsentPct\% of target-frames and score full marks without a mask, so empty masks reach \NumMoseSanJFEmpty{} $\jf$, which visible-frame metrics exclude.

Most losses occur on the drone and fishpond scenes and on targets below $8^2$ pixels, where $\mathcal{J}$ drops to \NumMoseJTinyTwo{} and \NumMoseJTinyThree{} in \Cref{tab:mose1k_scene,tab:mose1k_metrics}. Both versions also lead their chunked base trackers on Long. At stride 4, the margins in \Cref{tab:stride} narrow to \NumStrideFourDTwo{} and \NumStrideFourDThree, and velocity-centered windows restore \NumStrideFourVelDTwo{} points for \ourstwo.

\subsection{Analysis of the Approximation}

\noindent\textbf{Ablation Study.}
Isolated crops and patch-only memory lower $\jf$ in \Cref{tab:abl} by \NumAbtwoNaiveCropDense{} and \NumAbtwoNoBgMemoryDense{} points on OVIS-Dense-T.
Local positions, which cannot place anchor, satellites and decoder context outside the window, change $\jf$ by \NumAbtwoNoAbsolutePosMin{} to \NumAbtwoNoAbsolutePosMax{} points.
Per-object memory or outside context change $\jf$ by at most 0.2 points, so sharing costs little accuracy.
In \Cref{tab:abl_rules}, each rare-event rule changes the mean by at most 0.1 points.
Satellite tokens are a light-weight supplement for object-specific pointers: removing them, replacing them with random tokens, or sharing one selection changes $\jf$ in \Cref{tab:abl} by at most 0.4 points.

\noindent\textbf{Fidelity.}
Against its full-window execution, \ourstwo changes the mean single-object $\jf$ of every set by \ensuremath{-}0.17 to +0.43 points, as \Cref{sec:supp_fid} reports in detail. Full windows and the official predictor agree within one point on \NumFidNoiseMin\% to \NumFidNoiseMax\% of objects, and the windows fall below this floor on the densified, cell and VIPSeg-T sets, down to \NumFidWinMin\% of the objects within one point of full windows.

\section{Conclusion}
\label{sec:conclusion}
\vspace{+2.5mm}

\ours tracks over a thousand objects on one GPU with the released \samtwo and \samthree weights and no training.
It runs the object-specific stages in an adaptive window around each object, and computes the object-independent context once per frame.
The memory of each frame is factorized into a shared background memory and a patch per object.
Each window merges its attention exactly with the shared pass and reads its own memory and pointers at a few satellite tokens outside the window.
Window sizes follow a soft frame-time target, and with full windows from the first frame on, \ours reduces to the base tracker.
The same design carries over from \samtwo to \samthree without changing either model.
With \NumStressMaxN{} targets, the windows make \ourstwo \NumStressFullSpdOneZeroTwoFour$\times$ and \oursthree \NumStressThreeFullSpdOneZeroTwoFour$\times$ faster than full-window execution, and \ourstwo runs \NumStressOffSpdOneZeroTwoFour$\times$ faster than the official \samtwo predictor.
On \mosek, where the released predictors run out of memory, both versions track all targets, and \oursthree raises IDF1 from \NumMoseIdfRefThree{} to \NumMoseIdfThree{} on Short.
On the real videos of \Cref{tab:real}, dataset-level $\jf$ changes by \NumRealHoDJMin{} to \NumRealHoDJMax{} against \samtwo and by 0.0 to \NumRealHoDJMaxThree{} against \samthree, within a 1.5-point margin of both released trackers on every sparse and dense set.

\noindent\textbf{Limitations.}
The frozen allocation target favors speed, and raising it buys accuracy back in proportionally more frame time.
On the densest scenes a small share of videos falls behind the base tracker after long occlusions, and objects that appear after the first frame or divide are outside the first-frame prompted setting that this paper evaluates. Since a new object only adds a window and a memory patch, a detector in the loop could add such objects during tracking.


\clearpage
\beginappendix
\addtocontents{toc}{\protect\setcounter{tocdepth}{1}}
\crefalias{section}{appendix}
\renewcommand{\thetable}{S\arabic{table}}
\renewcommand{\thefigure}{S\arabic{figure}}
\renewcommand{\theequation}{S\arabic{equation}}
\setcounter{table}{0}
\setcounter{figure}{0}
\setcounter{equation}{0}
{\makeatletter
\renewcommand*\l@section{\@dottedtocline{1}{0pt}{2.2em}}
\makeatother
\setlength{\parskip}{0pt}
\tableofcontents}
\vspace{4mm}

\section{Configuration}
\label{sec:supp_config}

\ourstwo and \oursthree each use one configuration in all experiments, frozen before \mosek was rendered.

\noindent\textbf{Development Data.}
Both configurations were developed on training videos and on the cell sets.
Because training videos may be part of the training data of the base trackers, they serve only development.
The sets with the suffix T are built like the sets in \Cref{tab:real}.
OVIS-T and MOSEv2-T take the OVIS and MOSEv2 training videos with at least six objects in the first frame, along with 60 random MOSEv2 training videos with fewer objects.
VIPSeg-T takes all VIPSeg videos with at least 30 segments.
OVIS-Dense-T and OVIS-DenseXL-T are their densified versions, built as described in \Cref{sec:supp_dense}.
\Cref{tab:realdev} repeats the comparison of \Cref{tab:real} on these sets.
The hyperparameters of \ourstwo were chosen on OVIS-T and on 20-video timing subsets of the other T sets.
The per-class costs of the policy were measured on a 30-frame development clip with 16, 64, and 256 pasted sheep.
The score-drop recheck of an earlier version was removed after the ablation in \Cref{tab:abl_rules}, which uses OVIS-Dense-T, HeLa-Late, and MOTS20.
The smallest window of \oursthree was chosen on PSC-Late, HeLa-Late, OVIS-Dense-T, and VIPSeg-T.
The cell sets, MOTS20 and the VIPSeg validation videos, which belong to VIPSeg-T, were therefore seen during development.
The velocity-centered window variant of \Cref{tab:stride} was also chosen during development.
The number of satellite tokens was chosen during development, with the T sets and the cell sets serving as checks.
No value was chosen on the OVIS or MOSEv2 validation videos, whereas the VIPSeg validation videos were seen during development as part of VIPSeg-T.
Both final configurations were then frozen and evaluated once on the OVIS and MOSEv2 validation videos.
The ablation in \Cref{tab:valabl} ran on these videos afterwards without changing any hyperparameter.
The crowd videos and the standard benchmarks were not used for any choice.
\mosek and the stress clips therefore played no role in development, and the validation videos entered only the two evaluations above.

\begin{table}[t]
\centering
\caption{Development Sets from Training Videos. The format follows \Cref{tab:real}.}
\renewcommand{\arraystretch}{1.1}
\setlength{\tabcolsep}{2.2pt}
\footnotesize
\begin{tabular}{l|cc|cc|ccc|cc|ccc|cc|cc}
\toprule
\hdrow & \multicolumn{2}{c|}{Statistic} & \multicolumn{2}{c|}{\samtwo} & \multicolumn{3}{c|}{\ourstwo} & \multicolumn{2}{c|}{\samthree} & \multicolumn{3}{c|}{\oursthree} & \multicolumn{2}{c|}{\samthreeone} & \multicolumn{2}{c}{\sammt} \\
\hdrow Dataset & Vid. & Obj. & $\jf$ & ms & $\jf$ & ms & $\Delta$ & $\jf$ & ms & $\jf$ & ms & $\Delta$ & $\jf$ & ms & $\jf$ & ms \\
\dblrule
MOSEv2-T & 386 & 6 & 80.2 & 46 & 80.1 & 50 & \ensuremath{-}0.1 & 86.7 & 121 & 86.7 & 132 & 0.0 & 81.0 & 74 & 69.3 & 18 \\
OVIS-T & 163 & 7 & 79.2 & 52 & 79.1 & 59 & \ensuremath{-}0.1 & 85.7 & 137 & 85.7 & 141 & 0.0 & 81.7 & 74 & 65.3 & 20 \\
VIPSeg-T & 132 & 35 & 84.9 & 234 & 84.8 & 193 & \ensuremath{-}0.2 & 85.0 & 485 & 84.9 & 297 & \ensuremath{-}0.1 & 80.6 & 106 & 35.1 & 24 \\
OVIS-Dense-T & 60 & 46 & 78.9 & 282 & 78.8 & 222 & \ensuremath{-}0.1 & 86.3$^\dagger$ & 598 & 86.6 & 336 & +0.3 & 74.9 & 106 & 46.1 & 26 \\
OVIS-DenseXL-T & 60 & 99 & 78.9$^\dagger$ & 631 & 79.1 & 326 & +0.2 & 86.3$^\dagger$ & 1216$^{(18)}$ & 86.5 & 505 & +0.2 & 73.2 & 154$^{(19)}$ & 37.4 & 35 \\
\bottomrule
\end{tabular}
\label{tab:realdev}
\end{table}

\noindent\textbf{Hyperparameter Values.}
For \samtwo we time three official settings on each set, the batched eager predictor, the compiled per-object predictor, and the compiled predictor that keeps only the outputs of the last sixteen frames, and report the fastest.
The window classes of \ourstwo are $\{\NumCfgClasses\}$ tokens.
The relative window margin is $50\%$ and the absolute margin two tokens.
The memory patch $P_t^o$ covers the window without an extra halo.
A halo of two or four tokens changes $\jf$ by \NumHaloTwoDJDense{} and \NumHaloFourDJDense{} points on OVIS-Dense-T at about the same latency, so we use none.
A halo of seven tokens, which covers the receptive field of the memory encoder, changes $\jf$ by \NumHaloSevenDJDense{} points on OVIS-Dense-T.
The allocation target is $L=\NumCfgLat$\,ms; for dense scenes with more than 64 objects, \oursthree{} additionally reports the $L{=}600$\,ms operating point, chosen during development.
The adaptive policy predicts the frame time as \NumCfgFixed\,ms plus the sum of the per-object costs in \Cref{tab:cost}, which we measured once on an idle RTX\,4090.
Every window smaller than the grid reads all outside tokens of the shared context pass and takes $K=\NumCfgSat$ satellite tokens.
The costs of \Cref{tab:cost} include them.
At most \NumCfgRetry{} objects per frame are tracked again, after touching a window side or for confirmation, smallest windows first.
Further objects keep the result of their first pass in that frame.
A window shrinks after \NumCfgShrink{} frames.
Absent objects are searched with the full grid while the predicted frame time stays below $L$, starting with the objects whose last full-grid search is oldest, and all others with a window of \NumCfgLost{} tokens at their last position.
A re-detection by a window smaller than the grid is confirmed by a full-grid pass in the same frame when it falls within this cap, and a re-detection beyond the cap is accepted without confirmation and not confirmed later.
The score-drop recheck of the ablation keeps a running average of the positive scores of each object.
When the score of a frame falls below \NumCfgDoubtRatio{} times this average and below \NumCfgDoubtAbs{}, it tracks the object once more with the full grid.
Neither version uses it.
\oursthree uses the window classes $\{\NumCfgThreeClasses\}$ on its $72\times72$ grid, a target of $L=\NumCfgThreeLat$\,ms, a window of \NumCfgThreeLost{} tokens for absent objects and a cost table measured on \samthree in the same way, and shares all other values with \ourstwo.
\samtwo runs with its default video predictor settings except that non-overlapping mask constraints are disabled, which makes every object independent.
The constraint changes the $\jf$ of \samtwo by \NumNonovDJMosevtwo{}, \NumNonovDJOvis{}, \NumNonovDJVipseg{} and \NumNonovDJDenseOvis{} points on MOSEv2-T, OVIS-T, VIPSeg-T and OVIS-Dense-T. Disabling it changes our reference by at most \NumNonovDJMaxAbs{} points in either direction.

\begin{table}[t]
\centering
\caption{Further Ablations on Block-Mean Context, No Satellites at the Same Windows, the Score-Drop Recheck and the Rules for Rare Events. Columns match \Cref{tab:abl} with MOTS20 added. The first three rows complete the component ablations of \Cref{tab:abl} in the main paper.}
\renewcommand{\arraystretch}{1.1}
\footnotesize
\begin{fittab}{\colw}{l|ccc}
\toprule
\hdrow & \multicolumn{3}{c}{$\jf$ on real sets} \\
\hdrow \multirow{-2}{*}{Variant} & OVIS-D.-T & HeLa-L. & MOTS20 \\
\dblrule
\ourstwo & 78.8 & 94.4 & 82.6 \\
\midrule
w/o Satellites, Same Windows & 0.0 & \ensuremath{-}0.2 & 0.0 \\
+ Recheck & \ensuremath{-}0.1 & 0.0 & 0.0 \\
Block-Mean Context & \ensuremath{-}0.2 & +0.3 & 0.0 \\
w/o Prompt Anchor & \ensuremath{-}0.1 & 0.0 & 0.0 \\
w/o Edge Retry & 0.0 & 0.0 & 0.0 \\
w/o Shrink Delay & \ensuremath{-}0.1 & 0.0 & 0.0 \\
w/o Absent Search & +0.1 & 0.0 & 0.0 \\
Fixed Absent Search & \ensuremath{-}0.1 & 0.0 & 0.0 \\
Four Searches & \ensuremath{-}0.1 & 0.0 & 0.0 \\
Fixed Token Budget & +0.5 & 0.0 & \ensuremath{-}1.2 \\
\bottomrule
\end{fittab}
\label{tab:abl_rules}
\end{table}

\noindent\textbf{Ablation Variants.}
Each row of \Cref{tab:abl,tab:abl_rules} modifies the frozen \ourstwo.
\emph{w/o satellite tokens} sets $K=0$ and uses the cost table measured without satellites, allowing larger windows.
\emph{w/o Satellites, same windows} sets $K=0$ and keeps the cost table of \ourstwo, so the policy chooses the same window bound.
\emph{Random outside tokens} keeps $K=64$ and the same cost table, drawing the $K$ outside positions pseudo-randomly in every frame instead of taking those with the highest score.
\emph{w/o decoder context} decodes each window without the keys from the shared decoder pass.
\emph{+ recheck} adds the score-drop recheck described above.
\emph{Window-local crop} treats each window as an isolated image with local positions, zeros outside the stored patches, and no shared context, anchor, satellite tokens, or decoder context. Its features are still cropped from the full-frame image encoding.
\emph{Local positions} assigns the positional encodings of an $S\times S$ image to the queries and memory keys of each window, while the shared states outside the window keep their frame positions. Because the anchor, satellite tokens, and decoder context place tokens outside the window and require frame positions, this variant disables them along with CUDA graphs.
The next row disables the same four components while keeping absolute positions, isolating the effect of the positional encodings.
\emph{Patch-only memory} reads zeros outside the stored patches, and \emph{Per-object memory} encodes and stores the memory of every object on the full grid.
\emph{w/o shared context} removes the shared pass. \emph{Block-mean context} replaces its outside states with means over $8\times8$ blocks, which are read only by windows of up to 24 tokens.
Both variants also remove the satellite tokens and the decoder context, which depend on this shared pass.
\emph{w/o prompt anchor}, \emph{w/o Shrink Delay}, and \emph{w/o edge retry} remove the respective rules, and removing edge retries leaves the confirmation passes uncapped.
\emph{w/o Absent Search} assigns no search window to absent objects. \emph{Fixed absent search} searches at most four absent objects per frame with a \NumCfgLost{}-token window and none on the full grid. \emph{Four searches} uses the earlier policy without confirmation and runs at least four window searches per frame.
\emph{Fixed token budget} replaces the allocation target with a fixed budget of 75,000 window tokens per frame, making window sizes independent of the predicted frame time.
Each rare-event rule changes the mean by at most 0.1 points on every set.

\begin{table}[h]
\centering
\caption{Measured Cost per Object of Each Window Class, Used by the Allocation Policy to Predict the Frame Time.}
\renewcommand{\arraystretch}{1.1}
\footnotesize
\begin{tabular}{l|ccccccc}
\toprule
\hdrow $S$ & 8 & 12 & 16 & 24 & 32 & 48 & 64 \\ \dblrule
ms & 0.07 & 0.12 & 0.23 & 0.63 & 1.4 & 5.0 & 5.7 \\
\bottomrule
\end{tabular}
\label{tab:cost}
\end{table}

\section{Validation and Development Sets}
\label{sec:supp_heldout}

\Cref{tab:heldout} reports intervals, per-video statistics, and frame-time controls for \ourstwo on the validation sets, HSC-Late, and CTC-Unseen.
The first four sets are the OVIS and MOSEv2 validation sets from \Cref{tab:real}. The base tracker is \samtwo for \ourstwo and \samthree for \oursthree, with frame times measured on the timed videos that both methods finish. The symbol $^\dagger$ marks $\jf$ from the object-chunked reference, as in \Cref{tab:real}.
HSC-Late takes the last \NumHoHscFrames{} frames of the two BF-C2DL-HSC training sequences from the Cell Tracking Challenge~\cite{maska2023ctc}, where each cell covers little more than one token.
We ran the final configurations on it as a check without changing any values afterward.

\noindent\textbf{MOSEv2 Validation Videos.}
On the \NumHoVidMosevTwovalall{} sparse videos, \ourstwo stays within one point of \samtwo on \NumHoWithinOneMosevTwovalall{} videos. The mean paired difference is \NumHoDJMosevTwovalall{} points [\NumHoDJLoMosevTwovalall, \NumHoDJHiMosevTwovalall].
\oursthree differs from \samthree by \NumHoDJMosevTwovalallThree{} points on the sparse videos.

\noindent\textbf{Satellite Tokens on Validation Videos.}
\Cref{tab:valabl} removes the satellite tokens or the decoder context from the frozen \ourstwo on the densified validation sets, or replaces the satellites with random outside tokens.
These runs were made after the configuration was frozen and changed no hyperparameter value.
On the OVIS sets, the three variants agree within their intervals.

\noindent\textbf{Where Satellites Land.}\label{sec:supp_satland}
We traced the satellite positions of \oursthree on \mosek video 000.
On video 000, \NumSatOnTgtMoseK\% of the satellites cover a target, whereas targets cover \NumSatTokTgtMoseK\% of all tokens. The rest lie on road margins and grass.
Objects within a frame select largely the same tokens.
The $K$ most selected tokens of a frame receive \NumSatTopShareMoseK\% of all selections on \mosek.
Satellites are not drawn to similar objects.
They form a small set of outside positions shared across objects in a frame, where each object reads its own memory and pointers.

\begin{table}[t]
\centering
\caption{Satellite Tokens and Decoder Context on the Densified Validation Sets. $\Delta\jf$ against \samtwo with 95\% intervals over videos, followed by the number of videos that lose over ten points. Same Windows removes the satellites at the windows of the full method, and Random and Shared draw them at random or select them once per frame for all objects. A dash marks a control not run.}
\renewcommand{\arraystretch}{1.1}
\scriptsize
\begin{fittab}{\textwidth}{l|c|cc|cc|cc|cc|cc|cc}
\toprule
\hdrow & & \multicolumn{2}{c|}{\ourstwo} & \multicolumn{2}{c|}{w/o Satellites} & \multicolumn{2}{c|}{Same Windows} & \multicolumn{2}{c|}{Random} & \multicolumn{2}{c|}{Shared} & \multicolumn{2}{c}{w/o Dec.\ Context} \\
\hdrow \multirow{-2}{*}{Dataset} & \multirow{-2}{*}{Vid.} & $\Delta\jf$ & $<\!-10$ & $\Delta\jf$ & $<\!-10$ & $\Delta\jf$ & $<\!-10$ & $\Delta\jf$ & $<\!-10$ & $\Delta\jf$ & $<\!-10$ & $\Delta\jf$ & $<\!-10$ \\
\dblrule
OVIS-Dense & 139 & 0.0 \scriptsize[\ensuremath{-}0.5, +0.3] & 2 & \ensuremath{-}0.1 \scriptsize[\ensuremath{-}0.5, +0.2] & 1 & \ensuremath{-}0.1 \scriptsize[\ensuremath{-}0.5, +0.2] & 1 & 0.0 \scriptsize[\ensuremath{-}0.4, +0.3] & 1 & -- & -- & 0.0 \scriptsize[\ensuremath{-}0.5, +0.4] & 2 \\
OVIS-DenseXL & 139 & +0.2 \scriptsize[\ensuremath{-}0.1, +0.5] & 0 & 0.0 \scriptsize[\ensuremath{-}0.3, +0.3] & 0 & 0.0 \scriptsize[\ensuremath{-}0.4, +0.3] & 0 & \ensuremath{-}0.1 \scriptsize[\ensuremath{-}0.5, +0.2] & 0 & -- & -- & +0.2 \scriptsize[\ensuremath{-}0.2, +0.6] & 1 \\
\bottomrule
\end{fittab}
\label{tab:valabl}
\end{table}

\noindent\textbf{HSC-Late.}
With the default target, \ourstwo is \NumHoSpdHscLate$\times$ faster than \samtwo and changes $\jf$ by \NumHoDJHscLate{} points. \oursthree changes it by \NumHoDJHscLateThree{} points relative to \samthree.
With $L=1000$\,ms the difference of \ourstwo is \NumHoDJHscLateLOneK{} points, and that of its full-window version, which computes \samtwo and differs from the official predictor only by floating-point noise, is \NumHoDJHscLateFull.

\noindent\textbf{CTC-Unseen.}
After both configurations were frozen we downloaded three further Cell Tracking Challenge datasets that no earlier run had used, Fluo-N2DH-GOWT1, DIC-C2DH-HeLa and PhC-C2DH-U373, and ran each configuration once on all frames of their \NumHoVidIndep{} training sequences.
These videos hold a median of \NumHoObjIndep{} cells, so they test quality on unseen real cells at small scale.
\ourstwo differs from \samtwo by \NumHoDJIndep{} points and \oursthree from \samthree by \NumHoDJIndepThree{} points.

\noindent\textbf{\toiam.}
\toiam~\cite{seiffarth2024toiam} has \NumToiamSeqs{} time-lapse sequences of \NumToiamSrcFrames{} frames with manual segmentation and tracking of every cell.
Because the colonies grow from a few cells, the first frames hold too few targets.
We set the anchor of a sequence to its first frame with \NumToiamMinCells{} tracked cells, which falls between frames \NumToiamAnchorMin{} and \NumToiamAnchorMax.
The forward clip runs from the anchor to the last frame, and the reversed clip runs from the anchor back toward frame 0.
In reversed time, a cell track begins where it ends in the source and ends at the division that created it.
Both clips are prompted with the anchor masks and end with the last annotated prompted cell after \NumToiamFramesMin{} to \NumToiamFramesMax{} frames.
As in the other cell sets, masks come from manual segmentation and frames after a track ends are ignored.
After freezing both configurations, we ran them once on all clips alongside every baseline from \Cref{tab:real}.
\Cref{tab:toiam} lists the results for every clip.
With \oursthree, the reversed clips reach \NumToiamJFRevThree{} $\jf$ and the forward clips reach \NumToiamJFFwdThree.

\begin{table}[t]
\centering
\caption{Every \toiam Clip. $\jf$ of the chunked base trackers and the windowed versions. Cells counts the prompted cells.}
\renewcommand{\arraystretch}{1.1}
\footnotesize
\begin{fittab}{\textwidth}{cc|ccc|cc|cc}
\toprule
\hdrow Seq. & Anchor & Clip & Frames & Cells & \samtwo & \ourstwo & \samthree & \oursthree \\
\dblrule
 &  & Forward & 106 & 1001 & 65.6 & 67.0 & 89.2 & 88.8 \\
\multirow{-2}{*}{00} & \multirow{-2}{*}{694} & Reversed & 87 & 1001 & 67.5 & 68.0 & 90.1 & 90.6 \\
\midrule
 &  & Forward & 133 & 1008 & 64.7 & 66.4 & 89.1 & 89.2 \\
\multirow{-2}{*}{01} & \multirow{-2}{*}{667} & Reversed & 89 & 1008 & 67.9 & 68.4 & 90.3 & 90.7 \\
\midrule
 &  & Forward & 151 & 1008 & 58.3 & 59.4 & 86.5 & 86.0 \\
\multirow{-2}{*}{02} & \multirow{-2}{*}{649} & Reversed & 279 & 1008 & 65.5 & 65.5 & 89.4 & 89.6 \\
\midrule
 &  & Forward & 82 & 1002 & 63.5 & 64.8 & 88.1 & 88.3 \\
\multirow{-2}{*}{03} & \multirow{-2}{*}{674} & Reversed & 86 & 1002 & 66.8 & 67.3 & 89.9 & 90.0 \\
\midrule
 &  & Forward & 113 & 1004 & 60.2 & 61.8 & 85.9 & 85.0 \\
\multirow{-2}{*}{04} & \multirow{-2}{*}{687} & Reversed & 90 & 1004 & 62.7 & 63.2 & 87.7 & 87.5 \\
\bottomrule
\end{fittab}
\label{tab:toiam}
\end{table}

\begin{table}[t]
\centering
\caption{Results on the Validation Sets, HSC-Late and CTC-Unseen. We report $\Delta\jf$ against the base tracker with 95\% intervals, its median, videos within one point, and median frame time in ms over the timed videos finished by both trackers. Indented rows change only the allocation target.}
\renewcommand{\arraystretch}{1.1}
\footnotesize
\setlength{\tabcolsep}{5pt}
\begin{tabular}{l|cc|l|ccc|cc|cc}
\toprule
\hdrow & & & & \multicolumn{3}{c|}{$\jf$} & \multicolumn{2}{c|}{Per Video} & \multicolumn{2}{c}{ms} \\
\hdrow Dataset & Vid. & Obj. & Method & Base & Windowed & $\Delta$ & Med. & $<\!1$ & Base & Windowed \\
\dblrule
 &  &  & \ourstwo & 84.4 & 84.5 & +0.1 \scriptsize[\ensuremath{-}0.1, +0.3] & 0.0 & 131 & 34 & 34 \\
 &  &  & \quad $L\!=\!1000$ & 84.4 & 84.5 & +0.1 \scriptsize[\ensuremath{-}0.1, +0.3] & 0.0 & 131 & 34 & 34 \\
 &  &  & \quad Full Windows & 84.4 & 84.5 & +0.1 \scriptsize[\ensuremath{-}0.1, +0.3] & 0.0 & 129 & 34 & 35 \\
\multirow{-4}{*}{OVIS} & \multirow{-4}{*}{139} & \multirow{-4}{*}{4} & \oursthree & 88.2 & 88.2 & 0.0 \scriptsize[\ensuremath{-}0.1, +0.1] & 0.0 & 133 & 104 & 106 \\
\midrule
 &  &  & \ourstwo & 85.2 & 85.1 & 0.0 \scriptsize[\ensuremath{-}0.5, +0.3] & 0.0 & 120 & 265 & 183 \\
 &  &  & \quad $L\!=\!1000$ & 85.2 & 85.1 & 0.0 \scriptsize[\ensuremath{-}0.3, +0.1] & 0.0 & 135 & 265 & 267 \\
 &  &  & \quad Full Windows & 85.2 & 85.1 & 0.0 \scriptsize[\ensuremath{-}0.3, +0.2] & 0.0 & 135 & 265 & 267 \\
\multirow{-4}{*}{OVIS-Dense} & \multirow{-4}{*}{139} & \multirow{-4}{*}{39} & \oursthree & 88.6$^\dagger$ & 88.8 & +0.2 \scriptsize[\ensuremath{-}0.2, +0.7] & 0.0 & 115 & 532 & 310 \\
\midrule
 &  &  & \ourstwo & 85.2$^\dagger$ & 85.4 & +0.2 \scriptsize[\ensuremath{-}0.1, +0.5] & 0.0 & 116 & 755 & 300 \\
 &  &  & \quad $L\!=\!1000$ & 85.2 & 85.2 & 0.0 \scriptsize[\ensuremath{-}0.2, +0.2] & 0.0 & 133 & 755 & 736 \\
 &  &  & \quad Full Windows & 85.2 & 85.1 & 0.0 \scriptsize[\ensuremath{-}0.3, +0.2] & 0.0 & 134 & 755 & 762 \\
\multirow{-4}{*}{OVIS-DenseXL} & \multirow{-4}{*}{139} & \multirow{-4}{*}{104} & \oursthree & 88.6$^\dagger$ & 88.9 & +0.3 \scriptsize[\ensuremath{-}0.1, +0.8] & 0.0 & 111 & 1484 & 472 \\
\midrule
 &  &  & \ourstwo & 45.8 & 46.1 & +0.3 \scriptsize[\ensuremath{-}0.1, +0.8] & 0.0 & 387 & 16 & 20 \\
 &  &  & \quad $L\!=\!1000$ & 45.8 & 46.1 & +0.3 \scriptsize[\ensuremath{-}0.1, +0.8] & 0.0 & 387 & 16 & 20 \\
 &  &  & \quad Full Windows & 45.8 & 46.1 & +0.3 \scriptsize[\ensuremath{-}0.1, +0.8] & 0.0 & 387 & 16 & 20 \\
\multirow{-4}{*}{MOSEv2} & \multirow{-4}{*}{433} & \multirow{-4}{*}{1} & \oursthree & 61.6 & 61.8 & +0.2 \scriptsize[\ensuremath{-}0.2, +0.7] & 0.0 & 391 & 68 & 76 \\
\midrule
 &  &  & \ourstwo & 62.9 & 61.3 & \ensuremath{-}1.6 & \ensuremath{-}1.6 & 0 & 481 & 87 \\
 &  &  & \quad $L\!=\!240$ & 62.9 & 62.4 & \ensuremath{-}0.6 & \ensuremath{-}0.6 & 1 & 481 & 182 \\
 &  &  & \quad $L\!=\!1000$ & 62.9 & 61.9 & \ensuremath{-}1.0 & \ensuremath{-}1.0 & 1 & 481 & 485 \\
 &  &  & \quad Full Windows & 62.9 & 61.9 & \ensuremath{-}1.0 & \ensuremath{-}1.0 & 1 & 481 & 485 \\
\multirow{-5}{*}{HSC-Late} & \multirow{-5}{*}{2} & \multirow{-5}{*}{74} & \oursthree & 77.0 & 75.6 & \ensuremath{-}1.5 & \ensuremath{-}1.5 & 1 & 1029 & 238 \\
\midrule
 &  &  & \ourstwo & 90.4 & 90.4 & \ensuremath{-}0.1 & 0.0 & 6 & 71 & 72 \\
 &  &  & \quad Full Windows & 90.4 & 90.4 & 0.0 & 0.0 & 6 & 71 & 74 \\
\multirow{-3}{*}{CTC-Unseen} & \multirow{-3}{*}{6} & \multirow{-3}{*}{10} & \oursthree & 89.7 & 89.7 & 0.0 & 0.0 & 6 & 171 & 175 \\
\bottomrule
\end{tabular}
\label{tab:heldout}
\end{table}

\begin{table}[t]
\centering
\caption{Real Sets Seen during Development, in the Format of \Cref{tab:real}. VIPSeg refers to its validation set, which also served development. The cell benchmarks come from Cell Tracking Challenge training sequences, the HeLa-Late and PSC-Late rows also appear in \Cref{tab:real}, and MOTS20 contains four sequences of 525 to 900 frames.}
\renewcommand{\arraystretch}{1.1}
\footnotesize
\begin{fittab}{\textwidth}{l|cc|cc|ccc|cc|ccc|cc|cc}
\toprule
\hdrow & \multicolumn{2}{c|}{Statistic} & \multicolumn{2}{c|}{\samtwo} & \multicolumn{3}{c|}{\ourstwo} & \multicolumn{2}{c|}{\samthree} & \multicolumn{3}{c|}{\oursthree} & \multicolumn{2}{c|}{\samthreeone} & \multicolumn{2}{c}{\sammt} \\
\hdrow \multirow{-2}{*}{Dataset} & Vid. & Obj. & $\jf$ & ms & $\jf$ & ms & $\Delta$ & $\jf$ & ms & $\jf$ & ms & $\Delta$ & $\jf$ & ms & $\jf$ & ms \\
\dblrule
VIPSeg & 16 & 42 & 85.6 & 278 & 85.6 & 213 & 0.0 & 85.3 & 576 & 85.5 & 316 & +0.1 & 82.6 & 107 & 29.9 & 24 \\
HeLa & 2 & 84 & 93.6 & 539 & 94.3 & 135 & +0.7 & 91.1 & 1133 & 90.4 & 311 & \ensuremath{-}0.6 & 91.1 & 146 & 20.0 & 32 \\
HeLa-Late & 2 & 214 & 94.4$^\dagger$ & 1360 & 94.4 & 165 & 0.0 & 94.4$^\dagger$ & 1475$^{(1)}$ & 94.8 & 295 & +0.4 & 93.1 & 283 & 3.6 & 55 \\
SIM+ & 2 & 19 & 87.1 & 129 & 87.3 & 69 & +0.1 & 87.8 & 281 & 88.1 & 170 & +0.3 & 83.7 & 82 & 53.4 & 21 \\
PSC-Late & 2 & 345 & 79.3$^\dagger$ & 2189 & 79.1 & 178 & \ensuremath{-}0.2 & 81.1$^\dagger$ & OOM & 81.3 & 306 & +0.2 & 79.6 & 426 & 1.6 & 79 \\
MOTS20 & 4 & 9 & 82.6 & 68 & 82.6 & 67 & 0.0 & 87.1 & 156 & 87.1 & 166 & 0.0 & 84.2 & 73 & 57.9 & 19 \\
\bottomrule
\end{fittab}
\label{tab:realseen}
\end{table}

\section{Per-Frame Procedure}
\label{sec:supp_algo}
For frame $t$ with memory frames $\mathcal{M}$, the prompt frame and the last six frames as in \samtwo, \ourstwo runs these steps.
\begin{enumerate}
\item Encode the image once, giving the token map $X_t$ and the two high-resolution feature maps.
\item Choose the window of every object from its last mask, and raise all windows to the lower bound $f$ of the adaptive policy. Absent objects receive full-grid searches while the predicted time allows, those with the oldest full-grid search first, and all other absent objects take windows of at least \NumCfgLost{} tokens centered at the position of their last mask.
\item If any window is smaller than the grid, run memory attention on the full grid with the memories $B_s$, $s\in\mathcal{M}$, and no object pointers. Keep, for each layer, the input of its self-attention after the first normalization, together with its key and value projections. Keep the queries of the first cross-attention and the log-sum-exp of their logits over the background memory. Decode the output of this pass once without a prompt and keep the image keys and values of the decoder.
\item Group objects by window size. For each object, score every token outside its window by the log-sum-exp of the logits between the kept cross-attention query and the pointers of the object, minus the kept log-sum-exp over the background memory, and take the $K$ tokens with the highest score as satellites. For each group, gather the queries $X_t$ at the window and satellite positions, and gather the keys and values of every memory frame at the same positions from $\hat M_s^o$. Add the prompt-anchor keys and the object pointers with their temporal encodings. Run the four memory attention layers, where the self-attention of each layer also reads the shared states at all other positions through \Cref{eq:lse}.
\item Decode the window with the satellites as further image tokens and the kept decoder keys at all other positions, upsample only the window tokens, keep the best of the multimask outputs as in \samtwo, and paste the low-resolution logits into a canvas filled with the no-object logit, so the predicted mask of the object is empty everywhere outside its window.
\item Track again, within the cap of \NumCfgRetry{} objects, every object whose mask touches an inner window side, with a window twice as large, and every object found again by a window smaller than the grid, with the full grid, keeping the second result.
\item Encode $B_t$ with the all-background mask, and the patch $P_t^o$ of every object on its window. Store the object pointers and drop the oldest memory frame that leaves the bank $\mathcal{M}$, except the prompt frame, which is kept.
\end{enumerate}
The bank holds $B_s$ once per memory frame and, per object, one patch of $S^2$ tokens per memory frame and one pointer per frame. The outputs are yielded frame by frame and not retained. The tracker holds no masks of earlier frames.

\noindent\textbf{Implementation Details.}
As in \samtwo, an object is present when its object score is positive, and the logits of an absent object are set to the no-object value.
The window of a present object is centered on the bounding box of its mask, sized from the longer side of this box, and shifted to lie inside the grid.
A mask touches a window side when it has a positive logit in the two outermost rows or columns of the low-resolution window logits, which span half a token, on a side that is not the image border.
A second pass uses the smallest class of at least twice the window size and is never followed by a third.
The satellite score comes from the first cross-attention layer, which has a single head in both trackers and needs no reduction over heads. No mask is decoded at a satellite.
The prompt frame is decoded on the full grid from the full prompt masks, so no prompt is cropped.
Its memory is factorized like that of later frames, placing the patch on the window selected by the prompt mask.
When the object score is positive but the mask is empty, the window keeps its last center and takes the size \NumCfgLost{} used for absent objects. The next frame then searches the object as an absent one, while the memory and pointer of the current frame treat it as present, as in \samtwo.

\noindent\textbf{Prompt Anchor.}
\samtwo can match an object against its prompt-frame memory however far it has moved, whereas a window reads this memory only near the current position.
Every window of the reported configurations therefore also reads it in a window of the same size around the prompt-frame position of the object.
Anchor tokens inside the current window or at a satellite position are masked, so no key is read twice. With full windows, the computation still reduces to that of \samtwo.
As \Cref{tab:abl_rules} shows, removing this anchor changes $\jf$ by \NumAbtwoNoAnchorMin{} to \NumAbtwoNoAnchorMax{} points, and it stays part of the frozen configurations.

\noindent\textbf{Lost Objects.}
When a window moves onto a neighbor, the object score usually stays positive. No rule above detects this switch or searches the full grid for the object.

\section{Numerical Accuracy of the Merge}
\label{sec:supp_lse}
\Cref{eq:lse} is exact in exact arithmetic. In \ours, the three partial attentions use bf16 inputs and return bf16 outputs, and only the log-sum-exps and the merge run in fp32.
All terms are scaled by $e^{-\max(\ell_Q,\ell_G)}$, and the outside mass $e^{\ell_G}-e^{\ell_{G\cap Q}}$ is clamped at zero, keeping the denominator at or above the term of the own tokens.
The subtraction in the numerator and the denominator loses precision when almost all shared mass lies at the positions in $Q$, that is, when $e^{\ell_G}$ and $e^{\ell_{G\cap Q}}$ nearly cancel.
We compare the merged output with fp64 attention over the explicitly built union of the window tokens and the shared states outside the window.
The error is the root-mean-square (RMS) of the difference relative to the RMS of the fp64 output, computed per query.
As a floor, we evaluate the same direct attention as the model normally runs, with bf16 inputs and a bf16 output on the same queries.

\noindent\textbf{Synthetic Cases.}
We draw random $64\times64$ grids of keys and values of width 256, with windows of $8^2$, $16^2$ and $32^2$ tokens and 64 satellites.
The window keys equal the shared keys at the same positions plus noise at three scales.
Queries match a window token, match a far shared state, or are random. A logit scale of 1, 4 or 16 concentrates the attention.
In \NumLseSynWithinTen{} of the \NumLseSynCases{} cases, the largest merge error is within 10\% of the largest floor error.
When queries match a window token, which includes the cancellation case, the ratio is at most \NumLseSynInsideRatio{}.
The worst case occurs for random queries at the largest logit scale. Its largest merge error is \NumLseSynMergeMax\%, which is \NumLseSynWorstRatio$\times$ its floor error and the highest ratio among all \NumLseSynCases{} synthetic cases.

\noindent\textbf{Real Runs.}
We sample 256 queries in a random subset of calls for every merge in the self-attention context and the decoder of both versions. We run this on four OVIS-Dense-T videos with CUDA graphs disabled and record the same errors on the actual tensors.
Across the \NumLseThrTwoBfN{} and \NumLseThrThreeBfN{} sampled queries of \ourstwo and \oursthree, the median merge error is \NumLseThrTwoBfErrMed\% and \NumLseThrThreeBfErrMed\%. The floor has a median of \NumLseThrTwoBfFloorMed\%, so for a typical query the merge adds little to the rounding of bf16 attention.
The largest errors occur where the subtraction cancels, which happens in \NumLseThrTwoBfHighins\% and \NumLseThrThreeBfHighins\% of queries that have over 90\% of their shared mass inside the window.
These errors reach \NumLseThrTwoBfSelfErrMax\% and \NumLseThrThreeBfSelfErrMax\% in self-attention, and \NumLseThrTwoBfDecErrMax\% and \NumLseThrThreeBfDecErrMax\% in decoding. The floor reaches up to \NumLseThrThreeBfFloorMax\%.

\noindent\textbf{Merge Terms in fp32.}
The cancellation amplifies the bf16 rounding of the two shared outputs.
We can compute the three partial attentions of every merge in fp32 from the same bf16 inputs. On the same videos, this lowers the largest error to \NumLseThrTwoFpErrMax\% and \NumLseThrThreeFpErrMax\%, close to the largest floor error of \NumLseThrThreeFpFloorMax\%.
Over whole runs, this changes $\jf$ by at most \NumFpAbsDMaxTwo{} points for \ourstwo on OVIS-Dense and OVIS-DenseXL, and by at most \NumFpAbsDMaxThree{} points for \oursthree on OVIS-DenseXL. On the timed OVIS-DenseXL videos, the frame times become \NumFpMsTwo{} and \NumFpMsThree\,ms, compared with \NumFpBaseMsTwo{} and \NumFpBaseMsThree\,ms in bf16.
The fidelity comparisons against full windows in \Cref{sec:supp_fid} therefore include the full effect of the bf16 merge.

\section{Evaluation Protocols}
\label{sec:supp_protocols}

\Cref{tab:protocols} summarizes the protocol of every set, and the paragraphs below give the details.
Every method receives the same first-frame prompts, and \sammt receives two points per target. Following DAVIS, $\jf$ scores an empty mask on an absent target as correct and ignores the frames of a cell after its track ends.

\begin{table}[t]
\centering
\caption{Protocols of the Evaluation Sets. Development gives the role of a set in choosing the configurations of \Cref{sec:supp_config}. Frames gives the first frames of each video unless a range is given. Every method times on the whole 48\,GiB card.}
\renewcommand{\arraystretch}{1.1}
\scriptsize
\begin{fittab}{\textwidth}{l|c|c|c|c|c|c}
\toprule
\hdrow Sets & Development & Frames & Prompts & Scored & Metrics & Timing \\
\dblrule
OVIS, MOSEv2 validation & held out & up to 120 & annotation masks & annotated & $\jf$ & 20 videos, whole card \\
OVIS-Dense, OVIS-DenseXL & held out & up to 60 & annotated + generated & annotated & $\jf$ & 20 videos, whole card \\
VIPSeg validation & seen in VIPSeg-T & up to 120 & annotation masks & annotated & $\jf$ & 16 videos, whole card \\
T sets & development & up to 120 or 60 & as above & annotated & $\jf$ & 20 videos, whole card \\
HeLa, HeLa-Late, SIM+, PSC-Late & development & all or late frames & annotation masks & cells of frame 0 & $\jf$ & all, whole card \\
MOTS20 & development & all, 525 to 900 & annotation masks & annotated & $\jf$ & all, whole card \\
Stress clips & none & 100 & annotation masks & $N$ targets & $\jf$ & all, whole card \\
\mosek Short and Long & none & 300 and 1000 & annotation masks & all targets & $\jf$, $\mathcal{J}_\text{vis}$, IDF1, FP & all, whole card \\
MOT20, HT21, DanceTrack & none & 1000 & masks from boxes & visibility $\geq 0.5$ & box IoU, IDF1, HOTA & 300 frames, whole card \\
\bottomrule
\end{fittab}
\label{tab:protocols}
\end{table}

\noindent\textbf{Hardware and Software.}
Every run uses one GeForce RTX\,4090 board with 48\,GiB of memory, of which PyTorch can allocate 47.4\,GiB. The card runs at the default 450\,W power limit and default clocks with driver 575.51.
The timed runs check free memory at startup or monitor the GPU during execution. Any timed run that detected another process on the card was repeated on an idle card.
Methods based on \samtwo run in PyTorch 2.7.0 with CUDA 12.6, and methods based on \samthree run in PyTorch 2.5.1 with CUDA 12.1.
Peak memory is the maximum memory allocated by PyTorch during the timed pass.
All timed runs, on every set, use the whole card with no per-process fraction and report the maximum PyTorch allocation.
The \samthree{} tracker keeps the outputs of every target and peaks at \NumTimPeakMaxSamThree\,GiB on the dense timed videos where it finishes.
A method that exhausts the card is marked OOM in the ms column or timed on the videos it finishes, while its accuracy is measured in object chunks.

\noindent\textbf{Point Prompts.}
For every target in the first frame, we sample two positive points once using the sampler released with \sammt. This sampler draws points with a fixed seed on a grid inside the mask eroded by ten pixels.
When erosion leaves no pixels, the sampler draws from the un-eroded mask, and a target of one or two pixels receives one point per pixel.
The two points of a target lie on distinct pixels at video resolution.
\sammt takes these points in every experiment because it has no mask input.
All other methods, including \samthreeone, take first-frame masks, except for \samtwo in the same-point test of \Cref{tab:samept}.

\noindent\textbf{SAM\,3.1.}
We run the public code and checkpoint of \samthreeone with first-frame masks, and \Cref{sec:supp_sam31} details this reproduction.
The released predictor holds the states of all objects on the GPU, which determines its memory limit.

\noindent\textbf{Other Memory Networks.}
Cutie runs its cutie-base-mega checkpoint with the evaluation defaults of its release.
In \Cref{tab:stress}, it runs at the native resolution of the stress clip, so its memory grows with the full frame.
We also test it with its internal resolution set to 576 pixels, matching the $1024\times576$ input of SAM on this clip.
At this resolution, it takes \NumStressCutieSixLatSixteen\,ms per frame for 16 targets at \NumStressCutieSixJSixteen{} $\jf$ and runs out of memory at \NumStressCutieSixOOM{} targets.
XMem stores per-object memories in the same way as Cutie, so its memory grows with the target count in the same way.
The released AOT and DeAOT models carry a fixed ten identities per pass.
A thousand targets would need a hundred separate passes over every frame, with no computation shared between them.

\noindent\textbf{Execution Settings.}
\Cref{tab:matrix} lists how each timed method processes the targets for direct comparison of the frame times in \Cref{tab:real,tab:stress}.
All methods run in bfloat16 autocast, and every harness keeps the outputs of the current frame until they are scored.
\ourstwo compiles its image encoder as the compiled \samtwo predictor does and captures its tracking stages in CUDA graphs.
\oursthree also captures its tracking stages in CUDA graphs, while keeping the \samthree mask decoder uncompiled inside them because compiling this decoder changes the output masks.

\begin{table}[t]
\centering
\caption{Execution Settings of the Timed Methods. Input is the longer image side in pixels, Targets per pass is the targets in one forward pass of the tracking stages, History is the stored per-frame outputs, and Outputs is what the harness holds for scoring. Freed keeps 16 frames.}
\renewcommand{\arraystretch}{1.1}
\footnotesize
\begin{fittab}{\textwidth}{l|c|c|c|c|c}
\toprule
\hdrow Method & Input & Targets per pass & Compilation & History & Outputs \\
\dblrule
\samtwo, eager & 1024 & all & none & all or freed & video res., all targets \\
\samtwo, compiled & 1024 & one & max-autotune & all or freed & video res., all targets \\
\ourstwo & 1024 & windows of one size class & cores and CUDA graphs & frames it reads & video res., all targets \\
\ourstwo, full windows & 1024 & full grids, \NumCfgChunk{} per batch & cores and CUDA graphs & frames it reads & video res., all targets \\
\samthree tracker & 1008 & all & none & all or freed & video res., all targets \\
\oursthree & 1008 & windows of one size class & CUDA graphs & frames it reads & low res., chunks of 64 \\
\samthreeone & 1008 & buckets of 16 & none & all or freed & video res., all targets \\
\sammt & 1024 & all, as one object & image encoder & all or freed & video res., all targets \\
Cutie & native or 576 & all, jointly & none & its memory frames & video res., all targets \\
\bottomrule
\end{fittab}
\label{tab:matrix}
\end{table}

\noindent\textbf{Software Environment.}
All runs use one RTX\,4090 with driver 575.51 and the tracker code at fixed commits. SAM\,2.1 runs at commit c2ec8e1 with PyTorch 2.7.0 and CUDA 12.6. \samthree and \samthreeone run at commit bfbed07 with PyTorch 2.5.1 and CUDA 12.1, and \sammt runs with PyTorch 2.8.0 and CUDA 12.8.
The local copy of the \samthree code changes one function that runs only with gradients enabled. All tracking runs in inference mode, where that function is never called.

\noindent\textbf{Random Seeds.}
The prompt-point sampler and the densification use seed 0. The nested target subsets of the stress clips use seed 0, and the second drone sampling uses seed 1.
Every \mosek video renders with the seed listed in \Cref{tab:mose1k_manifest}.
All bootstrap intervals use 2000 resamples of a NumPy generator with seed 0.

\noindent\textbf{Stress Clips.}
The drone stress clip consists of the first 100 frames of rendered video 013 showing drones at night, which is one of the two videos in \Cref{tab:mose1k_manifest} that only provide stress clips. \Cref{tab:stress} adds the first 100 frames of one rendered video from each remaining scene type and a second sampling of targets on the drone video. The tracked targets are drawn at random with one seed among those given in the first frame. Each larger target set contains the smaller ones, and every frame after the prompt frame is scored.

\begin{table}[t]
\centering
\caption{Scaling with the Number of Tracked Targets. The values correspond to \Cref{fig:teaser}, except that the figure shows \ourstwo with streamed outputs. Means are computed over \NumStressClips{} stress clips of 100 frames. Latency is in ms per frame, memory is in GiB, and $\jf$ is in points. OOM marks a method that runs out of memory on any clip, and every other mean covers all clips.}
\renewcommand{\arraystretch}{1.1}
\footnotesize
\begin{fittab}{\textwidth}{c|ccc|ccc|ccc|ccc|ccc|ccc|ccc}
\toprule
\hdrow & \multicolumn{3}{c|}{\samtwo} & \multicolumn{3}{c|}{\textbf{\ourstwo (Ours)}} & \multicolumn{3}{c|}{\samthree} & \multicolumn{3}{c|}{\textbf{\oursthree (Ours)}} & \multicolumn{3}{c|}{\samthreeone} & \multicolumn{3}{c|}{\sammt} & \multicolumn{3}{c}{Cutie} \\
\hdrow \multirow{-2}{*}{$N$} & Lat. & Mem. & $\jf$ & Lat. & Mem. & $\jf$ & Lat. & Mem. & $\jf$ & Lat. & Mem. & $\jf$ & Lat. & Mem. & $\jf$ & Lat. & Mem. & $\jf$ & Lat. & Mem. & $\jf$ \\
\dblrule
16 & 109 & 2.6 & 74.7 & 109 & 2.8 & 74.8 & 258 & 7.4 & 80.9 & 224 & 5.6 & 81.5 & 75 & 4.7 & 71.0 & 20 & 2.4 & 5.4 & 173 & 6.0 & 52.2 \\
32 & 210 & 3.4 & 74.8 & 97 & 4.0 & 74.4 & 460 & 10.9 & 79.8 & 186 & 6.1 & 80.9 & 92 & 5.7 & 68.6 & 24 & 3.0 & 1.9 & 292 & 10.4 & 56.9 \\
64 & 412 & 5.2 & 72.9 & 110 & 5.4 & 74.0 & 893 & 17.9 & 79.7 & 287 & 7.2 & 80.6 & 125 & 7.8 & 69.7 & 30 & 4.4 & 1.3 & 529 & 20.3 & 60.6 \\
128 & 816 & 7.6 & 72.1 & 164 & 7.2 & 73.3 & 1770 & 31.9 & 79.1 & 291 & 6.6 & 79.8 & 192 & 11.9 & 68.4 & 43 & 6.0 & 1.2 & OOM & OOM & OOM \\
256 & 1638 & 11.8 & 72.5 & 192 & 9.6 & 73.5 & OOM & OOM & OOM & 299 & 7.1 & 79.9 & 338 & 20.2 & 67.6 & 70 & 8.5 & 1.8 & OOM & OOM & OOM \\
512 & 3258 & 20.2 & 72.8 & 275 & 15.2 & 73.8 & OOM & OOM & OOM & 491 & 7.6 & 80.1 & OOM & OOM & OOM & 131 & 13.6 & 1.6 & OOM & OOM & OOM \\
1024 & 6553 & 37.0 & 72.6 & 441 & 24.8 & 74.2 & OOM & OOM & OOM & 892 & 7.9 & 79.9 & OOM & OOM & OOM & 250 & 23.8 & 1.7 & OOM & OOM & OOM \\
\bottomrule
\end{fittab}
\label{tab:stress}
\end{table}

\begin{table}[t]
\centering
\caption{Accelerated \samtwo Variants on the Stress Clips. Columns follow \Cref{tab:stress}.}
\renewcommand{\arraystretch}{1.1}
\footnotesize
\begin{fittab}{\textwidth}{c|ccc|ccc|ccc|ccc}
\toprule
\hdrow & \multicolumn{3}{c|}{EdgeTAM} & \multicolumn{3}{c|}{Efficient-SAM2} & \multicolumn{3}{c|}{Lean-SAM2} & \multicolumn{3}{c}{RS$^3$-Prune} \\
\hdrow \multirow{-2}{*}{$N$} & Lat. & Mem. & $\jf$ & Lat. & Mem. & $\jf$ & Lat. & Mem. & $\jf$ & Lat. & Mem. & $\jf$ \\
\dblrule
16 & 54 & 2.4 & 47.6 & 387 & 4.3 & 75.1 & 331 & 2.7 & 71.4 & 82 & 4.6 & 13.2 \\
32 & 100 & 3.4 & 46.3 & 764 & 5.0 & 74.8 & 645 & 3.3 & 71.8 & 174 & 9.4 & 14.1 \\
64 & 189 & 5.4 & 45.9 & 1519 & 6.2 & 73.4 & 1267 & 4.7 & 70.3 & 338 & 17.0 & 6.1 \\
128 & 378 & 9.4 & 46.1 & 3029 & 9.0 & 72.4 & 2526 & 6.6 & 69.3 & 665 & 32.1 & 4.6 \\
256 & 830 & 17.7 & 46.4 & 6044 & 13.7 & 72.5 & 5064 & 9.6 & 70.3 & OOM & OOM & OOM \\
512 & 1669 & 33.7 & 47.1 & 12,066 & 22.6 & 72.7 & 10,055 & 15.5 & 70.5 & OOM & OOM & OOM \\
1024 & OOM & OOM & OOM & 24,140 & 40.2 & 72.3 & 20,017 & 27.4 & 70.5 & OOM & OOM & OOM \\
\bottomrule
\end{fittab}
\label{tab:stressaccel}
\end{table}

\noindent\textbf{Additional Stress Clips.}
\Cref{tab:stress} averages over \NumStressClips{} clips, and \Cref{tab:multiscene} lists each clip at 256 and 1024 targets.
Across the \NumMsClips{} clips, \ourstwo runs \NumMsSpdMinOneZeroTwoFour$\times$ to \NumMsSpdMaxOneZeroTwoFour$\times$ faster than the compiled \samtwo at 1024 targets. Its $\jf$ differs from these runs by \NumMsDJMinOneZeroTwoFour{} to \NumMsDJMaxOneZeroTwoFour{} points.
Its peak memory is at most \NumMsMemMax\,GiB.
\oursthree takes at most \NumMsThreeLatMax\,ms per frame and runs \NumMsThreeSpdMin$\times$ to \NumMsThreeSpdMax$\times$ faster than the full-window execution of \samthree, with $\jf$ differences from \NumMsThreeDJMin{} to \NumMsThreeDJMax{} points.

\begin{table}[t]
\centering
\caption{Stress Clips of Every \mosek Scene Type. Variants (a) and (b) are two target samplings. Base is the frame time in ms of the compiled \samtwo for \ourstwo and of the full-window execution of \samthree for \oursthree, as the official \samthree tracker runs out of memory. Speedup and $\Delta\jf$ are relative to Base, and GiB is the peak memory of \ourstwo.}
\renewcommand{\arraystretch}{1.1}
\footnotesize
\begin{fittab}{\textwidth}{l|cccc|ccccc|cccc}
\toprule
\hdrow & \multicolumn{4}{c|}{\ourstwo, 256 Targets} & \multicolumn{5}{c|}{\ourstwo, 1024 Targets} & \multicolumn{4}{c}{\oursthree, 1024 Targets} \\
\hdrow \multirow{-2}{*}{Clip} & Base & ms & Speedup & $\Delta\jf$ & Base & ms & Speedup & $\Delta\jf$ & GiB & Base & ms & Speedup & $\Delta\jf$ \\
\dblrule
Drones (a) & 1637 & 161 & 10.2$\times$ & +0.8 & 6509 & 303 & 21.5$\times$ & +1.1 & 24.7 & 11,943 & 771 & 15.5$\times$ & +0.8 \\
Drones (b) & 1641 & 153 & 10.7$\times$ & +0.2 & 6523 & 324 & 20.1$\times$ & +0.9 & 24.3 & 11,847 & 765 & 15.5$\times$ & +0.8 \\
Interchange (a) & 1641 & 232 & 7.1$\times$ & +0.2 & 6543 & 517 & 12.7$\times$ & +0.9 & 24.7 & 11,857 & 1120 & 10.6$\times$ & +2.3 \\
Warehouse (a) & 1659 & 205 & 8.1$\times$ & \ensuremath{-}0.4 & 6671 & 473 & 14.1$\times$ & +2.0 & 25.3 & 11,694 & 982 & 11.9$\times$ & +1.2 \\
Fishpond (a) & 1595 & 233 & 6.8$\times$ & +1.9 & 6394 & 672 & 9.5$\times$ & +3.5 & 25.8 & 11,950 & 918 & 13.0$\times$ & +3.2 \\
Marbles (a) & 1633 & 214 & 7.6$\times$ & +0.3 & 6540 & 473 & 13.8$\times$ & +0.5 & 24.6 & 12,221 & 924 & 13.2$\times$ & +1.6 \\
Circuit (a) & 1659 & 146 & 11.4$\times$ & +4.9 & 6689 & 322 & 20.7$\times$ & +3.1 & 24.4 & 11,943 & 766 & 15.6$\times$ & \ensuremath{-}0.1 \\
\bottomrule
\end{fittab}
\label{tab:multiscene}
\end{table}

\noindent\textbf{Sparse Sets.}
These sets track the objects from the first frame, and \Cref{tab:std} scores full videos and all objects with the official evaluation code.

\noindent\textbf{Dense Targets.}
The densified sets of \Cref{sec:supp_dense} add generated targets to annotated videos and score only the annotated objects, so the added targets serve only as load.

\noindent\textbf{Cell Videos.}
Cell Tracking Challenge sequences provide silver-truth segmentations for every frame and tracking markers for identities.
Each segment takes the identity of the marker it overlaps most in pixels.
A segment that overlaps no marker becomes background and is not scored.
When several segments match the same marker, their union forms the mask for that identity.
A marker without a matched segment keeps its remaining marker pixels after removing pixels already assigned to a segment, and the target counts as absent if no pixels remain in that frame.
A track ends at mitosis or when the cell leaves the field of view.
Frames after the end of a track are ignored for that target, so the cell scores measure propagation up to mitosis or exit.
HeLa-Late and PSC-Late start at frames 50 and 240 of both training sequences and run to the end.
A target prompted in the first frame is scored on a median of \NumTrackMedHela{} frames in HeLa-Late and \NumTrackMedPsc{} in PSC-Late, covering on average \NumTrackShareHela\% and \NumTrackSharePsc\% of the frames of the clip.

\noindent\textbf{Crowd Videos.}
The crowd videos in \Cref{tab:mot,tab:motid} take the first 1000 frames of MOT20-03 and MOT20-05 from MOT20~\cite{dendorfer2020mot20}, HT21-02, HT21-03 and HT21-04 from the CroHD head-tracking benchmark HT21~\cite{sundararaman2021crohd}, and the DanceTrack validation videos~\cite{sun2022dancetrack}.
The shorter HT21-04 sequence uses all of its frames.
\Cref{tab:motseg} evaluates all \NumMotsegSeqs{} MOT20 and HT21 training sequences in 200-frame segments. Each segment is prompted with every visible person, which evaluates \NumMotsegIds{} identities, up to \NumMotsegIdsMax{} in one sequence.

\begin{table}[t]
\centering
\caption{Crowd Tracking with Re-Prompting Every 200 Frames. IDF1 and identity switches (Sw.) are computed over each sequence with its segments joined. Box IoU is in points.}
\renewcommand{\arraystretch}{1.0}
\footnotesize
\begin{fittab}{\colw}{l|cc|c|c}
\toprule
\hdrow Method & IDF1 & HOTA & Sw. & IoU \\
\dblrule
\samtwo & 56.3 & 40.4 & 3257 & 58.0 \\
\ourstwo & 58.2 & 41.0 & 2621 & 58.1 \\
\midrule
\samthree, Full Windows & 66.5 & 46.3 & 2849 & 63.1 \\
\oursthree & 66.8 & 46.4 & 1847 & 62.6 \\
\oursthree, $L{=}600$ & 66.9 & 46.4 & 2074 & 62.9 \\
\bottomrule
\end{fittab}
\label{tab:motseg}
\end{table}

MOT20 and HT21 annotate boxes only.
We select first-frame pedestrian or head boxes with visibility at least $0.3$ and convert them into a label map using the \samtwo image predictor with box prompts.
Overlapping pixels go to the box that reaches lower in the image, which is usually the nearer person.
Every method takes this label map as its first-frame prompt, matching the first-frame masks of the other sets, while \sammt receives points sampled from it.
In later frames, a target is scored when its ground-truth box has visibility at least $0.5$, using the IoU between that box and the bounding box of the predicted mask.
An empty prediction scores zero, and frames where the target is absent or occluded are ignored. In \Cref{tab:mot}, we measure latency over the first 300 frames on the full 48\,GiB card, and the baselines free stored outputs older than 16 frames as on the stress clips.

\begin{table}[t]
\centering
\caption{Results on 1000-Frame Crowd Videos. Box IoU in points over all frames and latency in ms per frame over the first 300 frames. The DanceTrack row averages over all validation videos and covers \samtwo and \ourstwo only.}
\renewcommand{\arraystretch}{1.1}
\footnotesize
\setlength{\tabcolsep}{4pt}
\begin{tabular}{l|c|cc|cc|cc|c|cc}
\toprule
\hdrow & & \multicolumn{2}{c|}{\samtwo} & \multicolumn{2}{c|}{\samthreeone} & \multicolumn{2}{c|}{\ourstwo} & \samthree & \multicolumn{2}{c}{\oursthree} \\
\hdrow Video & $N$ & IoU & ms & IoU & ms & IoU & ms & IoU & IoU & ms \\
\dblrule
MOT20-03 & 73 & 56.5 & 509 & 48.8 & 139 & 54.9 & 176 & 57.6 & 55.8 & 311 \\
MOT20-05 & 184 & 62.6 & 1250 & 54.6 & 262 & 62.5 & 302 & 66.9 & 63.1 & 419 \\
HT21-02 & 227 & 39.1 & 1538 & 44.3 & 325 & 40.9 & 320 & 48.5 & 49.7 & 490 \\
HT21-03 & 99 & 33.4 & 674 & 36.4 & 176 & 34.9 & 187 & 48.3 & 48.0 & 301 \\
HT21-04 & 159 & 36.0 & 1085 & 41.2 & 231 & 37.3 & 254 & 48.5 & 48.3 & 366 \\
\midrule
DanceTrack (25) & 8.5 & 65.5 & -- & -- & -- & 66.2 & 62 & -- & -- & -- \\
\bottomrule
\end{tabular}
\label{tab:mot}
\end{table}

\noindent\textbf{Identity Metrics.}
Hypotheses are the bounding boxes of non-empty predicted masks for the prompted targets.
Ground truth consists of the boxes of the same targets with visibility at least $0.5$, while boxes with lower visibility serve as ignore regions as in MOTChallenge.
In each frame, the Hungarian algorithm matches hypotheses to ignore regions at box IoU $0.5$, and matched hypotheses are removed regardless of identity.
Predicting a target that is unannotated in a frame counts as a false positive.
Unprompted people have no ground truth, so a track that drifts onto one also counts as a false positive.
The Hungarian algorithm in motmetrics~1.4~\cite{heindl2017motmetrics} matches the remaining hypotheses one-to-one to the ground truth at box IoU $0.5$.
When two hypotheses fall on the same person, the second counts as a false positive.
IDF1~\cite{ristani2016idf1}, identity switches, and fragmentations follow the standard definitions.
IDF1 finds a global one-to-one correspondence between hypothesis and ground-truth tracks that need not match the prompted identity.
\mosek therefore also reports the fraction of target-frames that preserve the prompted identity.
TrackEval~1.3~\cite{luiten2020trackeval} computes HOTA, DetA, and AssA~\cite{luiten2021hota} from the full box-IoU matrix of the hypotheses remaining after the ignore step, averaging over all 19 localization thresholds.
\Cref{tab:motid} lists all metrics per video for the reference and for \ourstwo.

\begin{table}[t]
\centering
\caption{Identity Metrics per Crowd Video. Each cell gives \samtwo reference / \ourstwo. IDF1, HOTA, DetA, AssA and recall are in points. False positives (FP), misses (FN), identity switches and fragmentations are counts summed over the whole video.}
\renewcommand{\arraystretch}{1.1}
\footnotesize
\setlength{\tabcolsep}{4pt}
\resizebox{\textwidth}{!}{\begin{tabular}{l|ccccc|cccc}
\toprule
\hdrow Video & IDF1 & HOTA & DetA & AssA & Recall & FP & FN & ID sw. & Frag. \\
\dblrule
HT21-02 & 29.1 / 32.8 & 24.9 / 27.0 & 17.1 / 19.3 & 36.7 / 38.3 & 38.9 / 40.8 & 104,656 / 88,993 & 52,476 / 50,810 & 162 / 116 & 2735 / 2236 \\
HT21-03 & 25.4 / 29.9 & 17.8 / 22.1 & 14.1 / 16.7 & 22.6 / 29.5 & 35.8 / 37.4 & 45,821 / 36,121 & 23,048 / 22,471 & 129 / 140 & 1274 / 1175 \\
HT21-04 & 27.7 / 32.6 & 22.5 / 25.8 & 15.5 / 17.9 & 32.9 / 37.6 & 43.3 / 46.3 & 85,764 / 71,348 & 33,641 / 31,846 & 208 / 179 & 1742 / 1338 \\
MOT20-03 & 59.0 / 64.1 & 35.1 / 38.4 & 32.3 / 35.9 & 38.4 / 41.2 & 84.0 / 83.5 & 21,042 / 15,862 & 3732 / 3854 & 170 / 122 & 395 / 339 \\
MOT20-05 & 53.1 / 56.9 & 36.8 / 38.4 & 28.2 / 30.3 & 48.7 / 49.1 & 85.0 / 86.1 & 48,808 / 42,754 & 5631 / 5223 & 147 / 101 & 450 / 414 \\
\midrule
All & 35.3 / 39.6 & 27.0 / 29.6 & 19.3 / 21.7 & 38.6 / 41.1 & 51.0 / 52.8 & 306,091 / 255,078 & 118,528 / 114,204 & 816 / 658 & 6596 / 5502 \\
\bottomrule
\end{tabular}}
\label{tab:motid}
\end{table}
HT21 head boxes are much smaller than the predicted head-and-shoulder masks, so both methods score low there under box IoU.
We therefore also report a coverage matching, where a pair is admissible when the predicted box covers at least half of the ground-truth box.
Under this matching, \ourstwo reaches an IDF1 of \NumMotIdfCovOurs{} with \NumMotIdswCovOurs{} switches, and the reference reaches \NumMotIdfCovRef{} with \NumMotIdswCovRef{} switches.

\noindent\textbf{Object-Chunked Reference.}
When \samtwo runs out of memory on a video, we split the objects into disjoint subsets, track each subset with the official predictor and merge the results.
With non-overlapping constraints disabled, \samtwo processes each object independently, so the subsets change its masks only through batched execution. On \toiam, the full-window execution of \ourstwo, which reduces to \samtwo, stays within \NumToiamFullRefMaxAbs{} points of this reference on every clip.

\section{Construction of \mosek}
\label{sec:supp_mose1k}

\mosek videos are rendered with Blender Cycles at $1920\times1080$ pixels.
Each scene type places over a thousand movable targets in a 3D scene, such as cars on a highway interchange, drones in formation, marbles on a pegged board and cars on a race circuit.
Lighting and weather vary per video, with clear sky, snow, dusk, night, studio light and bright or dim indoor light.
Every frame stores an index map of the visible pixels of all objects. The masks are exact, and a target that is fully occluded or outside the image has an empty mask.
Targets are the objects visible in the first frame, and their first-frame masks are the prompts.
The videos are image sequences without a native frame rate, and the attributes below assume 20 frames per second.
In \Cref{tab:mose1k}, Corr.\ is the share of visible target-frames whose mask has IoU $\geq0.5$ with its own target, and ms is the median frame time over videos run alone. A mask that has IoU $\geq0.5$ with another target counts as a swap, which measures how often a track moves onto a neighbor. Swaps occur on \NumMoseSwapTwo\% of the visible target-frames for \ourstwo and \NumMoseSwapRef\% for \samtwo. For \oursthree and \samthree they occur on \NumMoseSwapThree\% and \NumMoseSwapRefThree\%. \samtwo runs out of memory on the drone \NumMosePfOOMNoun{} with old outputs freed. For those videos, its accuracy comes from target chunks and its frame time from the other videos.

\begin{figure}[t]
\centering
\includegraphics[width=\textwidth]{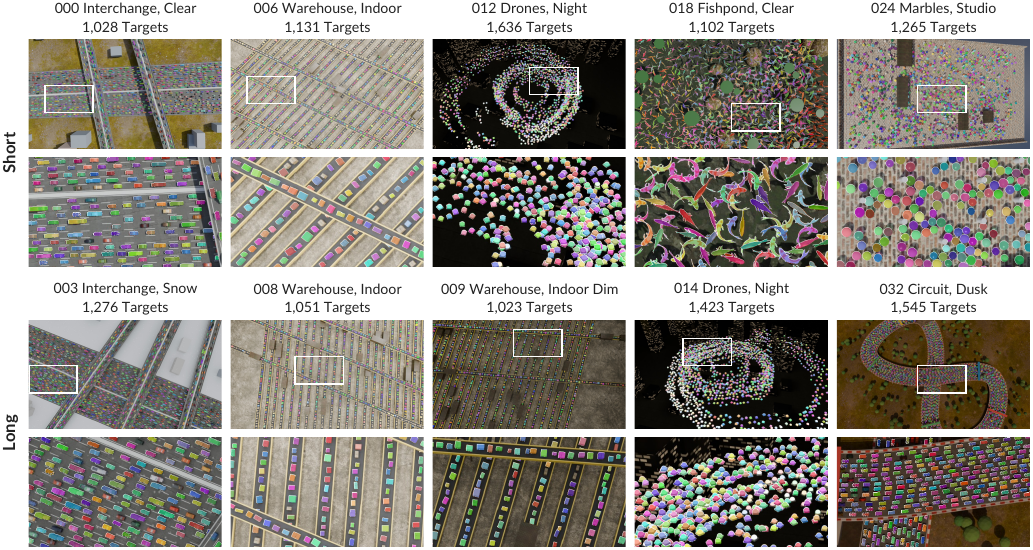}
\vspace{-5mm}
\caption{Every Video of \mosek. Frame 151 of the five Short videos above and the five Long videos below with the ground-truth masks of all targets, and under each frame the region with the most targets at full resolution, outlined in white in the frame above.}
\label{fig:mose1k_examples}
\end{figure}

\Cref{fig:mose1k_examples} shows one frame of every video.
\Cref{tab:mose1k_manifest} lists every rendered video used in this paper, the ten videos of \mosek and the two further rendered videos, 013 and 031, that provide only stress clips and no \mosek results.

\begin{figure}[t]
\centering
\includegraphics[width=\textwidth]{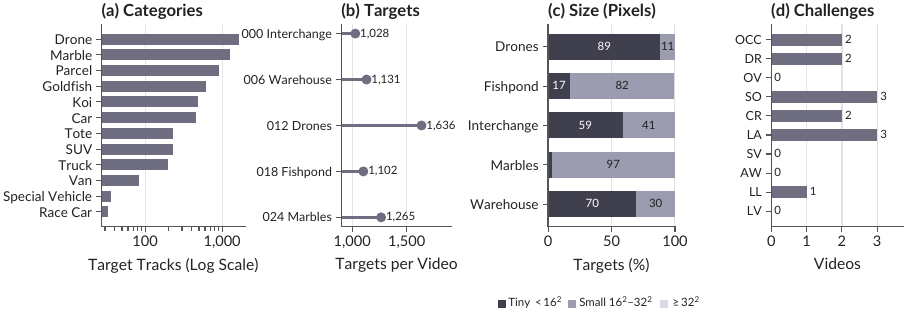}
\vspace{-7mm}
\caption{Statistics of the \mosek Short Split. (a) Tracks per category. (b) Targets per video. (c) Share of targets by median area in pixels. (d) Videos per attribute, covering heavy occlusion (OCC), disappear-reappear (DR), out of view (OV), small objects (SO), crowding (CR), look-alikes (LA), scale variation (SV), adverse visibility (AW), low light (LL) and long video (LV). All panels count its \NumMoseVideos{} videos.}
\label{fig:mose1k_stats}
\end{figure}

\begin{table}[t]
\centering
\caption{Videos of \mosek. Scene-program seed, number of targets, centroid shift per frame over the square root of target area as median (Mot.) and 90th percentile (P90), and percent of targets visible in the last frame (Vis.). Stress marks the stress clips of a video.}
\renewcommand{\arraystretch}{1.1}
\footnotesize
\begin{fittab}{\textwidth}{c|c|cc|ccc|ccc|c}
\toprule
\hdrow ID & Split & Scene & Condition & Seed & Frames & Targets & Mot. & P90 & Vis. & Stress \\
\dblrule
000 & Short & Interchange & Clear & 0 & 300 & 1028 & 0.09 & 0.29 & 60 & Yes \\
003 & Long & Interchange & Snow & 3 & 1000 & 1276 & 0.13 & 0.30 & 2 & -- \\
006 & Short & Warehouse & Indoor & 100 & 300 & 1131 & 0.11 & 0.16 & 52 & Yes \\
008 & Long & Warehouse & Indoor & 102 & 1000 & 1051 & 0.15 & 0.20 & 1 & -- \\
009 & Long & Warehouse & Indoor Dim & 103 & 1000 & 1023 & 0.10 & 0.13 & 18 & -- \\
012 & Short & Drones & Night & 200 & 300 & 1636 & 0.11 & 0.40 & 94 & -- \\
013 & Stress & Drones & Night & 201 & 300 & 1495 & 0.07 & 0.11 & 95 & a, b \\
014 & Long & Drones & Night & 202 & 1000 & 1423 & 0.11 & 0.32 & 91 & -- \\
018 & Short & Fishpond & Clear & 300 & 300 & 1102 & 0.09 & 0.30 & 86 & Yes \\
024 & Short & Marbles & Studio & 400 & 300 & 1265 & 0.05 & 0.08 & 68 & Yes \\
031 & Stress & Circuit & Overcast & 501 & 300 & 1324 & 0.04 & 0.10 & 94 & Yes \\
032 & Long & Circuit & Dusk & 502 & 1000 & 1545 & 0.03 & 0.09 & 66 & -- \\
\bottomrule
\end{fittab}
\label{tab:mose1k_manifest}
\end{table}
\Cref{fig:mose1k_stats} and \Cref{tab:mose1k_stats} summarize the \NumMoseVideos{} Short videos of 300 frames.
They hold \NumMoseTracks{} target tracks of \NumMoseCategories{} categories and about \NumMoseMasksM{} million target masks.
A video has a median of \NumMoseMedTargets{} targets, and the median target covers \NumMoseMedArea{} pixels in a $1920\times1080$ frame.
\NumMoseTinyPct\% of the targets are smaller than $16^2$ pixels, less than one token of SAM.
Attributes are computed from the masks with the same thresholds for every video.
Occlusion (OCC) marks videos where at least 25\% of the targets are fully hidden on some frame.
Disappear-reappear (DR) and out of view (OV) need 10\% of the targets to vanish for at least one second or to leave the image and come back.
Small objects (SO) need half of the targets below $16^2$ pixels.
Crowding (CR) and look-alikes (LA) need a median of at least six other targets, or four of the same category, within three body sizes.
Scale variation (SV) needs 20\% of the targets to change their visible area by more than four times.
Adverse visibility (AW) covers rain, snow, fog and murky water, and low light (LL) covers night, dusk and dim indoor light.
Long videos (LV) need at least 2500 frames as in MOSEv2, so the attribute applies to no evaluated video, not even the 1000-frame Long split.

\begin{table}[t]
\centering
\caption{Results on \mosek by Scene Type. We report $\jf$, median frame time in ms and peak memory in GiB, with methods named as in \Cref{tab:mose1k}. The object-chunked \samthree reference gives accuracy only and is not timed because it runs its target chunks one after another.}
\renewcommand{\arraystretch}{1.1}
\footnotesize
\begin{minipage}{.85\textwidth}
\begin{fittab}{\colw}{l|ccccc|ccc}
\toprule
\hdrow Method & Interchange & Warehouse & Drones & Fishpond & Marbles & All & ms & GiB \\
\dblrule
\samtwo & OOM & OOM & OOM & OOM & OOM & OOM & OOM & OOM \\
\samtwo{} Freed & 73.8 & 67.8 & 36.1 & 34.2 & 81.9 & 58.8 & 7185$^{(4)}$ & 43.8 \\
\samthree{} Chunks & 68.5 & 78.4 & 46.7 & 41.6 & 72.4 & 61.5 & -- & -- \\
\samthreeone & OOM & OOM & OOM & OOM & OOM & OOM & OOM & OOM \\
\sammt & OOM & OOM & OOM & OOM & OOM & OOM & OOM & OOM \\
\midrule
\ourstwo & 77.1 & 72.7 & 37.9 & 37.1 & 82.7 & 61.5 & 897 & 36.3 \\
\oursthree & 77.5 & 80.7 & 46.5 & 45.2 & 76.7 & 65.3 & 1457 & 8.0 \\
\bottomrule
\end{fittab}
\end{minipage}
\label{tab:mose1k_scene}
\end{table}

\begin{table}[t]
\centering
\caption{Properties of \mosek Videos. We list median target area in pixels, shares in percent of targets fully hidden on some frame (Occ.) or disappearing and reappearing (D.-R.), and median number of other targets within three body sizes (Neighb.).}
\renewcommand{\arraystretch}{1.1}
\footnotesize
\begin{fittab}{.85\linewidth}{l|ll|cc|cccc|l}
\toprule
\hdrow Video & Scene & Condition & Frames & Targets & Area & Occ. & D.-R. & Neighb. & Attributes \\
\dblrule
000 & Interchange & Clear & 300 & 1028 & 243 & 20 & 17 & 5 & DR SO \\
006 & Warehouse & Indoor & 300 & 1131 & 211 & 22 & 14 & 2 & DR SO \\
012 & Drones & Night & 300 & 1636 & 159 & 40 & 7 & 6 & OCC SO CR LA LL \\
018 & Fishpond & Clear & 300 & 1102 & 421 & 9 & 7 & 5 & LA \\
024 & Marbles & Studio & 300 & 1265 & 401 & 36 & 8 & 8 & OCC CR LA \\
\bottomrule
\end{fittab}
\label{tab:mose1k_stats}
\end{table}

\noindent\textbf{Evaluation Metrics.}
Every target is scored on every frame after the prompt frame, and every frame counts because targets do not divide.
$\jf$ follows DAVIS, where $\mathcal{J}$ is 1 when both the ground truth and prediction are empty. The boundary tolerance of $\mathcal{F}$ is 0.8\% of the image diagonal, or about 18 pixels at $1920\times1080$.
The identity metrics evaluate visible target-frames where the ground truth is not empty, using the label map that assigns each pixel to the target with the highest positive logit.
A visible target-frame is correct when the predicted mask has an IoU of at least 0.5 with its own ground truth. It is swapped when it misses its own ground truth and has an IoU of at least 0.5 with another target, and lost otherwise.
Correct is the share of visible target-frames on the prompted identity.
IDF1 matches predicted and true tracks one-to-one to maximize matched frames at mask IoU $\geq0.5$, following the box-level formulation~\cite{ristani2016idf1}.
\Cref{tab:mose1k_metrics} also reports $\mathcal{J}$ over visible frames, $\mathcal{J}$ by target area, $\mathcal{F}$ with tolerances of 2 pixels and of 10\% of the target bounding-box diagonal, and the share of absent target-frames with a non-empty mask, labeled False.
The boundary values are computed on every fifth frame.
In \Cref{tab:mose1k_metrics}, Succ.\ is the share of targets with $\jf\geq50$, $\mathcal{J}_\text{end}$ is $\mathcal{J}$ over the last 30 frames, and the area bins pool visible target-frames across all videos. IDP and IDR denote identity precision and recall.
Because the default DAVIS tolerance is wide relative to tiny targets, the gap between $\mathcal{F}$ and $\mathcal{J}$ in \Cref{tab:mose1k} narrows under the stricter tolerances.
For \samtwo and \samthree, the label maps of the object-chunked runs are merged across chunks.
The joint \samthree tracker is not strictly separable across objects, so its chunked runs only approximate a joint run over all objects.

\noindent\textbf{Window-Clipped Base Trackers.}
To test whether \ourstwo gains because its windows restrict where a mask can appear, we clip the label maps of the object-chunked \samtwo and \samthree to the largest window the policy of \ourstwo or \oursthree allows each object, placed on its previous clipped mask, with the prompt masks for the first frame, and score them with the same script.
Clipping removes at most \NumMoseClipClearedPct\% of the predicted pixels of a \samtwo video. It leaves $\mathcal{J}_\text{vis}$ at \NumMoseClipJVis{}, IDF1 at \NumMoseClipIdf{} and FP at \NumMoseClipFalseMask\%, where \ourstwo reaches \NumMoseJVisTwo{}, \NumMoseIdfTwo{} and \NumMoseFalseMaskTwo\%.
For \samthree it leaves them at \NumMoseClipThreeJVis{}, \NumMoseClipThreeIdf{} and \NumMoseClipThreeFalseMask\%, where \oursthree reaches \NumMoseJVisThree{}, \NumMoseIdfThree{} and \NumMoseFalseMaskThree\%.
A second variant also confines an object without a mask in the previous frame to the absent-search window of \NumCfgLost{} tokens (\NumCfgLostThree{} for \oursthree) at its last position, where \ourstwo searches it in all frames without a budgeted full-grid search, which removes at most \NumMoseClipThreeAClearedPct\% of the pixels.
FP then stays at \NumMoseClipTwoAFalseMask\% for \samtwo and \NumMoseClipThreeAFalseMask\% for \samthree. The false masks of \samthree on absent targets lie near their last position. Clipping the outputs after the fact does not reproduce the gains of \ourstwo in visible accuracy, identity or false masks.

\begin{table}[t]
\centering
\caption{Tracking Metrics on \mosek. Values in percent, means over the \NumMoseVideos{} videos. Columns are defined in \Cref{sec:supp_mose1k}.}
\renewcommand{\arraystretch}{1.1}
\footnotesize
\begin{fittab}{\textwidth}{l|cc|ccccc|ccc|cc|c}
\toprule
\hdrow & & & \multicolumn{5}{c|}{$\mathcal{J}$} & \multicolumn{3}{c|}{$\mathcal{F}$} & & & \\
\hdrow \multirow{-2}{*}{Method} & \multirow{-2}{*}{Succ.} & \multirow{-2}{*}{$\mathcal{J}_\text{end}$} & Vis. & $<8^2$ & $8^2$--$16^2$ & $16^2$--$32^2$ & $\geq32^2$ & 2\,px & 10\% & DAVIS & \multirow{-2}{*}{IDP} & \multirow{-2}{*}{IDR} & \multirow{-2}{*}{False} \\
\dblrule
\samtwo{} Freed & 57.1 & 43.2 & 42.6 & 0.9 & 33.0 & 49.9 & 49.1 & 51.7 & 56.2 & 63.9 & 64.7 & 54.3 & 12.8 \\
\samthree{} Chunks & 61.7 & 38.8 & 50.7 & 3.4 & 44.6 & 55.1 & 49.2 & 62.6 & 68.8 & 75.4 & 63.1 & 65.5 & 46.5 \\
\ourstwo & 60.6 & 46.0 & 45.0 & 1.3 & 36.2 & 51.2 & 47.7 & 55.0 & 59.7 & 67.7 & 64.8 & 57.2 & 15.7 \\
\oursthree & 66.4 & 45.5 & 51.7 & 3.3 & 45.5 & 56.0 & 44.2 & 63.9 & 69.7 & 76.2 & 67.5 & 65.9 & 31.7 \\
\bottomrule
\end{fittab}
\label{tab:mose1k_metrics}
\end{table}

The area bins of \Cref{tab:mose1k_metrics} hold \NumMoseNVisTiny, \NumMoseNVisSmall, \NumMoseNVisMedium{} and \NumMoseNVisLarge{} visible target-frames in the Short videos.

A video is kept only if it passes two checks.
First, it must contain at least 1000 targets in total, although the visible count in individual frames may drop below 1000 as targets leave the view.
Second, per-frame target shifts must stay bounded: below 0.15 of the target size at the median and 0.4 at the 90th percentile, where target size is the square root of the mask area.
Targets do not pass through each other or through obstacles.
The scene programs separate all target pairs before each frame. An intersection test on every tenth frame, with target meshes shrunk by 10\%, finds no target penetrating another target or an obstacle.

\noindent\textbf{Faster Motion.}
Windows are placed around the previous mask.
To test faster motion, \Cref{tab:stride} keeps only every second or fourth frame of the \NumStrideVideos{} Short videos with the same first-frame prompts, so targets move two or four times as far between processed frames.
Each instantiation is compared with its own reference on the same frames.
Averaged over the videos, both instantiations stay above their references at every stride, while the margin narrows as motion increases.
At stride 4, the gain falls from \NumStrideOneDTwo{} to \NumStrideFourDTwo{} points for \ourstwo and from \NumStrideOneDThree{} to \NumStrideFourDThree{} points for \oursthree. Faster motion reduces the windowing benefit, though the mean gain remains positive. \Cref{tab:stride} also centers every window on the constant-velocity prediction of the mask centroid; for \ourstwo{} this recovers the stride-4 margin to \NumStrideFourVelDTwo{} points and changes the stride-1 difference by at most 0.1 points. We keep the mask-centered default because the estimate costs a pass over every mask each frame.
The \samthree reference score itself rises with the stride from \NumStrideOneRefThree{} to \NumStrideFourRefThree{} points. Evaluated only on the frames kept at stride 4, its stride-1 run reaches \NumStrideSameFourRefThree{}. The increase comes from the strided execution itself, which takes a quarter of the propagation steps and thus has fewer opportunities to carry mask errors forward into its memory bank.

\begin{table}[h]
\centering
\caption{Frame Stride on \mosek Short. We report $\jf$ when processing every $k$-th frame of the \NumStrideVideos{} Short videos, where stride 1 repeats \Cref{tab:mose1k}. $\Delta$ is the score of each instantiation minus its reference, which runs in target chunks at strides 2 and 4 for \samtwo and at every stride for the \samthree tracker ($^\dagger$).}
\renewcommand{\arraystretch}{1.1}
\footnotesize
\begin{fittab}{\colw}{c|ccc|ccc}
\toprule
\hdrow Stride & \samtwo & \ourstwo & $\Delta$ & \samthree$^\dagger$ & \oursthree & $\Delta$ \\
\dblrule
1 & 58.8 & 61.5 & +2.7 & 61.5 & 65.3 & +3.8 \\
2 & 58.0 & 60.3 & +2.3 & 62.7 & 66.0 & +3.3 \\
4 & 56.1 & 56.8 & +0.7 & 64.1 & 66.7 & +2.6 \\
4, velocity-centered & 56.1 & \NumStrideFourVelOursTwo & \NumStrideFourVelDTwo & -- & -- & -- \\
\bottomrule
\end{fittab}
\label{tab:stride}
\end{table}

\section{Construction of the Densified Sets}
\label{sec:supp_dense}

\begin{figure}[t]
\centering
\includegraphics[width=\linewidth]{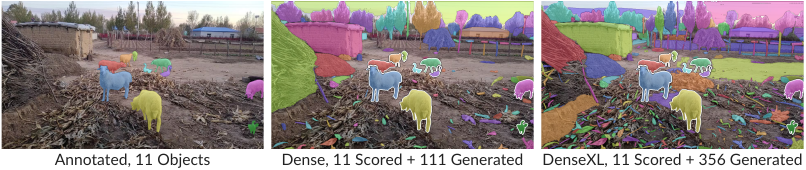}
\vspace{-5mm}
\caption{Densification of an OVIS Training Clip. The panels show the first frame with its annotated objects alongside its Dense and DenseXL versions. Only the annotated objects are scored, and they are outlined in white in the Dense and DenseXL panels on the right.}
\label{fig:densify}
\end{figure}

\noindent\textbf{Purpose.}
Annotated video segmentation sets label few objects per video.
A densified set keeps a real video with its annotation and adds many more targets to track.
The tracker then carries the load of a crowded scene, while accuracy is still measured against the human annotation of the original objects, which the added targets leave unchanged.

\noindent\textbf{Generated Targets.}
We run the \samtwo automatic mask generator with the Hiera-L checkpoint on the first frame of a video.
The generator prompts the frame and overlapping crops of it with a regular grid of points.
After default non-maximum suppression, it returns the masks that pass thresholds on predicted IoU and stability score.
We then visit the generated masks from largest to smallest.
Masks covering more than a maximum share of the image are dropped to remove regions such as sky and ground.
From every remaining mask, we remove the pixels already covered by an annotated object or an accepted mask.
We accept the mask as a new target if the remaining pixels cover at least a minimum share of its area, at least $0.002\%$ of the image, and at least 16 pixels.
All first-frame target masks are therefore disjoint, and the annotated objects keep their original masks.
\Cref{fig:densify} shows one OVIS training clip at both levels.

\noindent\textbf{Densification Levels.}
The Dense level samples $64\times64$ points with one crop layer and keeps masks with a predicted IoU of at least $0.7$ and a stability score of at least $0.88$.
It drops masks above $10\%$ of the image and requires $70\%$ of a mask to remain uncovered.
The DenseXL level samples $96\times96$ points with two crop layers, a predicted IoU threshold of $0.6$, and a stability threshold of $0.8$.
It drops masks above $5\%$ of the image and requires $50\%$ of a mask to remain uncovered, admitting more object parts and small regions.

\noindent\textbf{Video Selection.}
OVIS-Dense and OVIS-DenseXL densify all \NumValOvisVideos{} OVIS validation videos that have an annotated object in the first frame.
On the development sets, OVIS-Dense-T and OVIS-DenseXL-T densify the same \NumDsBuiltDenseOvis{} videos drawn at random with a fixed seed from OVIS-T.
Every densified video is clipped to at most its first 60 frames.
\Cref{tab:densestat} summarizes these sets.
At least half of the generated targets in the DenseXL sets cover fewer than three tokens on the $64\times64$ grid, which is smaller than a $2\times2$ token block.

\begin{table}[t]
\centering
\caption{Statistics of the Densified Sets. $N$ gives the mean number of annotated targets and the median number of generated targets per video. Tok.\ gives their median size in tokens, $<\!4$ is the share of annotated objects below four tokens, and Max is the maximum number of targets in a video.}
\renewcommand{\arraystretch}{1.1}
\footnotesize
\setlength{\tabcolsep}{2.4pt}
\begin{tabular}{l|c|ccc|cc|c}
\toprule
\hdrow & & \multicolumn{3}{c|}{Annotated} & \multicolumn{2}{c|}{Generated} & \\
\hdrow Dataset & Vid. & $N$ & Tok. & $<\!4$ & $N$ & Tok. & Max \\
\dblrule
OVIS-Dense & 139 & 4.4 & 82 & 8 & 37 & 4.2 & 178 \\
OVIS-DenseXL & 139 & 4.4 & 82 & 8 & 101 & 1.6 & 512 \\
OVIS-Dense-T & 60 & 7.9 & 34 & 11 & 38 & 4.5 & 125 \\
OVIS-DenseXL-T & 60 & 7.9 & 34 & 11 & 90 & 1.7 & 367 \\
\bottomrule
\end{tabular}
\label{tab:densestat}
\end{table}

\noindent\textbf{Tracking and Scoring.}
Every method is prompted on the first frame with all annotated and generated targets, and tracks them through the video.
The prompts are the masks. \sammt accepts only points and receives two points sampled inside each mask.
Only the annotated objects are scored against their ground truth in every frame.
Generated targets have no ground truth after the first frame and are never scored.
They include unverified object parts and background regions that serve as tracking load.
The sparse and densified versions of a video share the same scored objects and ground truth. \Cref{tab:count} compares the scores of the three versions on the annotated objects directly.

\section{Standard Benchmarks}
\label{sec:supp_std}

\Cref{tab:std} evaluates the standard few-object setting with the official evaluation code.
With few objects, the adaptive policy keeps full windows, so \ourstwo should match \samtwo up to floating-point noise.
The paired differences are \NumStdDJFSavVal{} on SA-V val and \NumStdDJFSavTest{} on SA-V test. Their 95\% confidence intervals include zero on every set in \Cref{tab:std}.

\begin{table}[t]
\centering
\caption{Results on Standard VOS Benchmarks with the Official $\jf$. Brackets give the difference to SAM\,2.1.\ifnum\NumStdUsesK=1{} \ourstwo runs here with the score-drop recheck of \Cref{tab:abl_rules}.\fi}
\renewcommand{\arraystretch}{1.1}
\footnotesize
\setlength{\tabcolsep}{2.4pt}
\begin{tabular}{l|cc|c|c}
\toprule
\hdrow Dataset & Vid. & Obj. & \samtwo & \ourstwo \\
\dblrule
DAVIS\,2017 val & 30 & 2.0 & 89.7 & 89.8 \scriptsize(+0.04) \\
SA-V val & 155 & 1.9 & 77.8 & 77.6 \scriptsize(\ensuremath{-}0.16) \\
SA-V test & 150 & 1.9 & 77.7 & 77.8 \scriptsize(+0.10) \\
LVOS\,v2 val & 140 & 1.7 & 82.6 & 82.3 \scriptsize(\ensuremath{-}0.33) \\
MOSEv2 val & 433 & 1.3 & 43.5 & 43.4 \scriptsize(\ensuremath{-}0.13) \\
\bottomrule
\end{tabular}
\label{tab:std}
\end{table}

\noindent\textbf{Memory of SAM\,2.1.}
The official \samtwo predictor keeps the full-resolution output of every object in every frame.
It reads only the outputs of the last sixteen frames, so the timed runs free the older ones.
The batched setting still runs out of memory at \NumStressOffBatchOOM{} objects because all objects pass through each stage as one batch.
With the same pruning, the compiled per-object setting tracks \NumStressMaxN{} objects in \NumStressOffMemOneZeroTwoFour\,GiB. \Cref{tab:stress} reports the faster of the two settings.

\begin{table}[t]
\centering
\caption{Paired $\Delta\jf$ of Each Windowed Version to Its Base Tracker. Intervals are 95\% over videos, and counts in parentheses give the independent videos. \toiam counts its \NumToiamSeqs{} source sequences, whose two clips share their cells. Sets with fewer than \NumMinBoot{} independent videos show only the mean, since a bootstrap over them is unreliable.}
\footnotesize
\setlength{\tabcolsep}{2pt}
\begin{tabular}{l|c|c}
\toprule
\hdrow Dataset & \ourstwo vs \samtwo & \oursthree vs \samthree \\
\dblrule
OVIS & +0.1 [\ensuremath{-}0.1, +0.3] (139) & 0.0 [\ensuremath{-}0.1, +0.1] (139) \\
VIPSeg & 0.0 [\ensuremath{-}0.2, +0.3] (16) & +0.1 [\ensuremath{-}0.1, +0.4] (16) \\
MOSEv2 & +0.3 [\ensuremath{-}0.1, +0.8] (433) & +0.2 [\ensuremath{-}0.2, +0.7] (433) \\
OVIS-Dense & 0.0 [\ensuremath{-}0.5, +0.3] (139) & +0.2 [\ensuremath{-}0.2, +0.7] (139) \\
OVIS-DenseXL & +0.2 [\ensuremath{-}0.1, +0.5] (139) & +0.3 [\ensuremath{-}0.1, +0.8] (139) \\
\toiam & +0.9 (5) & 0.0 (5) \\
HeLa & +0.7 (2) & \ensuremath{-}0.6 (2) \\
HeLa-Late & 0.0 (2) & +0.4 (2) \\
SIM+ & +0.1 (2) & +0.3 (2) \\
PSC-Late & \ensuremath{-}0.2 (2) & +0.2 (2) \\
MOTS20 & 0.0 (4) & 0.0 (4) \\
\bottomrule
\end{tabular}
\label{tab:realci}
\end{table}

\begin{figure}[t]
\centering
\includegraphics[width=\colw]{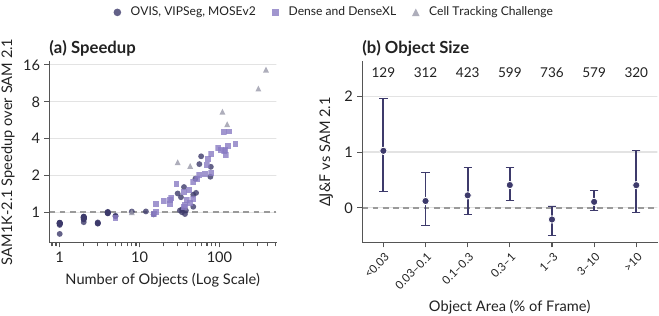}
\vspace{1mm}
\caption{Speedup and Accuracy of \ourstwo on the Real Sets. (a) Per-video speedup over \samtwo against the number of objects, by set. (b) Per-object $\Delta\jf$ against \samtwo by first-frame object area. Numbers on top count objects per bin, and bars give 95\% intervals.}
\label{fig:analysis}
\end{figure}

\Cref{fig:analysis} relates speed and accuracy to the scene.
The speedup over \samtwo grows with the number of objects.
Videos with only a few objects run slower than \samtwo, and the sparse sets in \Cref{tab:real,tab:realseen} run at \NumRealSpdLoSparse$\times$ to \NumRealSpdHiSparse$\times$ its speed.
Over \NumSizeObjects{} objects across the validation sets, no size bin differs from \samtwo by more than \NumSizeAbsDMax{} points.
Objects below \NumSizeSmallEdge\% of the frame use the smallest windows and differ from \samtwo by \NumSizeSmallD{} points [\NumSizeSmallLo, \NumSizeSmallHi].

\begin{figure}[t]
\centering
\IfFileExists{fig/qualitative.pdf}{\includegraphics[width=\textwidth]{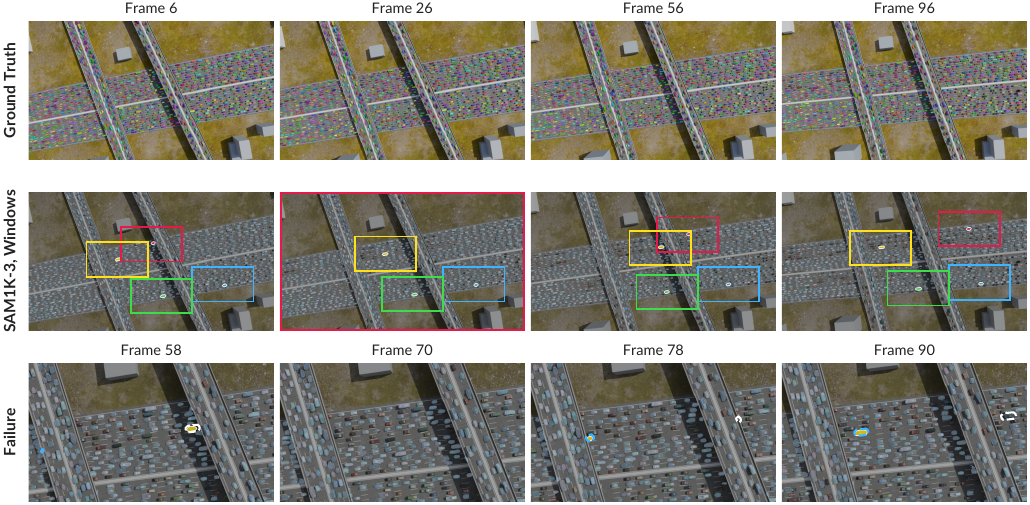}}{\fbox{\Missing{qualitative figure}}}
\vspace{-2mm}
\caption{Windows of \oursthree on a \mosek Video. The top row shows the ground truth of all targets. The middle row shows the predictions and windows for four cars in fixed colors, where the red car uses the whole frame while under the overpass. The bottom row enlarges a failure case. The yellow car, outlined in white in the ground truth, passes under the overpass, and when it reappears the search takes the car outlined in blue.}
\label{fig:qual}
\end{figure}

\Cref{fig:qual} shows the windows of \oursthree on \mosek video 000, recorded from a traced run that produces the same masks as the evaluated run. Most objects keep the smallest window, whereas a hidden car searches the whole frame until it reappears. When two cars reappear in the same frame, the search can latch onto the wrong car and then follow it with the smallest window.

\section{Accelerated SAM\,2 Variants}
\begin{table}[h]
\centering
\caption{Methods That Reduce the Cost of SAM Trackers. $F$ is the cost of a full-frame pass and $c(S)$ is the cost of an $S\times S$ window from \Cref{eq:cost}. All costs remain linear in the number of objects $N$, but with very different slopes per added object.}
\renewcommand{\arraystretch}{1.1}
\footnotesize
\begin{fittab}{\colw}{l|c|c|c}
\toprule
\hdrow Method & Training & Strategy & Cost \\
\dblrule
EdgeTAM~\cite{zhou2025edgetam} & \cmark & Lighter Model & $NF$ \\
EfficientTAM~\cite{xiong2024efficienttam} & \cmark & Lighter Model & $NF$ \\
TinySAM\,2~\cite{ding2026tinysam2} & \cmark & Lighter Model & $NF$ \\
ST-Prune~\cite{puspitasari2026stprune} & \textcolor{black!40}{\xmark} & Token Pruning & $NF$ \\
RS$^3$-Prune~\cite{mandal2026rs3prune} & \textcolor{black!40}{\xmark} & Token Pruning & $NF$ \\
Efficient-SAM2~\cite{zhang2026efficientsam2} & \cmark & Token Routing & $NF$ \\
Lean-SAM2~\cite{ouyang2026leansam2} & \cmark & Token Routing & $NF$ \\
\samthreeone~\cite{sam31} & \cmark & Object Multiplexing & $\lceil N/16\rceil F$ \\
\sammt~\cite{shen2026sammt} & \cmark & Joint Target Queries & $F{+}O(N)$ \\
\midrule
\textbf{\ours (Ours)} & \textcolor{black!40}{\xmark} & Per-Object Windows & $\boldsymbol{F+\sum_o c(S_o)}$ \\
\bottomrule
\end{fittab}
\label{tab:related}
\end{table}

\Cref{tab:accel} compares the least-squares slopes of frame times on the stress clip. Each added object costs \samtwo \NumAccPerObjSamTwo\,ms and EdgeTAM \NumAccPerObjEdgetam\,ms. \ourstwo takes \NumAccPerObjOurs\,ms per added object, the lowest of all accelerated variants.

\label{sec:supp_accel}
\Cref{tab:accel} compares single-object accelerations of SAM\,2.
Efficient-SAM2 and Lean-SAM2 skip computation inside each object pass, whereas EdgeTAM and EfficientTAM replace the image encoder and memory attention with lighter trained modules.
All of them still run every object stage on the whole frame, so their latency grows with the number of objects.
EdgeTAM is the fastest on OVIS-Dense at \NumAccEdgeMsDense\,ms, compared with \NumAccOursMsDense\,ms for \ourstwo. It reaches \NumAccEdgeJDense{} $\jf$, whereas \ourstwo reaches \NumAccOursJDense{}. Each added object costs EdgeTAM \NumAccPerObjEdgetam\,ms and \ourstwo \NumAccPerObjOurs\,ms.
\Cref{tab:rs3} separates the two mechanisms.
RS$^3$-Prune shares our choice of keeping rotary phases at the original positions, but it prunes the tokens of a single object, writes memory only for kept tokens, and still runs one full-frame pass per object, so each added object still costs a full-frame pass.
In \ours, one object-independent pass per frame, the shared background memory and the satellite tokens make each added object cost only its window, and none of these has a counterpart in RS$^3$-Prune.
At comparable frame time on OVIS-Dense, RS$^3$-Prune with $\rho{=}0.7$ scores \NumAccRsThreeJfDense{} $\jf$ at \NumAccRsThreeMsDense\,ms while \ourstwo scores \NumAccOursJDense{} $\jf$ at \NumAccOursMsDense\,ms.

\begin{table}[t]
\centering
\caption{Operations of RS$^3$-Prune and \ourstwo. A check means the operation is part of the method.}
\renewcommand{\arraystretch}{1.1}
\footnotesize
\begin{tabular}{l|cc}
\toprule
\hdrow Operation & \hspace{-2mm}RS$^3$-Prune & \hspace{-2mm}\ourstwo \\
\dblrule
Prunes query tokens to a fraction $\rho$ & \checkmark & -- \\
Keeps rotary phases at original positions & \checkmark & \checkmark \\
Restricts memory writes to kept tokens & \checkmark & -- \\
Tracks one object per pass & \checkmark & -- \\
\midrule
One object-independent pass per frame & -- & \checkmark \\
Shared background memory & -- & \checkmark \\
Satellite tokens outside the window & -- & \checkmark \\
Exact softmax merge with the shared pass & -- & \checkmark \\
Frame-time target sets the windows & -- & \checkmark \\
\bottomrule
\end{tabular}
\label{tab:rs3}
\end{table}
Efficient-SAM2 and Lean-SAM2 are released as forks of the per-object SAM\,2 predictor and run eagerly, which adds to their latency.
Compared to the same fork without acceleration, which takes \NumAccLeanOffMsDense\,ms on OVIS-Dense, Lean-SAM2 is \NumAccLeanSpdDense$\times$ faster.
Efficient-SAM2 runs at \NumAccEffSpdDense$\times$ the speed of its own fork without the shortcut, as its shortcut does not pay off when tracking many objects per frame.
RS$^3$-Prune keeps a fixed token fraction $\rho=0.3$, following its paper.
With many objects, the union of their spatial priors exceeds this fraction, so object tokens are dropped from the first frame onward, hurting accuracy.
Increasing the budget to $\rho=0.7$ recovers part of the accuracy, but it remains well below SAM\,2.1 on both validation sets at about the same median frame time.

\begin{table}[t]
\centering
\caption{Accelerated SAM\,2 Variants. Per obj.\ is the least-squares slope of the frame time over 16 to 128 objects on the \stressclip in ms per object. We report $\jf$ on the held-out OVIS and OVIS-Dense validation videos and the median frame time in ms on their timing subsets using the released code and default settings of each variant on the same GPU as \ourstwo. An asterisk $^*$ averages over the videos a method finishes.}
\renewcommand{\arraystretch}{1.1}
\footnotesize
\setlength{\tabcolsep}{2pt}
\begin{tabular}{l|c|cc|cc|c}
\toprule
\hdrow & & \multicolumn{2}{c|}{OVIS} & \multicolumn{2}{c|}{OVIS-Dense} & \\
\hdrow Method & Trained & $\jf$ & ms & $\jf$ & ms & Per Obj. \\
\dblrule
\samtwo & None & 84.4 & 34 & 85.2 & 265 & 6.36 \\
EdgeTAM & Full & 81.2 & 30 & 81.8 & 122 & 2.90 \\
EfficientTAM-S & Full & 81.7 & 52 & 82.5 & 469 & 12.18 \\
Efficient-SAM2 & Shortcut & 83.0 & 104 & 84.7 & 967 & 23.85 \\
Lean-SAM2 & Shortcut & 82.3 & 93 & 84.1 & 832 & 19.94 \\
RS$^3$-Prune & None & 58.0 & 30 & 44.1$^*$ & 209 & 5.08 \\
RS$^3$-Prune, $\rho=0.7$ & None & 72.9 & 35 & 67.8$^*$ & 286 & 7.35 \\
\ourstwo & None & 84.5 & 34 & 85.1 & 183 & 0.48 \\
\bottomrule
\end{tabular}
\label{tab:accel}
\end{table}

\noindent\textbf{Reduced Input Resolution.}
Reducing the input resolution is the simplest way to cut the cost of every object pass.
\Cref{tab:res512} evaluates the official \samtwo predictor with a 512-pixel input, which retains a quarter of the tokens.
This setting runs \NumResSpdDenseOvis$\times$ faster on OVIS-Dense-T and changes $\jf$ by \NumResDJDenseOvis{} points on OVIS-Dense-T and by \NumResDJOvis{} points on OVIS-T.
At full resolution, \ourstwo changes $\jf$ by \NumResOursDJDenseOvis{} points on OVIS-Dense-T because it retains all tokens near each object and drops only distant ones.

\begin{table}[t]
\centering
\caption{\samtwo with a 512-Pixel Input against \samtwo and \ourstwo at 1024 Pixels. $\jf$ in points and median frame time in ms.}
\renewcommand{\arraystretch}{1.1}
\footnotesize
\setlength{\tabcolsep}{3pt}
\begin{tabular}{l|c|cc|cc|cc}
\toprule
\hdrow & & \multicolumn{2}{c|}{\samtwo} & \multicolumn{2}{c|}{\samtwo, 512} & \multicolumn{2}{c}{\ourstwo} \\
\hdrow Dataset & Vid. & $\jf$ & ms & $\jf$ & ms & $\jf$ & ms \\
\dblrule
OVIS-T & 163 & 79.2 & 52 & 69.2 & 29 & 79.1 & 59 \\
OVIS-Dense-T & 60 & 78.9 & 282 & 70.2 & 66 & 78.8 & 222 \\
HeLa-Late & 2 & 94.4 & 1360 & 91.8 & 289 & 94.4 & 165 \\
SIM+ & 2 & 87.1 & 129 & 86.2 & 38 & 87.3 & 69 \\
\bottomrule
\end{tabular}
\label{tab:res512}
\end{table}

\section{Number of Targets and Prompt Type}
\label{sec:supp_count}

\noindent\textbf{Additional Targets with Fixed Scored Objects.}
The sparse and densified versions of a video share the annotated objects.
Only those annotated objects are scored, while the versions differ in the generated targets tracked alongside them.
\Cref{tab:count} compares the methods on the videos that every method finishes across all versions.
Because the densified versions are cut to fewer frames, we score all versions on their shared frames, keeping the scored objects, frames, and prompts identical across versions.
\samtwo processes each object independently, so added targets change its masks on the annotated objects only through numerical differences in batched execution.
In \ourstwo, added targets also change the common lower bound of the windows and compete for the search and retry budgets.
On these videos, the $\jf$ of \ourstwo on the annotated objects varies by at most \NumCountOursSpread{} points across versions, and that of \samtwo varies by \NumCountSamTwoSpread{}.
\samthreeone groups up to sixteen objects into one pass.
On OVIS-T, its $\jf$ drops from \NumCountSamThreeOneOvisSparse{} to \NumCountSamThreeOneOvisXl{} as the median number of targets grows from \NumCountNOvisSparse{} to \NumCountNOvisXl{}.
\sammt drops from \NumCountSamMTOvisSparse{} to \NumCountSamMTOvisXl{} over the same three versions of the OVIS-T videos.
The joint trackers lose accuracy as targets are added, whereas \ourstwo keeps its accuracy.

\begin{table}[t]
\centering
\caption{$\jf$ on the Annotated Objects as Generated Targets Are Added. Ver.\ is the sparse, Dense, or DenseXL version. Tgt.\ is the median number of tracked targets per video, among which only the annotated objects are scored for every method.}
\renewcommand{\arraystretch}{1.1}
\footnotesize
\setlength{\tabcolsep}{2.4pt}
\begin{tabular}{l|lc|cccc}
\toprule
\hdrow Dataset & Ver. & Tgt. & \samtwo & \samthreeone & \sammt & \ourstwo \\
\dblrule
OVIS-T & Sparse & 7 & 78.6 & 82.6 & 65.9 & 78.3 \\
 & Dense & 42 & 78.4 & 76.9 & 47.4 & 78.4 \\
 & XL & 88 & 78.4 & 74.9 & 37.9 & 78.7 \\
\bottomrule
\end{tabular}
\label{tab:count}
\end{table}

\noindent\textbf{Identical Point Prompts.}
\sammt accepts only points, while the other methods receive masks in the main experiments.
\Cref{tab:samept} evaluates \samtwo, \ourstwo and \oursthree with the same two points per target as \sammt on the videos where both \samtwo and \sammt finish. On the cell sets, \samtwo runs on disjoint object subsets, which gives the same masks. OVIS-DenseXL is the densified OVIS validation set, and the other sets served development.
With identical prompts, \samtwo is more accurate than \sammt on every set, and the gap widens on the dense sets. This shows that the prompt type accounts for part of the gap to mask prompts.
On OVIS-DenseXL, \ourstwo reaches \NumSamePtOursDenseXlOvisval{} $\jf$ with the two points of \sammt, whereas \sammt reaches \NumSamePtSamMTDenseXlOvisval{}.
Two points are a weak prompt for the \samtwo tracker on the cells.
On PSC-Late, \samtwo reaches \NumSamePtSamTwoPscLate{} with two points per cell, while the \samthree tracker of \oursthree reaches \NumSamePtOursThreePscLate{}.

\begin{table}[t]
\centering
\caption{All Methods with the Same Two Points per Target. $\jf$ in points. Tgt.\ is the median number of targets.}
\renewcommand{\arraystretch}{1.1}
\footnotesize
\setlength{\tabcolsep}{3pt}
\begin{tabular}{l|cc|cc|cc}
\toprule
\hdrow Dataset & Vid. & Tgt. & \samtwo & \sammt & \ourstwo & \oursthree \\
\dblrule
MOSEv2-T & 386 & 6 & 74.8 & 69.3 & 74.8 & 83.5 \\
OVIS-T & 163 & 7 & 73.3 & 65.3 & 73.2 & 83.1 \\
VIPSeg-T & 132 & 36 & 72.6 & 35.1 & 72.6 & 75.0 \\
OVIS-Dense-T & 60 & 46 & 72.4 & 46.1 & 72.5 & 83.6 \\
OVIS-DenseXL-T & 51 & 88 & 71.4 & 37.9 & 72.2 & 82.1 \\
OVIS-DenseXL & 130 & 100 & 78.5 & 45.8 & 78.5 & 82.7 \\
HeLa-Late & 2 & 214 & 93.6 & 3.6 & 93.3 & 94.0 \\
PSC-Late & 2 & 345 & 33.1 & 1.6 & 33.7 & 71.5 \\
\bottomrule
\end{tabular}
\label{tab:samept}
\end{table}

\section{Instantiation with SAM\,3}
\label{sec:supp_sam3}
The \samthree tracker reuses the memory attention and mask decoder design of \samtwo with different weights and resolution.
We apply the same windows, absolute positions and factorized memory to it.
On the prompt frame, the \samthree tracker keeps each pixel only for the object with the highest logit and binarizes the masks before it encodes their memory.
\oursthree applies this rule to the crop of every window and compares the logit of the object with the per-pixel maximum over all objects of the full frame.
Because the crop and the full frame are upsampled separately, the comparison allows a relative tolerance of $10^{-3}$. An exact comparison drops part of the own pixels of an object from its prompt-frame memory.
With full windows it reduces to the official \samthree tracker, just as \ourstwo reduces to \samtwo, and \Cref{sec:supp_fid} measures the numerical differences.
We scale the window classes and the allocation target to the $72\times72$ grid of \samthree.
The smallest window is \NumCfgThreeMin$\times$\NumCfgThreeMin{} tokens and the score-drop recheck is disabled, because smaller windows and the recheck lowered accuracy on the cell sets.
\Cref{tab:sam3} compares the official tracker with the windowed one.
On MOSEv2-T, the windowed tracker differs by \NumSamThreeDJMosevtwo{} points in $\jf$, with a 95\% confidence interval from \NumSamThreeDJLoMosevtwo{} to \NumSamThreeDJHiMosevtwo{}.
On OVIS-DenseXL-T, it differs by \NumSamThreeDJDenseXlOvis{} points and runs \NumSamThreeSpdDenseXlOvis{}$\times$ faster, while the official tracker runs out of memory on \NumSamThreeOOMDenseXlOvis{} of these videos.
On the development cell sets in \Cref{tab:realseen}, \samtwo scores higher on HeLa, \samthree scores higher on SIM+ and PSC-Late, and the two trackers reach the same $\jf$ on the HeLa-Late sequence.

\begin{table}[t]
\centering
\caption{Official and Windowed \samthree Trackers on the 20-Video Subsets. The Videos column gives the paired runs. The number after the plus sign counts the runs where the official \samthree tracker runs out of memory and only the windowed tracker finishes.}
\renewcommand{\arraystretch}{1.1}
\footnotesize
\setlength{\tabcolsep}{3pt}
\begin{tabular}{lc|cc|cc}
\toprule
\hdrow & & \multicolumn{2}{c|}{\samthree} & \multicolumn{2}{c}{Windowed} \\
\hdrow Dataset & Videos & $\jf$ & ms & $\jf$ & ms \\
\dblrule
MOSEv2-T & 20 & 86.1 & 121 & 86.1 & 132 \\
OVIS-T & 20 & 86.5 & 137 & 87.0 & 141 \\
VIPSeg-T & 20 & 85.5 & 485 & 85.5 & 297 \\
OVIS-Dense-T & 20 & 86.5 & 598 & 87.2 & 336 \\
OVIS-DenseXL-T & 12+8 & 85.5 & 1216 & 85.8 & 505 \\
\bottomrule
\end{tabular}
\label{tab:sam3}
\end{table}

\section{Per-Video Results}
\label{sec:supp_pervideo}
\Cref{tab:pervideo} gives the distribution of paired per-video differences behind \Cref{tab:real,tab:realseen}.
For every set in \Cref{tab:real,tab:realseen}, \Cref{tab:pertime} lists the timing cohort, the videos finished by each method, and the fastest \samtwo setting.
Each speedup in the paper is the ratio of median frame times over the videos that both methods finish.
In \Cref{tab:real,tab:realseen}, each timing subset holds at most 20 videos per set.
A superscript gives the number of timed videos a method finishes when that count is below the windowed method.
The $\Delta\jf$ values are paired over videos, with intervals in \Cref{tab:realci}.
The symbol $^\dagger$ marks $\jf$ values for videos that ran out of memory, which are taken from the object-chunked reference of the same tracker.

\begin{table}[t]
\centering
\caption{Timing Cohorts. $n$ counts the timed videos a method finishes and ms is its median frame time. The fastest \samtwo setting is eager (E), compiled (C) or compiled with freed outputs (F), chosen separately for every set and every cohort.}
\renewcommand{\arraystretch}{1.1}
\footnotesize
\begin{fittab}{\textwidth}{l|c|cc|cc|cc|cc|cc|cc|c}
\toprule
\hdrow & & \multicolumn{2}{c|}{\samtwo} & \multicolumn{2}{c|}{\ourstwo} & \multicolumn{2}{c|}{\samthree} & \multicolumn{2}{c|}{\oursthree} & \multicolumn{2}{c|}{\samthreeone} & \multicolumn{2}{c|}{\sammt} & \\
\hdrow \multirow{-2}{*}{Dataset} & \multirow{-2}{*}{Cohort} & $n$ & ms & $n$ & ms & $n$ & ms & $n$ & ms & $n$ & ms & $n$ & ms & \multirow{-2}{*}{Setting} \\
\dblrule
OVIS & 20 & 20 & 34 & 20 & 34 & 20 & 104 & 20 & 106 & 20 & 74 & 20 & 17 & C \\
VIPSeg & 16 & 16 & 278 & 16 & 213 & 16 & 576 & 16 & 316 & 16 & 107 & 16 & 24 & C \\
MOSEv2 & 20 & 20 & 16 & 20 & 20 & 20 & 68 & 20 & 76 & 20 & 74 & 20 & 18 & C \\
OVIS-Dense & 20 & 20 & 265 & 20 & 183 & 19 & 532 & 20 & 313 & 20 & 106 & 20 & 24 & C \\
OVIS-DenseXL & 20 & 20 & 755 & 20 & 300 & 16 & 1484 & 20 & 513 & 20 & 185 & 20 & 38 & C \\
\toiam & 10 & 0 & OOM & 10 & 698 & 0 & OOM & 10 & 988 & 0 & OOM & 0 & OOM & -- \\
HeLa & 2 & 2 & 539 & 2 & 135 & 2 & 1133 & 2 & 311 & 2 & 146 & 2 & 32 & C \\
HeLa-Late & 2 & 2 & 1360 & 2 & 165 & 1 & 1475 & 2 & 295 & 2 & 283 & 2 & 55 & C \\
SIM+ & 2 & 2 & 129 & 2 & 69 & 2 & 281 & 2 & 170 & 2 & 82 & 2 & 21 & C \\
PSC-Late & 2 & 2 & 2189 & 2 & 178 & 0 & OOM & 2 & 306 & 2 & 426 & 2 & 79 & C \\
MOTS20 & 4 & 4 & 68 & 4 & 67 & 4 & 156 & 4 & 166 & 4 & 73 & 4 & 19 & C \\
\bottomrule
\end{fittab}
\label{tab:pertime}
\end{table}

\begin{table}[t]
\centering
\caption{Per-Video $\Delta\jf$ of \ourstwo against \samtwo in Points. P5 and P95 are percentiles, and $<1$ is the share of videos within one point.}
\renewcommand{\arraystretch}{1.1}
\footnotesize
\setlength{\tabcolsep}{3pt}
\begin{tabular}{l|c|cccc}
\toprule
\hdrow Dataset & Vid. & P5 & Median & P95 & $<1$ \\
\dblrule
OVIS & 139 & \ensuremath{-}0.2 & 0.0 & +0.9 & 94\% \\
VIPSeg & 16 & \ensuremath{-}0.4 & \ensuremath{-}0.1 & +0.6 & 94\% \\
MOSEv2 & 433 & \ensuremath{-}0.8 & 0.0 & +1.4 & 89\% \\
OVIS-Dense & 139 & \ensuremath{-}1.2 & 0.0 & +2.1 & 86\% \\
OVIS-DenseXL & 139 & \ensuremath{-}1.1 & 0.0 & +2.7 & 83\% \\
\toiam & 10 & +0.2 & +0.8 & +1.7 & 50\% \\
HeLa & 2 & +0.4 & +0.7 & +1.1 & 50\% \\
HeLa-Late & 2 & \ensuremath{-}0.1 & 0.0 & 0.0 & 100\% \\
SIM+ & 2 & +0.1 & +0.1 & +0.2 & 100\% \\
PSC-Late & 2 & \ensuremath{-}0.4 & \ensuremath{-}0.2 & 0.0 & 100\% \\
MOTS20 & 4 & 0.0 & 0.0 & +0.1 & 100\% \\
\bottomrule
\end{tabular}
\label{tab:pervideo}
\end{table}

\noindent\textbf{Floating-Point Noise.}
Tracking amplifies small numerical differences because a slightly different mask changes every later memory.
We measure this effect with two exact runs that make no approximation.
The first is the compiled official predictor of \samtwo, which computes the same model as the eager predictor with different kernels.
The second is \ourstwo with every window fixed to the full grid.
\Cref{tab:noise} compares both runs and \ourstwo against eager SAM\,2.1.
The compiled official predictor already shifts \NumNoiseVosoptFrac\% of the videos by more than one point, and one video by \NumNoiseVosoptMax{} points.
\ourstwo shifts \NumNoiseOursFrac\% of the videos by more than one point.
Kernel changes alone shift individual videos by a few points.
We therefore evaluate the window approximation against the matched full-window run and compare methods by their paired mean over videos.
On the densified sets, where windows shrink, the compiled predictor shifts \NumNoiseVosoptFracDense\% of the videos by more than one point, while \ourstwo shifts \NumNoiseOursFracDense\%.
The per-video differences of \ourstwo on these sets exceed floating-point noise, and the intervals in \Cref{tab:realci} bound their mean.
We test non-inferiority using a margin of \NumNIMargin{} points on the lower bound of each 95\% interval in \Cref{tab:realci}.
At margins of 1.0 and 2.0 points, all \NumNITests{} comparisons pass.
The sparse and densified sets share their videos, so comparisons on them are not independent.

\noindent\textbf{Resampling Units.}
Every interval resamples one unit.
On the real sets and on \mosek, the unit is the video.
On the stress clips, pooling paired differences over targets treats correlated targets within a clip as independent.
Resampling whole scene types instead, with the two target samplings of the drone video as one unit, gives the interval [\NumStressDJCluLoOneZeroTwoFour, \NumStressDJCluHiOneZeroTwoFour] at \NumStressMaxN{} objects on the \NumStressClips{} stress clips. Over targets, it is [\NumStressDJLoOneZeroTwoFour, \NumStressDJHiOneZeroTwoFour]. The clip means relative to the reference runs of \Cref{tab:stress} range from \NumStressClipDMinOneZeroTwoFour{} to \NumStressClipDMaxOneZeroTwoFour{} points.
The widest of these intervals is [\NumStressDJCluLoThirtyTwo, \NumStressDJCluHiThirtyTwo] at 32 objects. There, \NumStressClipNegThirtyTwo{} of the \NumStressClips{} clips have a negative mean relative to the reference runs, and the lowest single-clip mean is \NumStressClipDMinThirtyTwo{} points.

\begin{table}[t]
\centering
\caption{Floating-Point Noise of Tracking. Paired difference $\Delta$ in $\jf$ against the eager \samtwo in points, and the share of videos with $|\Delta|>1$ in percent. Comp.\ is the compiled \samtwo, and \ourstwo full runs it with full windows.}
\renewcommand{\arraystretch}{1.1}
\footnotesize
\setlength{\tabcolsep}{2pt}
\begin{tabular}{l|c|cc|cc|cc}
\toprule
\hdrow & & \multicolumn{2}{c|}{Comp.} & \multicolumn{2}{c|}{\ourstwo full} & \multicolumn{2}{c}{\ourstwo} \\
\hdrow Dataset & Vid. & $\Delta$ & $>1$ & $\Delta$ & $>1$ & $\Delta$ & $>1$ \\
\dblrule
MOSEv2-T & 386 & 0.0 & 5 & \ensuremath{-}0.1 & 6 & \ensuremath{-}0.1 & 5 \\
OVIS-T & 163 & \ensuremath{-}0.1 & 5 & \ensuremath{-}0.1 & 8 & \ensuremath{-}0.1 & 6 \\
VIPSeg-T & 132 & 0.0 & 0 & 0.0 & 0 & \ensuremath{-}0.2 & 9 \\
\midrule
OVIS-Dense-T & 60 & +0.1 & 3 & +0.1 & 8 & \ensuremath{-}0.1 & 25 \\
OVIS-DenseXL-T & 60 & +0.1 & 5 & 0.0 & 8 & +0.2 & 28 \\
\bottomrule
\end{tabular}
\label{tab:noise}
\end{table}

\section{Approximation Fidelity, Memory and Frame Time}
\label{sec:supp_fid}

\noindent\textbf{Summary.}
Against its own execution with full windows, the mean signed change of single-object $\jf$ of \ourstwo lies between \ensuremath{-}0.17 and +0.43 points on every set of \Cref{tab:fidelity}.
Agreement varies across sets.
The target $L$ acts as an allocation parameter.
In \Cref{tab:sweep}, raising it from 30 to 240\,ms moves \ourstwo on OVIS-T from \NumSweepDJOvisLThreeZero{} to \NumSweepDJOvisLTwoFourZero{} points against \samtwo, and \Cref{tab:lat} shows that on the densified sets most frames exceed it.

\noindent\textbf{Fidelity.}
We use four diagnostics, of the memory encoding, the outside context, single steps and whole runs.
\Cref{fig:bgmem} measures the memory encoding of one frame alone.
The context ablations of \Cref{tab:abl} replace the shared context.
The one-step comparison below restricts one frame to its window with an identical history, and the tracked comparison adds the accumulation over time.
\Cref{tab:fidelity} separates the windows from everything else in \ourstwo.
Its first group compares \ourstwo with the same implementation whose windows always cover the full grid, object by object on the same videos.
The Noise column gives the floor of this comparison. The left part of \Cref{tab:fidelity} gives the mean change, the share of objects within one point and two percentiles. In its right part, IoU and Med.\ are the mean and median mask IoU, Flip is the share of logits inside the window that change sign, and Pres.\ the share of objects whose presence decision differs.
Full windows and the official predictor run the same model, and \NumFidNoiseMin\% to \NumFidNoiseMax\% of objects agree within one point.
The windows fall below this floor on the densified sets, the cell sets and VIPSeg-T, down to \NumFidWinMin\% of the objects, so single objects there are tracked differently from the full-frame model even though the mean over objects stays close. On \toiam{} the full-window execution of \ourstwo{} scores \NumFidFullctlToiam{} $\jf$ and stays within \NumToiamFullRefMaxAbs{} points of the object-chunked \samtwo{} reference on every clip, so the gain of \ourstwo{} over that reference on this set comes from the windows and not from chunking.
For \oursthree relative to its full-window version, \NumFidThreeWithinOne\% of the \NumFidThreeObjs{} evaluations on OVIS-Dense change by less than one point and \NumFidThreeLossTen\% lose more than ten points. The signed mean is \NumFidThreeMeanD{} points.
The second group removes the accumulation over time.
On sampled frames, each object is decoded twice from the same memory bank, once in its window and once on the full grid, and we compare the two masks and the decision whether the object is present.
On OVIS-T the median mask IoU is \NumOneStepIoUMedOvis{}, and \NumOneStepFlipOvis\% of the logits inside the windows change sign.
Before the satellite tokens and the decoder context were added, the mean one-step IoU was \NumOneStepIoUPreSatOvis{} on OVIS-T, \NumOneStepIoUPreSatDenseOvis{} on OVIS-Dense-T, \NumOneStepIoUPreSatDenseXlOvis{} on OVIS-DenseXL-T, \NumOneStepIoUPreSatHelaLate{} on HeLa-Late and \NumOneStepIoUPreSatPscLate{} on PSC-Late. The two added components raise it on every set of \Cref{tab:fidelity}, most strongly on the smallest objects.

\begin{table}[t]
\centering
\caption{Window Fidelity on the Real Sets. The left columns report per-object $\Delta\jf$ against full windows, along with the difference between full windows and \samtwo as a noise reference. The right columns compare window decoding against full-grid decoding from the same memory, in percent.}
\renewcommand{\arraystretch}{1.1}
\footnotesize
\setlength{\tabcolsep}{5pt}
\begin{tabular}{l|ccccc|c|cccc}
\toprule
\hdrow & \multicolumn{5}{c|}{Tracked, full windows} & Noise & \multicolumn{4}{c}{One step, same memory} \\
\hdrow Dataset & Obj. & Mean & $<1$ & P5 & P95 & $<1$ & IoU & Med. & Flip & Pres. \\
\dblrule
OVIS & 608 & +0.01 & 100 & 0.0 & 0.0 & 95 & -- & -- & -- & -- \\
OVIS-Dense & 608 & +0.16 & 89 & \ensuremath{-}1.3 & +1.2 & 96 & -- & -- & -- & -- \\
OVIS-DenseXL & 608 & +0.37 & 87 & \ensuremath{-}1.4 & +1.6 & 96 & -- & -- & -- & -- \\
MOSEv2 & 575 & 0.00 & 100 & 0.0 & 0.0 & 90 & -- & -- & -- & -- \\
OVIS-T & 1282 & +0.01 & 99 & 0.0 & 0.0 & 94 & 97.1 & 99.2 & 0.02 & 0.17 \\
MOSEv2-T & 2034 & +0.01 & 99 & 0.0 & 0.0 & 95 & -- & -- & -- & -- \\
VIPSeg-T & 5096 & \ensuremath{-}0.14 & 90 & \ensuremath{-}1.2 & +0.8 & 97 & -- & -- & -- & -- \\
OVIS-Dense-T & 475 & \ensuremath{-}0.10 & 83 & \ensuremath{-}2.7 & +1.5 & 94 & 95.3 & 98.9 & 0.07 & 0.53 \\
OVIS-DenseXL-T & 475 & +0.14 & 80 & \ensuremath{-}3.1 & +2.7 & 94 & 90.4 & 97.1 & 0.14 & 0.97 \\
HeLa & 168 & +0.43 & 96 & \ensuremath{-}0.3 & +0.6 & 97 & -- & -- & -- & -- \\
HeLa-Late & 428 & \ensuremath{-}0.08 & 96 & \ensuremath{-}0.5 & +0.4 & 99 & 97.9 & 98.5 & 0.02 & 0.03 \\
SIM+ & 38 & +0.16 & 97 & 0.0 & +0.6 & 100 & -- & -- & -- & -- \\
PSC-Late & 690 & \ensuremath{-}0.17 & 56 & \ensuremath{-}5.3 & +5.1 & 90 & 90.3 & 94.3 & 0.10 & 0.02 \\
MOTS20 & 37 & 0.00 & 100 & 0.0 & 0.0 & 100 & -- & -- & -- & -- \\
\bottomrule
\end{tabular}
\label{tab:fidelity}
\end{table}

\begin{figure}[t]
\centering
\includegraphics[width=\linewidth]{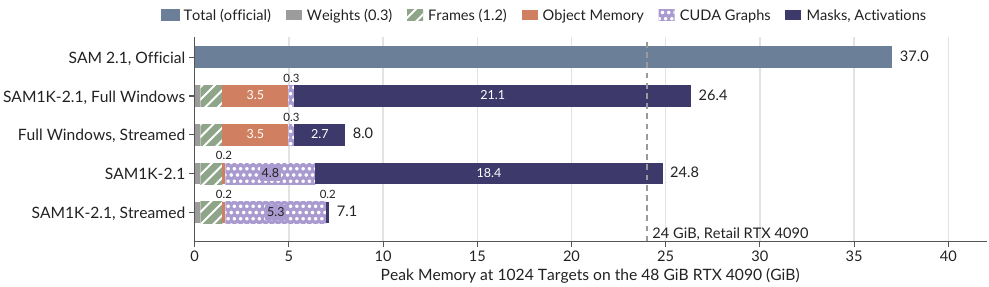}
\vspace{-5mm}
\caption{Peak Memory by Component at \NumStressMaxN{} Targets. Bars show the mean peak memory of \ourstwo over the seven stress clips on a 48\,GiB RTX\,4090. Full windows run every window at the full grid, streamed rows write masks out in chunks, and the dashed line marks a retail 24\,GiB RTX\,4090.}
\label{fig:memsplit}
\end{figure}

\noindent\textbf{Memory.}
On the \stressclip with \NumStressMaxN{} targets, a profiling run that records memory by stage shows \ourstwo peaking at \NumMemStOursPeak\,GiB, within a few hundred MiB of the timed run in \Cref{tab:multiscene}.
The peak occurs in \NumMemStOursStage, which allocates \NumMemStOursTrans\,GiB of transient buffers on top of the \NumMemStOursBase\,GiB already held when the stage starts.
Most of this base allocation holds the video-resolution masks of all targets for the current frame, which the evaluation harness keeps for every method as the official predictors return them.
Of all allocations, model weights take \NumMemStOursWeights\,GiB and video frames take \NumMemStOursFrames\,GiB.
The stored memory of all targets takes \NumMemStOursMemory\,GiB, and the static buffers of the CUDA graphs take \NumMemStOursGraphs\,GiB.
With full windows, the same implementation peaks at \NumMemStFullPeak\,GiB in \NumMemStFullStage.
\Cref{fig:memsplit} breaks down the peak memory at \NumStressMaxN{} targets across the seven stress clips, and \Cref{tab:stress} lists the corresponding means.
With windows, the stored memory of all objects is small, and current-frame masks account for most of the peak.
When the harness streams masks out frame by frame without keeping them for scoring, \ourstwo peaks at \NumStressOursStreamMemOneZeroTwoFour\,GiB, within a retail RTX\,4090.

\begin{table}[t]
\centering
\caption{Effect of the Allocation Target $L$. $\Delta\jf$ against \samtwo in points and latency in ms.}
\renewcommand{\arraystretch}{1.1}
\footnotesize
\setlength{\tabcolsep}{3pt}
\begin{tabular}{l|cc|cc}
\toprule
\hdrow & \multicolumn{2}{c|}{OVIS-T} & \multicolumn{2}{c}{OVIS-Dense-T} \\
\hdrow & $\Delta\jf$ & ms & $\Delta\jf$ & ms \\
\dblrule
\samtwo & 0.0 & 52 & 0.0 & 282 \\
\midrule
$L=30$ & +0.2 \scriptsize[\ensuremath{-}0.2, +0.6] & 67 & +0.4 \scriptsize[\ensuremath{-}0.6, +1.7] & 219 \\
$L=60$ & \ensuremath{-}0.2 \scriptsize[\ensuremath{-}0.5, 0.0] & 58 & +0.2 \scriptsize[\ensuremath{-}0.6, +1.3] & 223 \\
$L=120$ & \ensuremath{-}0.1 \scriptsize[\ensuremath{-}0.3, 0.0] & 59 & \ensuremath{-}0.1 \scriptsize[\ensuremath{-}0.6, +0.5] & 222 \\
$L=240$ & \ensuremath{-}0.2 \scriptsize[\ensuremath{-}0.3, 0.0] & 59 & 0.0 \scriptsize[\ensuremath{-}0.4, +0.5] & 291 \\
\bottomrule
\end{tabular}
\label{tab:sweep}
\end{table}

\noindent\textbf{Frame Time.}
\Cref{tab:sweep} varies the allocation target. On OVIS-Dense-T the frame takes \NumSweepMsDenseLOneTwoZero\,ms at $L=120$, \NumSweepMsDenseLThreeZero\,ms at $L=30$ and \NumSweepMsDenseLTwoFourZero\,ms at $L=240$.
On OVIS-T a frame takes longer at $L=30$ than at larger targets because the smallest windows send more objects into second passes, with \NumSweepSecondLThreeZero{} edge retries and confirmations on the timed videos at $L=30$, \NumSweepSecondLSixZero{} at $L=60$ and \NumSweepSecondLOneTwoZero{} at $L=120$.
The policy predicts the frame time from the window sizes.
Over \NumLatCalVideos{} timed videos the measured median exceeds this prediction on \NumLatRawUnder\% of them, by \NumLatRawErrMed\% in the median.
The prediction omits the second passes, the padding of batches, the scoring and gathering of satellite tokens and the cost of each object outside its window, and its cost table was fitted on one development clip.
A linear calibration of the prediction, fitted with each set left out, gives the measured frame time within \NumLatCalErrMed\% on half of the videos and within \NumLatCalErrNinety\% on nine of ten.
The target is therefore an input of the policy and does not bound the frame time.
\Cref{tab:lat} gives the distribution of the frame times.
On OVIS no timed frame exceeds $L$, while on the densified sets \NumLatOverMinDense\% to \NumLatOverMaxDense\% of the frames do, because the smallest window bound is already reached.
The first video of a process also pays for compilation and graph capture once, \NumColdMin{} to \NumColdMax\,s in our runs. Adding the prompts takes \ourstwo \NumSetupOurs\,s and the compiled \samtwo \NumSetupOff\,s for \NumStressMaxN{} objects on average over the stress clips. The latency excludes both. Even when \ourstwo pays the largest start-up cost and \samtwo no compilation at all, \ourstwo has finished the first \NumAmortFrames{} frames after the prompt frame of a stress clip with \NumStressMaxN{} objects before the official predictor finishes these frames, and its lead then grows.

\begin{table}[t]
\centering
\caption{Frame Times of \ourstwo. We report the medians over videos of the per-video P50 and P95 in ms, the share of frames above $L$, and the start-up cost in seconds. The start-up cost covers compilation and graph capture paid once by the first video in each process.}
\renewcommand{\arraystretch}{1.1}
\footnotesize
\setlength{\tabcolsep}{4pt}
\begin{tabular}{l|c|ccc|c}
\toprule
\hdrow Dataset & Vid. & P50 & P95 & $>L$ & Cold \\
\dblrule
OVIS & 20 & 34 & 35 & 0 & 25 \\
VIPSeg & 16 & 213 & 247 & 95 & 85 \\
MOSEv2 & 20 & 20 & 25 & 0 & 23 \\
OVIS-Dense & 20 & 183 & 231 & 83 & 71 \\
OVIS-DenseXL & 20 & 300 & 369 & 97 & 99 \\
\toiam & 10 & 698 & 957 & 100 & 75 \\
HeLa & 2 & 135 & 146 & 63 & 64 \\
HeLa-Late & 2 & 165 & 180 & 100 & 77 \\
SIM+ & 2 & 69 & 81 & 0 & 37 \\
PSC-Late & 2 & 178 & 216 & 100 & 109 \\
MOTS20 & 4 & 67 & 73 & 0 & 5 \\
\bottomrule
\end{tabular}
\label{tab:lat}
\end{table}

\noindent\textbf{Full-Window Control.}
\Cref{tab:fullctl} times \ourstwo with every window fixed to the full grid, keeping the execution path while removing the approximation.
Full windows read every key, so this control does not use the shared context, the satellite tokens, or the decoder context.
On OVIS the policy keeps full windows, and both versions run at about the same speed.
Adaptive windows alone speed up \ourstwo by \NumFullCtlSpdMinDense$\times$ to \NumFullCtlSpdMaxDense$\times$ on the densified sets and up to \NumFullCtlSpdMaxCells$\times$ on the cell sets.
On the three held-out sets, adaptive windows make \oursthree \NumFullCtlThreeSpdMin$\times$ to \NumFullCtlThreeSpdMax$\times$ faster than full windows.
The adaptive version uses more memory because it keeps a captured CUDA graph per window batch shape.

\begin{table}[t]
\centering
\caption{Full Windows against Adaptive Windows. Both versions use the same execution path, on the timed videos both finish. We report the median frame time in ms and the largest peak memory in GiB over the timed videos of each set, with masks kept for scoring. \oursthree is timed with full windows on the held-out OVIS, OVIS-Dense, and OVIS-DenseXL validation videos.}
\renewcommand{\arraystretch}{1.1}
\footnotesize
\setlength{\tabcolsep}{3pt}
\begin{tabular}{l|c|cc|cc|c|ccc}
\toprule
\hdrow & & \multicolumn{5}{c|}{\ourstwo} & \multicolumn{3}{c}{\oursthree} \\
\hdrow & & \multicolumn{2}{c|}{Full windows} & \multicolumn{2}{c|}{Adaptive} & & Full & Adapt. & \\
\hdrow Dataset & Vid. & ms & GiB & ms & GiB & Speedup & ms & ms & Speedup \\
\dblrule
OVIS & 20 & 35 & 3.0 & 34 & 3.0 & 1.0$\times$ & 107 & 106 & 1.0$\times$ \\
VIPSeg & 16 & 282 & 4.3 & 213 & 5.7 & 1.3$\times$ & -- & -- & -- \\
MOSEv2 & 20 & 20 & 2.7 & 20 & 2.7 & 1.0$\times$ & -- & -- & -- \\
OVIS-Dense & 20 & 267 & 3.1 & 183 & 6.8 & 1.5$\times$ & 532 & 313 & 1.7$\times$ \\
OVIS-DenseXL & 20 & 762 & 4.6 & 300 & 7.7 & 2.5$\times$ & 1448 & 513 & 2.8$\times$ \\
\toiam & 10 & 6142 & 17.3 & 698 & 17.3 & 8.8$\times$ & -- & -- & -- \\
HeLa & 2 & 548 & 3.9 & 135 & 4.3 & 4.1$\times$ & -- & -- & -- \\
HeLa-Late & 2 & 1396 & 5.5 & 165 & 5.4 & 8.5$\times$ & -- & -- & -- \\
SIM+ & 2 & 132 & 3.3 & 69 & 3.3 & 1.9$\times$ & -- & -- & -- \\
PSC-Late & 2 & 2262 & 5.0 & 178 & 6.3 & 12.7$\times$ & -- & -- & -- \\
MOTS20 & 4 & 67 & 1.8 & 67 & 1.8 & 1.0$\times$ & -- & -- & -- \\
\bottomrule
\end{tabular}
\label{tab:fullctl}
\end{table}

\section{Reproduction of \samthreeone}
\label{sec:supp_sam31}

\noindent\textbf{Setup.}
We run \samthreeone using its public code at commit bfbed07, and at commit 2345a4a for the official-scorer runs on DAVIS and MOSEv2.
We use its only public checkpoint, built with \texttt{build\_sam3\_multiplex\_video\_model} and default settings.
The tracker modules load from the checkpoint tracker weights, and the image encoder loads from its detector backbone with no missing keys.
The release provides no evaluation script for video object segmentation benchmarks.
We therefore drive the tracker through its native interface with first-frame masks, matching how we run the \samthree tracker, which shares the same image encoder.
\Cref{tab:sam31repro} scores both trackers with the official code of each benchmark next to the reported values.

\noindent\textbf{Results.}
The \samthree tracker reaches \NumReproDavisThree{} on DAVIS\,2017 compared with the reported \NumReproDavisRelThree{}, and \NumReproMoseOffThree{} on MOSEv2 compared with the reported \NumReproSamThreeMosevOfficial{}.
This verifies the pipeline, prompts, and scorers on the tracker that shares weights with \samthreeone.
\samthreeone reaches \NumReproDavisThreeOne{} on DAVIS\,2017, \NumReproMoseOffThreeOne{} on MOSEv2, and \NumReproLvosThreeOne{} on LVOS\,v2.
The corresponding reported values are \NumReproDavisRelThreeOne{}, \NumReproSamThreeOneMosevOfficial{}, and \NumReproLvosRelThreeOne{}.
On MOSEv2, most of the gap comes from reappearing targets, where \samthreeone scores \NumReproMoseReappThreeOne{} and \samthree scores \NumReproMoseReappThree{}.
Once the object score of a target falls below zero during an occlusion, \samthreeone rarely recovers the target.
Under our protocol on the first 120 frames with DAVIS $\jf$, \samthreeone scores \NumReproSamThreeOneMosev{} and \samthree scores \NumReproSamThreeMosev{}.
Evaluating on the full-length videos yields \NumReproSamThreeOneMosevFull{} and \NumReproSamThreeMosevFull{}, so truncation is not the cause.

\noindent\textbf{Settings Tried.}
On DAVIS\,2017, \NumReproDavisVarN{} variants score between \NumReproDavisVarMin{} and \NumReproDavisVarMax{}, below the reported \NumReproDavisRelThreeOne{}.
These variants test multiplex buckets of one or two objects against the default sixteen, a padding fix for partially filled buckets, alternative values for four memory and pointer builder options, and an emulation of the FP8 attention in the default FlashAttention-3 kernel.
On MOSEv2, memory selection gives \NumReproMoseOffMemSel{}, fixing the no-object pointer gives \NumReproMoseOffNoObjPtr{}, and combining all fixes gives \NumReproMoseOffAllFix{}, compared with the reported \NumReproSamThreeOneMosevOfficial{}.
On LVOS\,v2, memory selection gives \NumReproLvosThreeOneMs{}.
On \NumReproSamThreeOneRopeRealVids{} MOSEv2 videos, the alternative rotary encoding gives \NumReproSamThreeOneRopeReal{} while the default gives \NumReproSamThreeOneRopeDefault{}.
All variants were rerun in the software environment the release documents, PyTorch 2.7.0 with CUDA 12.6, and reproduce the values above to within 0.3 points; MOSEv2 gives \NumReproEnvMosevThreeOne{} there, so the software environment does not account for the reproduction gap.

\noindent\textbf{Public Reports.}
A public issue on the \samthreeone release reports about \NumReproSamThreeOneMosevIssue{} $\jf$ on MOSEv2 using its code, checkpoint, and first-frame masks, compared to the reported \NumReproSamThreeOneMosevOfficial{}~\cite{sam31issue}.
Our full-length run gives a similar value.
All \samthreeone results use the public release, and \oursthree is compared with the \samthree tracker throughout.

\begin{table}[t]
\centering
\caption{Reproduction of the \samthree and \samthreeone Trackers. First-frame masks as prompts, the public code and checkpoints, and official scorers, which are $\jf$ for DAVIS and LVOS and boundary-adjusted $\mathcal{J}\&\dot{\mathcal{F}}$ for MOSEv2, compared against the release notes. The last two rows use DAVIS $\jf$.}
\renewcommand{\arraystretch}{1.1}
\footnotesize
\begin{tabular}{l|cc|cc}
\toprule
\hdrow & \multicolumn{2}{c|}{\samthree} & \multicolumn{2}{c}{\samthreeone} \\
\hdrow \multirow{-2}{*}{Benchmark} & Ours & Rep. & Ours & Rep. \\
\dblrule
DAVIS\,2017 val & \NumReproDavisThree & \NumReproDavisRelThree & \NumReproDavisThreeOne & \NumReproDavisRelThreeOne \\
MOSEv2 val & \NumReproMoseOffThree & \NumReproSamThreeMosevOfficial & \NumReproMoseOffThreeOne & \NumReproSamThreeOneMosevOfficial \\
LVOS\,v2 val & -- & \NumReproLvosRelThree & \NumReproLvosThreeOne & \NumReproLvosRelThreeOne \\
\midrule
MOSEv2, 120 frames & \NumReproSamThreeMosev & -- & \NumReproSamThreeOneMosev & -- \\
MOSEv2, full length & \NumReproSamThreeMosevFull & -- & \NumReproSamThreeOneMosevFull & -- \\
\bottomrule
\end{tabular}
\label{tab:sam31repro}
\end{table}

\end{document}